\pdfoutput=1 % arXiv: process with pdfLaTeX
\documentclass[10pt,twocolumn,letterpaper]{article}

\PassOptionsToPackage{table}{xcolor}
\usepackage[review]{cvpr}
\toggletrue{cvprfinal}

\ClearShipoutPicture

\usepackage{microtype}
\usepackage{multirow}

\definecolor{cvprblue}{rgb}{0.21,0.49,0.74}
\usepackage[pagebackref,breaklinks,colorlinks,allcolors=cvprblue]{hyperref}

\def\confName{CVPR}
\def\confYear{2027}

\title{Dual-PAG: Bidirectional Perturbed-Attention Guidance\\for Residue-Free Video Editing}

\author{Jeongseon Oh$^{1}$, Suwoong Yeom$^{1}$, ChangHee Yang$^{1}$, Suk-Ju Kang$^{1}$\\[7pt]
$^{1}$Department of Electronic Engineering, Sogang University\\
{\tt\small fixseon708@gmail.com, duatndnd123@gmail.com, qazw5741@naver.com}\\
{\small Project Page: \url{https://gosumjigi.github.io/dual-pag/}}}

\usepackage{microtype}
\usepackage{multirow}
\usepackage{xspace}

\newcommand{\lsrc}{\lambda_{\mathrm{src}}}
\newcommand{\ltar}{\lambda_{\mathrm{tar}}}
\newcommand{\ours}{Dual-PAG\xspace}

\definecolor{scoregray}{gray}{0.25}

\begin{document}

\twocolumn[{%
\renewcommand\twocolumn[1][]{#1}%
\maketitle
\begin{center}
    \centering
    \captionsetup{type=figure}
    \includegraphics[width=0.95\textwidth]{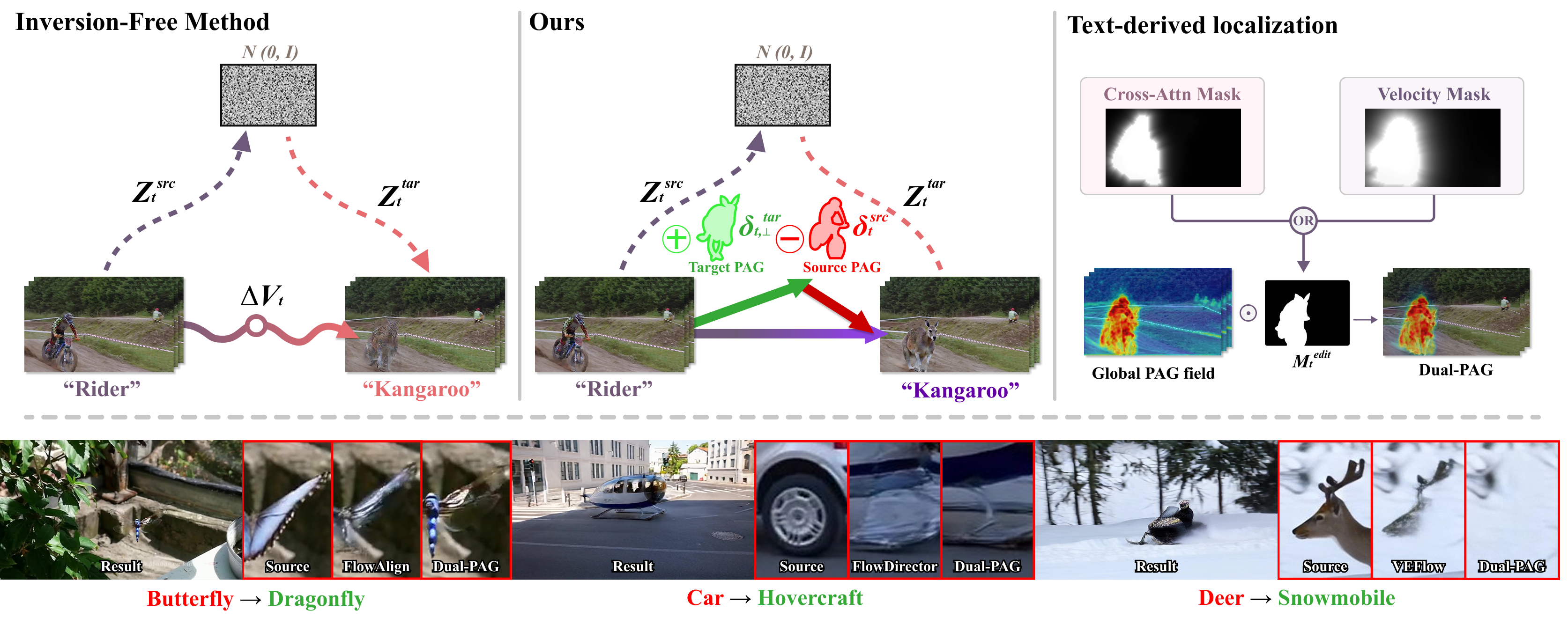}
    \captionof{figure}{\textbf{ Overview of Dual-PAG.} Unlike conventional inversion-free editing based on source-to-target velocity differences, Dual-PAG introduces two complementary corrections: Source-PAG suppresses residual source structures, while the projected Target-PAG correction reinforces target-specific structure formation. Cross-attention- and velocity-discrepancy-based masks spatially localize these corrections to reduce unintended background modifications. The top row illustrates the editing results on Wan-Edit, while the bottom row presents qualitative comparisons on FlowAlign, FlowDirector, and VEFlow. Red boxes indicate the magnified regions.}
    \label{fig:teaser}
\end{center}%
}]

\begin{abstract}
Text-driven video editing aims to modify semantic content while preserving the motion and temporal coherence of a source video. However, inversion-free velocity-based editing methods often leave source residue during substantial object-level transformations. To address this issue, we propose Dual-PAG, a bidirectional Perturbed Attention Guidance framework that suppresses source-side structural traces while reinforcing target-specific geometry through spatially localized corrections. Experiments across five inversion-free editing methods demonstrate consistent improvements in object replacement accuracy, with an average FiVE-Acc gain of 13.66 pp. To assess source residue, we introduce Video Object Replacement Assessment (VORA), a VLM-based metric for evaluating object replacement quality. With Dual-PAG, the average VORA residue-free score improves from 11.72 to 14.84, with gains on all five methods, supporting reduced source residue alongside improved replacement accuracy.
\end{abstract}

\section{Introduction}
\label{sec:intro}

With the rapid advancement of large-scale video generation models~\cite{blattmann2023stable,kong2024hunyuanvideo,liu2024sora,wan2025open,yang2025cogvideox}, text-driven video editing~\cite{cong2024flatten,geyer2023tokenflow,liu2023videop2p,qi2023fatezero} has attracted increasing research attention. Text-driven video editing aims to modify user-specified objects or semantic content in a source video while preserving its motion, spatial layout, and temporal consistency. To this end, training-free editing approaches have been developed to leverage pretrained generative models without additional training. Among these, inversion-based methods~\cite{geyer2023tokenflow,liu2023videop2p,qi2023fatezero,wang2025taming} have been widely adopted, typically mapping source videos to noisy latent states before regenerating them under target prompts. However, these methods can incur additional computational overhead and reconstruction errors during inversion, potentially compromising source fidelity. Recently, inversion-free approaches~\cite{chen2026flowanchor,kim2025flowalign,kulikov2025flowedit,li2025flowdirector,zhang2025veflow} have emerged as promising alternatives, directly transforming source videos toward target conditions using differences between source- and target-conditioned model predictions without explicit inversion.

Yet, this emphasis on source preservation can hinder editing when substantial object-level structural transformations are required. For instance, when replacing a source object with a geometrically distinct target, the edited result may exhibit target-related colors or textures while retaining the original object's silhouette or structural characteristics, a phenomenon referred to as source residue. Conversely, even when the source structure is suppressed, the target object may fail to develop its distinctive geometry, resulting in incomplete target formation. Figure~\ref{fig:teaser} illustrates these structural editing failures during object replacement. Successful object replacement therefore requires not only preserving the source video's motion and background but also suppressing source-specific structures while reinforcing target-structure formation.

Existing inversion-free video editing methods have sought to mitigate these limitations by refining the editing signal. FlowDirector~\cite{li2025flowdirector} decomposes the editing velocity into components parallel and orthogonal to the source velocity, suppressing components that resist the intended transformation. FlowAnchor~\cite{chen2026flowanchor} adaptively modulates the magnitude of the editing signal to alleviate insufficient editing strength. Because they primarily adjust the direction or magnitude of the editing velocity, these approaches make it difficult to separately control structure-related components and appearance-related components, such as color and texture. Meanwhile, Perturbed Attention Guidance (PAG)~\cite{ahn2024self} perturbs self-attention maps to obtain predictions with disrupted token interactions and extracts structure-related components from the discrepancy between the original and perturbed predictions. In video Diffusion Transformers (DiTs)~\cite{peebles2023scalable,wan2025open}, self-attention connects tokens within and across frames, allowing such discrepancies to reflect structural information maintained throughout the video. Motivated by this property, we exploit the discrepancies obtained separately from source- and target-conditioned branches as distinct correction signals for source-structure suppression and target-structure formation.

Building on this insight, we propose Dual-PAG, a bidirectional Perturbed Attention Guidance framework designed to suppress source residue while reinforcing target-structure formation. Source-PAG subtracts the discrepancy obtained from the source-conditioned branch from the base editing velocity to suppress residual source structures. Target-PAG removes undesirable amplification components from the target-conditioned discrepancy through orthogonal projection and adds the remaining correction to the base editing direction to enhance target-structure formation. Furthermore, since PAG corrections may extend beyond the intended editing region, we employ text-derived localization to spatially restrict these corrections to the edit region. Dual-PAG operates as a plug-and-play module that can be integrated into existing inversion-free editing methods without additional training.

Existing video editing metrics primarily measure target alignment or source preservation, but do not directly assess residual source structures. In particular, Warp-SSIM\cite{sun2024vebench} may favor incomplete replacements that retain source-object geometry. To address this limitation, we introduce Video Object Replacement Assessment (VORA), a probabilistic VLM-based metric designed to evaluate source residue and background preservation. Specifically, VORA assesses source residue using normalized answer-choice probabilities to distinguish a clean target from a source-target mixture or the original object.

The main contributions of this work are summarized as follows:

\begin{itemize}
    \item We propose Dual-PAG, leveraging source- and target-side attention discrepancies to suppress source residue and enhance target structure.
    \item We introduce VORA, a probabilistic VLM-based metric that measures source residue and background preservation in object replacement.
    \item We demonstrate the plug-and-play effectiveness of Dual-PAG across five inversion-free video editing backbones.
\end{itemize}

\section{Related Work}
\label{sec:related}

\begin{figure*}[t]
  \centering
  \includegraphics[width=0.85\textwidth]{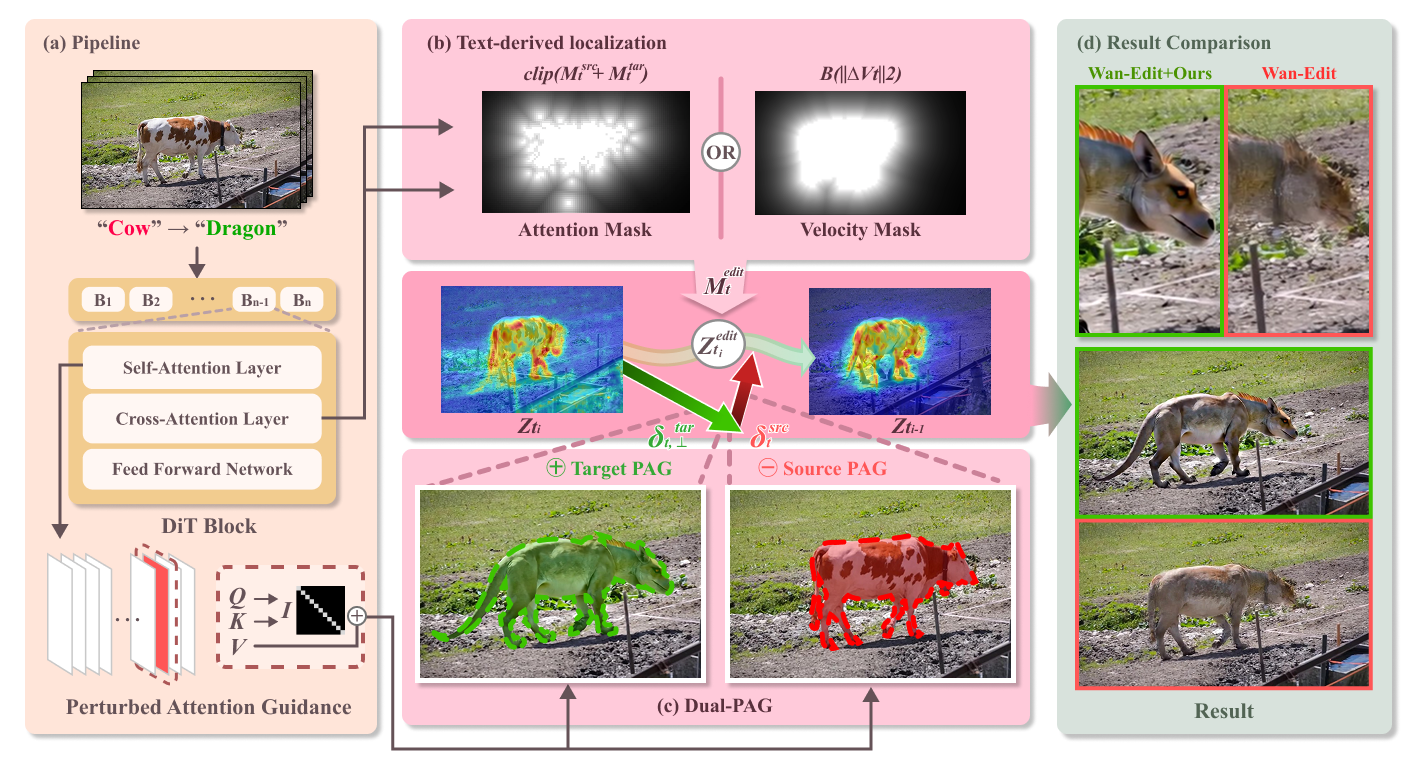}
  \caption{\textbf{Pipeline of Dual-PAG.} (a) PAG perturbs selected self-attention layers in the DiT-based editing pipeline. (b) Cross-attention- and velocity-discrepancy-based masks spatially constrain the PAG corrections. (c) Dual-PAG subtracts Source-PAG to suppress residual source structures and adds the orthogonally projected Target-PAG correction to reinforce target formation. (d) A qualitative cow-to-dragon editing example on Wan-Edit illustrates the resulting object-level transformation.}
  \label{fig:pipeline}
\end{figure*}%

\noindent\textbf{Training-Free Video Editing}
Training-free video editing leverages pretrained generative models without video-specific optimization. SDEdit-based approaches~\cite{meng2022sdedit} add noise to source content and denoise it under target conditions, but stronger edits may compromise source preservation. Inversion-based methods~\cite{geyer2023tokenflow,liu2023videop2p,qi2023fatezero,wang2025taming} map source videos to noisy latents and exploit attention features or inter-frame correspondences for consistent editing. However, their computational overhead and potential reconstruction errors have motivated inversion-free approaches that directly construct editing trajectories. Despite their efficiency, substantial object-level transformations can still leave residual source structures.

\noindent\textbf{Inversion-Free Video Editing}
Flow Matching~\cite{lipman2023flow} and Rectified Flow~\cite{liu2022flow} formulate generation through the integration of time-dependent velocity fields. Building on this formulation, FlowEdit~\cite{kulikov2025flowedit} introduces an inversion-free image-editing trajectory based on the difference between source- and target-conditioned velocity predictions. FlowAlign~\cite{kim2025flowalign} further improves source preservation and editing control through trajectory regularization. FiVE-Bench~\cite{li2025five} extends this paradigm to video editing by introducing Pyramid-Edit and Wan-Edit, which adapt FlowEdit to video generation backbones. VEFlow~\cite{zhang2025veflow} introduces projection-based decoupled flow modulation to mitigate conflicts between source and target flows. FlowDirector~\cite{li2025flowdirector} proposes direction-aware flow correction that suppresses source-aligned components while reinforcing editing directions. FlowAnchor~\cite{chen2026flowanchor} further improves editing localization and guidance strength through spatial-aware attention refinement and adaptive magnitude modulation. Unlike these approaches, our method constructs an additional correction signal from source-conditioned self-attention perturbation and subtracts it from the base editing direction to suppress residual source structures.

\noindent\textbf{Guidance for Generative Editing}
Classifier-Free Guidance (CFG)~\cite{ho2021classifier} strengthens conditioning by amplifying the difference between conditional and unconditional predictions, but does not explicitly isolate self-attention-dependent structural components. Perturbed Attention Guidance (PAG)~\cite{ahn2024self} exploits the discrepancy between standard and self-attention-perturbed predictions to improve generation quality. Meanwhile, Adaptive Projected Guidance (APG)~\cite{sadat2025eliminating} decomposes guidance into components parallel and orthogonal to the conditional prediction, suppressing the parallel component to mitigate excessive amplification. Building on these principles, we apply attention perturbation and projection to inversion-free video editing to address source residue. Unlike conventional PAG, which primarily focuses on improving generation quality, Dual-PAG utilizes source- and target-conditioned discrepancies for source-structure suppression and target-structure enhancement, respectively.

\section{Method}
\label{sec:method}

Figure~\ref{fig:pipeline} illustrates the proposed Dual-PAG pipeline, which aims to reduce source residue while reinforcing target-specific structure in rectified-flow video editing. Given a source video and source/target prompts, we perform inversion-free editing using a rectified-flow-based DiT~\cite{peebles2023scalable}. At each timestep, we obtain velocity predictions under both standard and perturbed self-attention for the source- and target-conditioned branches, and compute the corresponding PAG discrepancies from their differences. The base editing direction is constructed from the difference between source- and target-conditioned velocity predictions, while the PAG discrepancies serve as additional correction signals. Specifically, Source-PAG is subtracted to suppress source-preserving structures, whereas Target-PAG is added to reinforce target-specific structure. However, these PAG discrepancies are not necessarily confined to the intended editing region and may also appear in background regions. We therefore employ a text-derived localization mask to spatially restrict the PAG corrections to the editing region.

\subsection{Preliminaries}
\label{sec:preliminaries}

\noindent\textbf{Rectified-Flow Editing Direction}
Rectified Flow models~\cite{lipman2023flow,liu2022flow} formulate generation as a continuous transport process in the latent space. Let $Z_t$ denote the latent video state at time $t \in [0,1]$, where $t=1$ corresponds to pure Gaussian noise and $t=0$ to clean data, and let $C$ denote a text condition. The text-conditioned trajectory is governed by
\begin{equation}
    \frac{dZ_t}{dt} = V_\theta(Z_t, t, C),
    \label{eq:rf_ode}
\end{equation}
where $V_\theta$ is a velocity field parameterized by a learned network $\theta$, predicting the instantaneous update direction of the latent state under condition $C$.

Following inversion-free rectified-flow editing~\cite{kulikov2025flowedit,li2025flowdirector}, we maintain three latent states: the editable latent $Z^{edit}_t$, which is initialized from the source video latent and progressively updated toward the target, and the source- and target-conditioned latents $Z^{src}_t$ and $Z^{tar}_t$, which are constructed at each timestep from the source video latent and the current editable latent, respectively, by interpolating each with a shared noise sample. Given a source prompt $P$ and a target prompt $P^*$, the base editing velocity is defined as the difference between their conditional velocity predictions:
\begin{equation}
    \Delta V_t = V_\theta(Z^{tar}_t, t, P^*) - V_\theta(Z^{src}_t, t, P).
    \label{eq:base_velocity}
\end{equation}
Let $\{t_i\}_{i=0}^{N}$ denote discretized timesteps satisfying $0=t_0<t_1<\cdots<t_N=1$, with sampling proceeding from $t_N$ to $t_0$. The editable latent state is then updated through the discretized rectified-flow trajectory:
\begin{equation}
    Z^{edit}_{t_{i-1}} = Z^{edit}_{t_i} + (t_{i-1}-t_i)\Delta V_{t_i}.
    \label{eq:base_update}
\end{equation}
In practice, we follow the original editing framework and use classifier-free guidance (CFG)~\cite{ho2021classifier}-based velocity predictions when computing Eq.~\eqref{eq:base_velocity}.

Although $\Delta V_t$ provides the overall source-to-target transformation direction, it does not explicitly control source-residue suppression and target-structure formation as separate objectives. Consequently, the source object's outline may remain in the edited video, or the target object may appear only as a local texture change without developing its characteristic shape.

\noindent\textbf{Perturbed Attention Guidance (PAG)}
Perturbed Attention Guidance (PAG)~\cite{ahn2024self} constructs a structurally degraded prediction by perturbing the self-attention operation~\cite{vaswani2017attention}. Given query $Q$, key $K$, and value $\mathcal{V}$, standard self-attention (SA) is defined as
\begin{equation}
    \mathrm{SA}(Q,K,\mathcal{V}) = A\mathcal{V}, \qquad
    A = \mathrm{softmax}\left(\frac{QK^\top}{\sqrt{d}}\right),
    \label{eq:sa}
\end{equation}
where $d$ denotes the feature dimension. The attention map $A$ aggregates information across visual tokens and therefore represents structural relationships among spatial and temporal regions.

PAG replaces the attention map $A$ with the identity matrix $I$ to obtain perturbed self-attention (PSA):
\begin{equation}
    \mathrm{PSA}(Q,K,\mathcal{V}) = I\mathcal{V} = \mathcal{V}.
    \label{eq:psa}
\end{equation}
This substitution removes off-diagonal token-to-token interactions while retaining each token's own value feature. Therefore, it selectively weakens self-attention-mediated structural aggregation without directly corrupting the value representation itself. We denote the velocity prediction obtained using this perturbed self-attention as $\widetilde{V}_\theta$. The discrepancy between the standard and perturbed predictions represents the change in velocity prediction induced by perturbing self-attention interactions.

\subsection{Dual-PAG Guidance}
\label{sec:dualpag}

\noindent\textbf{Source-PAG for Residue Suppression}
Source residue occurs when the original object is not fully replaced, leaving residual silhouettes or structural features. Although the base editing velocity subtracts the source-conditioned prediction, it may not sufficiently remove source-specific structures. To address this limitation, we construct an additional correction signal to suppress attention-dependent components of the source-conditioned velocity that contribute to the persistence of source structures. Since such perturbation may also affect temporal information, we use object-level prompts $P_{\text{obj}}$ and $P^*_{\text{obj}}$ for the source and target branches, respectively, which exclude motion-related descriptions (\eg, ``walking'' or ``flying'') to minimize interference with temporal dynamics. Specifically, we perturb self-attention in the source-conditioned branch and compute the discrepancy between the standard and perturbed source velocity predictions:
\begin{equation}
    \delta^{src}_t = V_\theta(Z^{src}_t, t, P_{obj}) - \widetilde{V}_\theta(Z^{src}_t, t, P_{obj}).
    \label{eq:src_pag}
\end{equation}
Since both predictions are computed using the same object-level prompt and latent state, their difference reflects changes in the source-conditioned velocity prediction induced by self-attention perturbation. Building on the role of self-attention in structural aggregation, we further subtract this discrepancy from the base editing direction to suppress persistent source structures and reduce source residue.

\noindent\textbf{Target-PAG for Structure Enhancement}
Beyond source residue, existing video editing methods may also suffer from incomplete target formation. In such cases, the edited region may exhibit target-related colors or textures without fully developing the characteristic geometry or structural details of the target object. To reinforce target formation, we perturb self-attention in the target-conditioned branch and compute the corresponding velocity discrepancy:
\begin{equation}
    \delta^{tar}_t = V_\theta(Z^{tar}_t, t, P^*_{obj}) - \widetilde{V}_\theta(Z^{tar}_t, t, P^*_{obj}).
    \label{eq:tar_pag}
\end{equation}

This discrepancy reflects changes in the target-conditioned velocity prediction induced by self-attention perturbation. The target discrepancy can contain a component aligned with the predicted clean latent, whose direct amplification may introduce undesirable changes beyond target-structure enhancement. To mitigate this effect, we adopt the projection principle of Adaptive Projected Guidance (APG)~\cite{sadat2025eliminating} and retain only the component orthogonal to the target clean prediction. We first define the target-conditioned clean-latent prediction as
\begin{equation}
    \widehat{Z}^{tar}_{0,t} = Z^{tar}_t - tV_\theta(Z^{tar}_t, t, P^*_{obj}).
    \label{eq:clean_pred}
\end{equation}
We then construct the target-side correction by removing the component of the Target-PAG discrepancy parallel to this prediction:
\begin{equation}
    \delta^{tar}_{t,\perp} = \delta^{tar}_t - \frac{\left\langle \delta^{tar}_t, \widehat{Z}^{tar}_{0,t} \right\rangle}{\left\| \widehat{Z}^{tar}_{0,t} \right\|_2^2}\widehat{Z}^{tar}_{0,t}.
    \label{eq:projection}
\end{equation}

We add the resulting orthogonal component to the base editing direction to reinforce target-specific structure while limiting undesirable amplification along the target clean-prediction direction.

\subsection{Text-Derived Localization for PAG Injection}
\label{sec:localization}

\begin{figure}[t]
  \setlength{\unitlength}{1bp}%
  \begin{picture}(236.25,175.9)
  \put(5.095,114.216){\includegraphics[width=111.033bp]{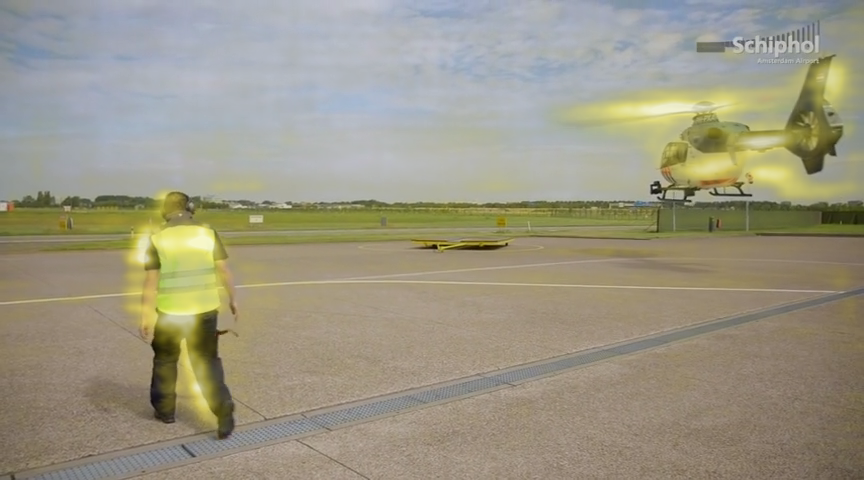}}
  \put(120.118,114.216){\includegraphics[width=111.033bp]{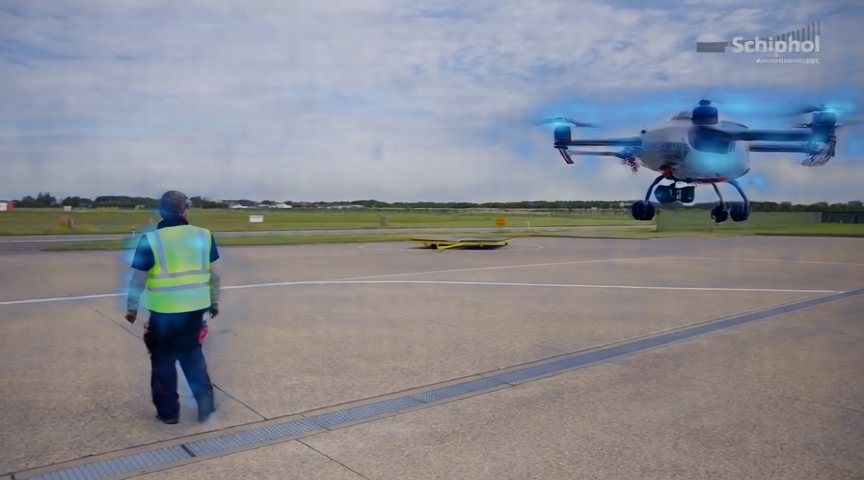}}
  \put(19.920,102.260){\footnotesize Source-PAG Discrepancy}
  \put(136.000,102.260){\footnotesize Target-PAG Discrepancy}
  \put(5.095,30.364){\includegraphics[width=111.030bp]{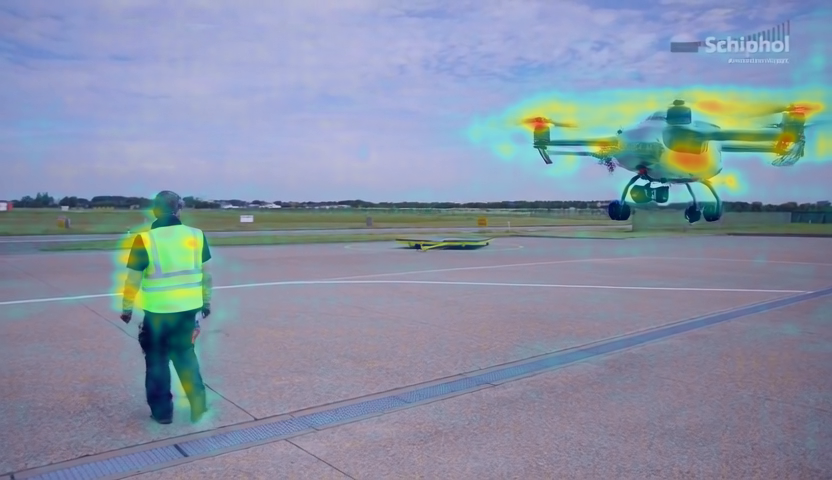}}
  \put(120.118,30.364){\includegraphics[width=111.030bp]{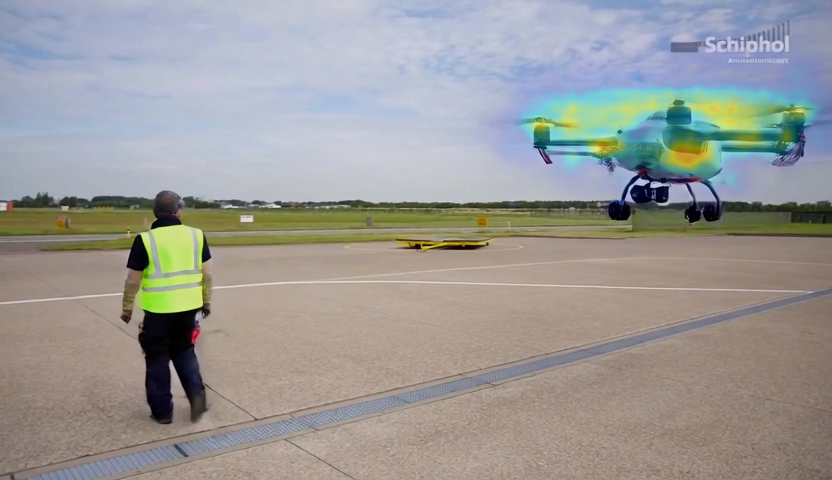}}
  \put(17.530,18.410){\footnotesize Combined PAG Correction}
  \put(133.440,18.410){\footnotesize Localized PAG Correction}
  \put(1.600,3.420){\small \textbf{Prompt:} ''A (\textcolor{red}{helicopter}$\rightarrow$ \textcolor[rgb]{0,0.6,0}{drone}) is hovering above a helipad \textperiodcentered\textperiodcentered\textperiodcentered''}
  \end{picture}
  \caption{\textbf{Spatial distribution of PAG discrepancy and correction fields.} Visualizations on FlowDirector illustrate the Source-PAG and Target-PAG discrepancies, their combined correction, and the spatially localized correction. While the global correction\linebreak{} extends beyond the intended editing region, spatial masking suppresses corrections in unrelated background areas.}
  \label{fig:pag_field}
  \vspace{-0.3cm}
\end{figure}

Source-PAG and Target-PAG provide complementary correction signals for source-structure suppression and target-structure enhancement, respectively. However, their distinct roles do not inherently guarantee spatial localization. As illustrated in Fig.~\ref{fig:pag_field}, both PAG discrepancy fields exhibit responses beyond the target object, and their combined correction also extends outside the intended editing region. Applying these corrections without spatial constraints may introduce unintended changes to background regions that should remain unchanged. To prevent such interference, we employ a text-derived localization mask $M^{edit}_t$ to restrict the Dual-PAG correction to the intended editing region. Our framework is not tied to a particular mask extraction strategy, and we describe two mask construction methods below.

\paragraph{Cross-Attention-Based Mask}
Following attention-based localization methods~\cite{li2025flowdirector}, we aggregate cross-attention maps corresponding to the source and target words from selected DiT layers at each timestep $t$. We then normalize and threshold these maps to obtain binary masks:
\begin{equation}
    M^{src}_t = \mathcal{B}(A^{src}_t), \qquad M^{tar}_t = \mathcal{B}(A^{tar}_t),
    \label{eq:attn_mask}
\end{equation}
where $A^{src}_t$ and $A^{tar}_t$ denote the aggregated source- and target-word cross-attention maps, respectively, and $\mathcal{B}(\cdot)$ denotes normalization followed by thresholding. Since the source and target objects may not spatially overlap, we take the union of the two masks to cover both the regions to be removed and those to be newly formed:
\begin{equation}
    M^{edit}_t = \mathrm{clip}\left(M^{src}_t + M^{tar}_t, 0, 1\right).
    \label{eq:attn_union}
\end{equation}

\vspace{0pt}
\paragraph{Velocity-Discrepancy-Based Mask}
Alternatively, the editing region can be estimated using the difference between source- and target-conditioned velocity predictions~\cite{chen2026flowanchor,couairon2023diffedit}. Since this discrepancy can provide a localization signal for the intended edit, we construct a mask from the magnitude of the base editing velocity $\Delta V_t$ defined in Eq.~\eqref{eq:base_velocity}:
\begin{equation}
    M^{edit}_t = \mathcal{B}\left(\|\Delta V_t\|_2\right),
    \label{eq:vel_mask}
\end{equation}
where the norm is computed along the channel dimension. This approach requires no additional attention maps and reuses the velocity predictions already computed for the base editing direction. Although the two approaches derive their masks from different signals, both aim to spatially restrict the PAG corrections to the estimated editing region.

\subsection{Localized Dual-PAG Velocity Composition}
\label{sec:composition}

\begin{figure*}[t]
  \setlength{\unitlength}{1bp}%
  \begin{picture}(495,225.7)
  \put(112.630,220.900){\scriptsize\textbf{Source Video}}
  \put(224.220,220.900){\scriptsize\textbf{Wan-Edit}}
  \put(276.470,220.900){\scriptsize\textbf{FlowAlign}}
  \put(325.290,220.900){\scriptsize\textbf{FlowDirector}}
  \put(386.190,220.900){\scriptsize\textbf{VEFlow}}
  \put(52.481,112.147){\includegraphics[width=372.471bp]{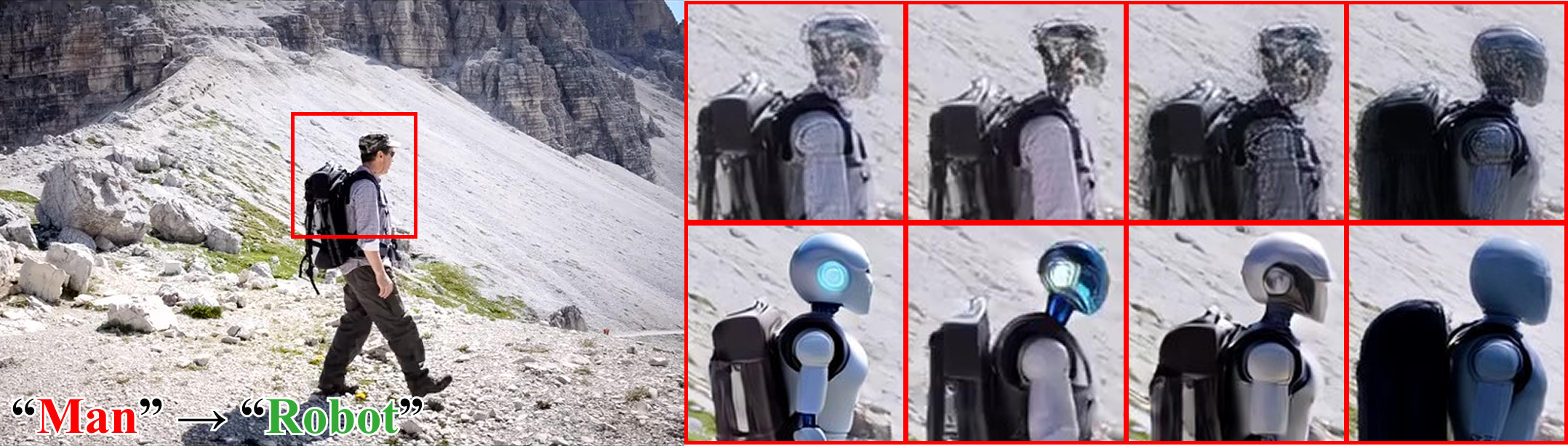}}
  \put(52.481,0.174){\includegraphics[width=372.471bp]{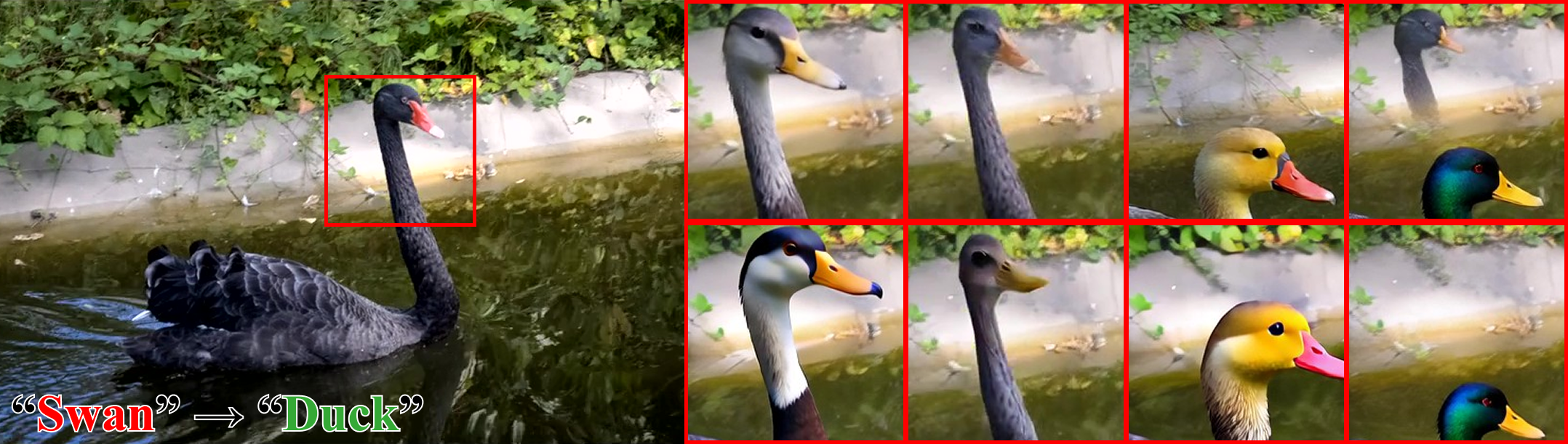}}
  \put(434.140,203.980){\rotatebox{-90}{\scriptsize\textbf{Baseline}}}
  \put(434.120,149.030){\rotatebox{-90}{\scriptsize\textbf{+ Ours}}}
  \put(434.140,91.830){\rotatebox{-90}{\scriptsize\textbf{Baseline}}}
  \put(434.120,36.890){\rotatebox{-90}{\scriptsize\textbf{+ Ours}}}
  \end{picture}
  \caption{\textbf{Qualitative comparison across inversion-free video editing backbones.} We compare Wan-Edit, FlowAlign, FlowDirector, and VEFlow. For each example, the upper and lower rows show the baseline and Dual-PAG results, respectively. Dual-PAG reduces residual source structures and better forms target-specific geometry in challenging object replacements. Additional results for FlowAnchor are provided in the supplementary material.}
  \label{fig:qualitative}
\end{figure*}%

\begin{table*}[t]
\centering
\caption{\textbf{Quantitative comparison across five inversion-free video editing backbones.} We evaluate rigid and non-rigid object replacement. CLIP-T/F, PickScore, and VBench assess alignment, preference, and video quality, respectively. FiVE-Acc averages FiVE-YN and FiVE-MC, which use yes/no and multiple-choice questions. VORA Residue-free measures source-object removal. $\Delta$ denotes Ours $-$ Baseline. Higher is better for all metrics. Bold indicates the better result per backbone.}
\label{tab:quantitative}
\definecolor{TOneStripe}{RGB}{242,242,242}
\scriptsize
\renewcommand{\arraystretch}{0.8487}
\setlength{\tabcolsep}{2.8pt}
\begin{tabular*}{\textwidth}{@{\extracolsep{\fill}\hspace{2.3pt}}p{55.7pt}p{27.97pt}*{10}{>{\centering\arraybackslash}m{34.5pt}}@{\hspace{2.86pt}}}
\toprule
\multirow{2}{*}{\raisebox{-6.79pt}[\height][\depth]{Backbone}} & \multirow{2}{*}{\raisebox{-6.79pt}[\height][\depth]{Method}} & \multicolumn{3}{c}{Editing-oriented Metrics} & \multicolumn{3}{c}{VBench Metrics} & \multicolumn{3}{c}{FiVE-Bench Metrics} & VORA \\
\cmidrule(l{4.93pt}r{4.94pt}){3-5}\cmidrule(l{4.94pt}r{4.93pt}){6-8}\cmidrule(l{4.93pt}r{4.94pt}){9-11}\cmidrule(l{4.93pt}r{5pt}){12-12}
& & \raisebox{0.73pt}[\height][\depth]{CLIP-T\hspace{0.52pt} $\uparrow$} & \raisebox{0.73pt}[\height][\depth]{CLIP-F\hspace{0.52pt} $\uparrow$} & \raisebox{0.73pt}[\height][\depth]{PickScore $\uparrow$} & \sbox0{\shortstack{Subject\\Cons.\hspace{-0.42pt} $\uparrow$}}\raisebox{1.36pt}[\ht0][\dp0]{\shortstack{Subject\\[-1.36pt]Cons.\hspace{-0.42pt} $\uparrow$}} & \raisebox{0.68pt}[\height][\depth]{\shortstack{Aesthetic\\Quality $\uparrow$}} & \sbox0{\shortstack{Temporal\\Style $\uparrow$}}\raisebox{1.36pt}[\ht0][\dp0]{\shortstack{Temporal\\[-1.36pt]Style $\uparrow$}} & \raisebox{0.73pt}[\height][\depth]{FiVE-YN $\uparrow$} & \raisebox{0.73pt}[\height][\depth]{FiVE-MC $\uparrow$} & \raisebox{0.73pt}[\height][\depth]{FiVE-Acc $\uparrow$} & \raisebox{0.69pt}[\height][\depth]{\shortstack{Residue-\\free $\uparrow$}} \\[-1.37pt]
\midrule
& Baseline & 0.3147 & 0.9626 & 20.30 & 0.8935 & 0.5234 & 0.2418 & 25.80 & 34.80 & 30.30 & 9.8 \\
\rowcolor{TOneStripe}[3.0pt][3.0pt]\cellcolor{white} & + Ours & \textbf{0.3318} & \textbf{0.9631} & \textbf{20.48} & \textbf{0.9041} & \textbf{0.5514} & \textbf{0.2599} & \textbf{42.40} & \textbf{63.60} & \textbf{53.00} & \textbf{15.4} \\
\multirow{-3}{*}{\raisebox{-0.56pt}[\height][\depth]{Wan-Edit~\cite{li2025five}}} & $\Delta$ & +0.0171 & +0.0005 & +0.18 & +0.0106 & +0.0280 & +0.0181 & +16.60 & +28.80 & +22.70 & +5.6 \\
\midrule
& Baseline & 0.2870 & \textbf{0.9641} & 19.74 & \textbf{0.9120} & 0.5110 & 0.2067 & 18.67 & 28.00 & 23.33 & 9.6 \\
\rowcolor{TOneStripe}[3.0pt][3.0pt]\cellcolor{white} & + Ours & \textbf{0.3080} & 0.9593 & \textbf{19.99} & 0.9011 & \textbf{0.5316} & \textbf{0.2317} & \textbf{34.67} & \textbf{66.67} & \textbf{50.67} & \textbf{12.8} \\
\multirow{-3}{*}{\raisebox{-0.56pt}[\height][\depth]{FlowAlign~\cite{kim2025flowalign}}} & $\Delta$ & +0.0210 & -0.0048 & +0.25 & -0.0109 & +0.0206 & +0.0250 & +16.00 & +38.67 & +27.34 & +3.2 \\
\midrule
& Baseline & 0.3248 & 0.9600 & 20.41 & 0.8967 & 0.5284 & 0.2478 & 34.00 & 55.00 & 44.50 & 15.8 \\
\rowcolor{TOneStripe}[3.0pt][3.0pt]\cellcolor{white} & + Ours & \textbf{0.3301} & \textbf{0.9603} & \textbf{20.50} & \textbf{0.8976} & \textbf{0.5455} & \textbf{0.2544} & \textbf{40.50} & \textbf{65.00} & \textbf{52.75} & \textbf{19.5} \\
\multirow{-3}{*}{\raisebox{-0.56pt}[\height][\depth]{FlowDirector~\cite{li2025flowdirector}}} & $\Delta$ & +0.0053 & +0.0003 & +0.09 & +0.0009 & +0.0171 & +0.0066 & +6.50 & +10.00 & +8.25 & +3.7 \\
\midrule
& Baseline & 0.2997 & 0.9594 & 19.70 & 0.8996 & 0.4716 & 0.2141 & 7.00 & 32.50 & 19.75 & 9.0 \\
\rowcolor{TOneStripe}[3.0pt][3.0pt]\cellcolor{white} & + Ours & \textbf{0.3020} & \textbf{0.9612} & \textbf{19.72} & \textbf{0.9025} & \textbf{0.4845} & \textbf{0.2156} & \textbf{11.00} & \textbf{33.00} & \textbf{22.00} & \textbf{9.3} \\
\multirow{-3}{*}{\raisebox{-0.56pt}[\height][\depth]{FlowAnchor~\cite{chen2026flowanchor}}} & $\Delta$ & +0.0023 & +0.0018 & +0.02 & +0.0029 & +0.0129 & +0.0015 & +4.00 & +0.50 & +2.25 & +0.3 \\
\midrule
& Baseline & 0.3209 & 0.9606 & 20.21 & 0.9004 & 0.5154 & 0.2416 & 30.50 & 49.00 & 39.75 & 14.4 \\
\rowcolor{TOneStripe}[3.0pt][3.0pt]\cellcolor{white} & + Ours & \textbf{0.3250} & \textbf{0.9607} & \textbf{20.24} & \textbf{0.9010} & \textbf{0.5155} & \textbf{0.2451} & \textbf{36.50} & \textbf{58.50} & \textbf{47.50} & \textbf{17.2} \\
\multirow{-3}{*}{\raisebox{-0.56pt}[\height][\depth]{VEFlow~\cite{zhang2025veflow}}} & $\Delta$ & +0.0041 & +0.0001 & +0.03 & +0.0006 & +0.0001 & +0.0035 & +6.00 & +9.50 & +7.75 & +2.8 \\
\bottomrule
\end{tabular*}
\vspace{-0.05pt}
\end{table*}

At each rectified-flow timestep, we compute the base editing velocity $\Delta V_t$, the Source-PAG discrepancy, and the orthogonally projected Target-PAG correction. The final editing direction is defined as
\begin{equation}
    \Delta V^{ours}_t = \Delta V_t + M^{edit}_t \odot \left(\lambda_{tar}\delta^{tar}_{t,\perp} - \lambda_{src}\delta^{src}_t\right),
    \label{eq:final_velocity}
\end{equation}
where $\odot$ denotes element-wise multiplication, and $\lambda_{src}$ and $\lambda_{tar}$ control the strengths of the source- and target-side corrections, respectively. The edit mask $M^{edit}_t$ spatially gates both correction terms while leaving the base editing velocity unchanged. The editable latent is then updated by replacing the base editing velocity in Eq.~\eqref{eq:base_update} with $\Delta V^{ours}_t$:
\begin{equation}
    Z^{edit}_{t_{i-1}} = Z^{edit}_{t_i} + (t_{i-1}-t_i)\Delta V^{ours}_{t_i}.
    \label{eq:final_update}
\end{equation}

\section{Experiments}
\label{sec:experiments}

We evaluate Dual-PAG on five inversion-free editing methods built on Wan2.1-1.3B~\cite{wan2025open}: Wan-Edit~\cite{li2025five}, FlowAlign~\cite{kim2025flowalign}, FlowDirector~\cite{li2025flowdirector}, FlowAnchor~\cite{chen2026flowanchor}, and VEFlow~\cite{zhang2025veflow}. The main comparison uses 200 videos from the rigid and non-rigid replacement tasks of FiVE-Bench~\cite{li2025five} (100 per task); focused analyses use 26 non-rigid videos (indices 75--100). We report CLIP-T, CLIP-F, and PickScore~\cite{kirstain2023pick}; VBench~\cite{huang2024vbench} Subject Consistency, Aesthetic Quality, and Temporal Style; FiVE-YN/MC/Acc; and, for the localization ablation, background PSNR/SSIM/LPIPS. Following FiVE-Bench~\cite{li2025five}, FiVE-Acc is the average of FiVE-YN and FiVE-MC. Unless otherwise noted, Dual-PAG uses the velocity-discrepancy mask, applies PAG at all sampling steps, and perturbs the self-attention of DiT blocks $\{14, 16, 18, 20\}$. The perturbed blocks are fixed across all five editing methods, whereas $\lambda_{\mathrm{src}}$ and $\lambda_{\mathrm{tar}}$ are tuned per backbone; for Wan-Edit, we use $\lambda_{\mathrm{src}}=0.6$ and $\lambda_{\mathrm{tar}}=0.8$, and the values for all methods are provided in the supplementary material. All baselines use their default hyperparameters. Evaluation video IDs and further implementation details are provided in the supplementary material.

\subsection{VORA Metric}
\label{sec:vora}

\begin{table}[t]
\centering
\caption{\textbf{User study and VORA scores.} Values are baseline / \textbf{Dual-PAG}; higher is better. User preferences and VORA Overall are pairwise scores summing to 100. VORA Residue-free and BG are independently scored probabilities of complete target replacement and background preservation, respectively.}
\label{tab:user-vora}
\scriptsize
\renewcommand{\arraystretch}{1.03}
\setlength{\tabcolsep}{2.3025pt}
\begin{tabular}{@{\hspace{2.28pt}}lcccccc@{\hspace{2.28pt}}}
\toprule
& \multicolumn{3}{c}{\textbf{User Study}} & \multicolumn{3}{c}{\textbf{VORA}} \\
\cmidrule(lr){2-4}\cmidrule(lr){5-7}
\raisebox{7.66pt}[0pt][0pt]{Backbone} & \shortstack{Residue-\\free $\uparrow$} & \raisebox{2.49pt}[0pt][0pt]{BG $\uparrow$} & \raisebox{2.49pt}[0pt][0pt]{Overall $\uparrow$} & \shortstack{Residue-\\free $\uparrow$} & \raisebox{2.49pt}[0pt][0pt]{BG $\uparrow$} & \raisebox{2.49pt}[0pt][0pt]{Overall $\uparrow$} \\
\midrule
Wan-Edit~\cite{li2025five} & 38/\textbf{62} & 32/\textbf{68} & 44/\textbf{56} & 7.6/\textbf{27.9} & 60.3/\textbf{65.4} & 48.1/\textbf{51.9} \\
FlowAlign~\cite{kim2025flowalign} & 40/\textbf{60} & 22/\textbf{78} & 37/\textbf{63} & 3.2/\textbf{4.6} & 67.8/\textbf{68.9} & 46.9/\textbf{53.1} \\
FlowDirector~\cite{li2025flowdirector} & 37/\textbf{63} & 25/\textbf{75} & 40/\textbf{60} & 21.8/\textbf{38.2} & 66.5/\textbf{68.0} & 47.1/\textbf{52.9} \\
FlowAnchor~\cite{chen2026flowanchor} & 18/\textbf{82} & 26/\textbf{74} & 15/\textbf{85} & 27.0/\textbf{33.2} & 56.4/\textbf{58.3} & 46.8/\textbf{53.2} \\
VEFlow~\cite{zhang2025veflow} & 13/\textbf{87} & 17/\textbf{83} & 8/\textbf{92} & 41.9/\textbf{55.8} & 74.4/\textbf{77.0} & 48.0/\textbf{52.0} \\
\midrule
Average & 29/\textbf{71} & 24/\textbf{76} & 28/\textbf{72} & 20.3/\textbf{31.9} & 65.1/\textbf{67.5} & 47.4/\textbf{52.6} \\
\bottomrule
\end{tabular}%
\vspace{0.29cm}
\end{table}

\begin{figure}[t]
  \setlength{\unitlength}{1bp}%
  \begin{picture}(236.25,185.9)
  \put(80.900,181.010){\scalebox{0.8}{\small (a) Overall Editing Result}}
  \put(23.625,125.525){\includegraphics[width=90.715bp]{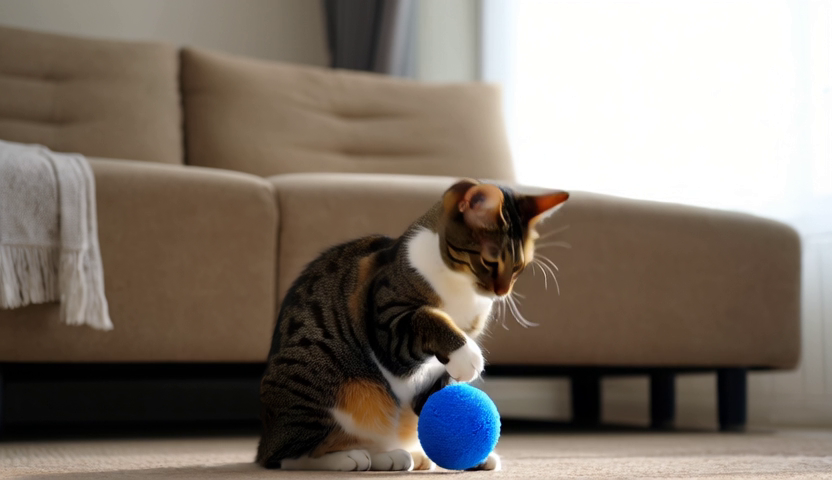}}
  \put(114.982,125.525){\includegraphics[width=90.719bp]{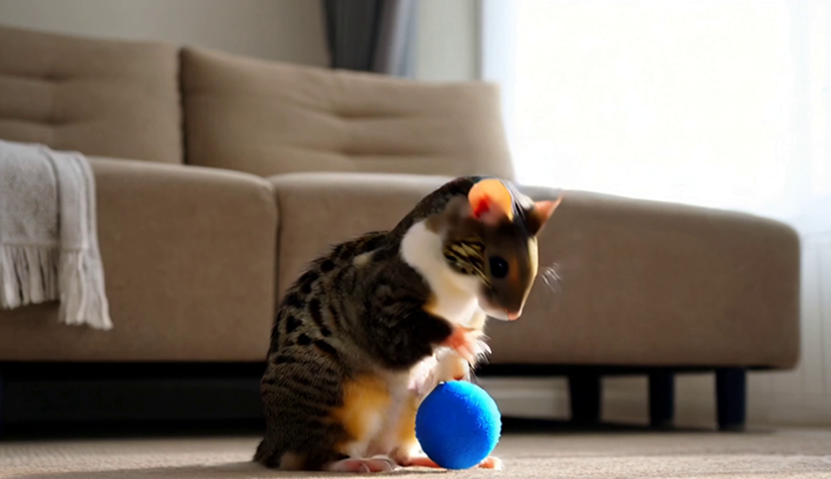}}
  \put(51.730,115.960){\scalebox{0.8}{\footnotesize Source Video}}
  \put(147.130,115.960){\scalebox{0.8}{\footnotesize Dual-PAG}}
  \put(47.020,105.810){\scalebox{0.8}{\small (b) PAG Ablation}}
  \put(135.460,105.810){\scalebox{0.8}{\small (c) Flow Difference}}
  \put(28.049,68.040){\includegraphics[width=43.996bp]{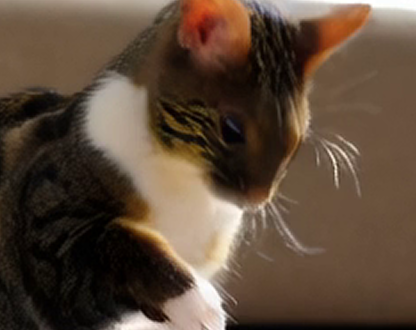}}
  \put(72.686,68.040){\includegraphics[width=43.996bp]{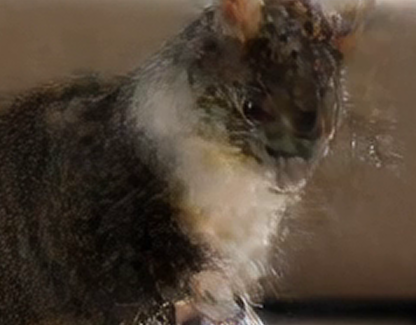}}
  \put(39.070,59.270){\scalebox{0.8}{\footnotesize Baseline}}
  \put(78.820,59.270){\scalebox{0.8}{\footnotesize Source-PAG}}
  \put(28.049,20.944){\includegraphics[width=43.996bp]{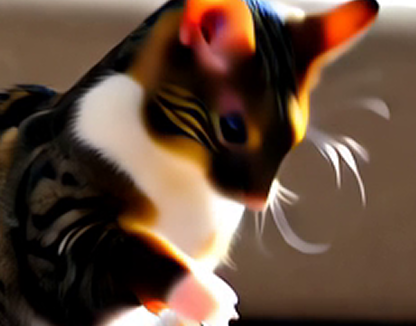}}
  \put(72.686,20.944){\includegraphics[width=43.996bp]{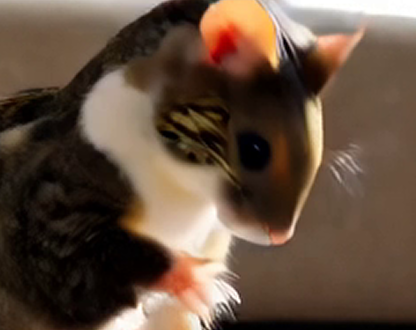}}
  \put(35.020,12.180){\scalebox{0.8}{\footnotesize Target-PAG}}
  \put(81.470,12.180){\scalebox{0.8}{\footnotesize Dual-PAG}}
  \put(119.565,21.538){\includegraphics[width=43.995bp]{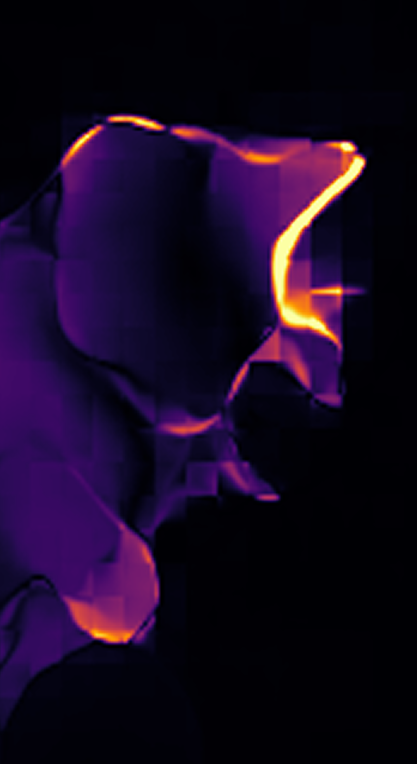}}
  \put(164.202,21.538){\includegraphics[width=43.995bp]{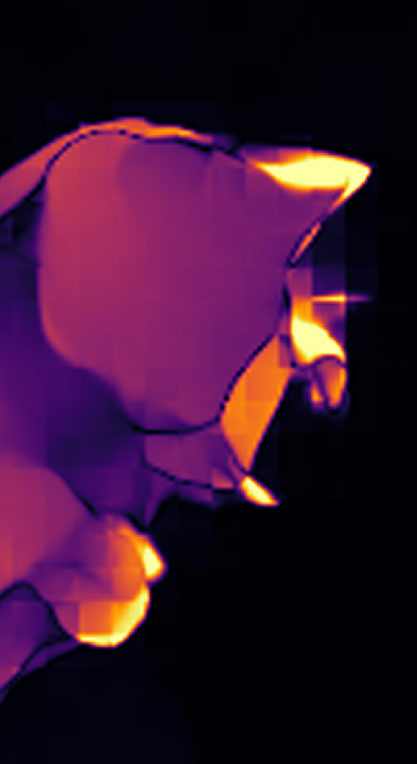}}
  \put(130.580,12.770){\scalebox{0.8}{\footnotesize Baseline}}
  \put(172.990,12.770){\scalebox{0.8}{\footnotesize Dual-PAG}}
  \put(23.620,1.720){\scalebox{0.8}{\textbf{Prompt:} ''A (\textcolor{red}{cat}$\rightarrow$\textcolor[rgb]{0,0.6,0}{ferret}) is darting playfully around \textperiodcentered\textperiodcentered\textperiodcentered''}}
  \end{picture}
  \caption{\textbf{Component-wise analysis of Dual-PAG.} (a) Overall editing results on Wan-Edit, comparing the source video and the final Dual-PAG output. (b) Component ablation comparing object-region crops from the baseline, Source-PAG only, Target-PAG only, and Dual-PAG. (c) Flow difference visualizations comparing the baseline and Dual-PAG.}
  \label{fig:component}
\end{figure}

Warp-SSIM~\cite{sun2024vebench} measures temporal consistency as the SSIM between each edited frame and its neighboring frame warped by optical flow estimated from the source video~\cite{teed2020raft}. Because the warping follows the source motion, edits that intentionally change object geometry can be penalized even when temporally consistent. In Fig.~\ref{fig:component}, Dual-PAG yields a Warp-SSIM of 0.8828, lower than the baseline's 0.9270, yet Fig.~\ref{fig:component}(b) shows more complete target geometry with reduced source residue, and the optical-flow difference between the source and edited videos in Fig.~\ref{fig:component}(c) is larger around the cat's face, where the target shape departs from the source. Thus, Warp-SSIM may favor edits that retain source-object structure even when the replacement is incomplete. We therefore introduce VORA to directly assess source residue and replacement completeness.

\paragraph{Formulation.}
Following the probability-based scoring strategy of UVE~\cite{liu2025uve}, VORA uses Qwen2-VL-7B-Instruct~\cite{wang2024qwen2vl} to extract first-token probabilities instead of discrete predictions. Given input images $\mathcal{I}$ and a question $q$, the probabilities of valid answer tokens are renormalized over the answer choices $\Omega$:
\begin{equation}
    P(\omega \mid \mathcal{I}, q) = \frac{\sum_{v \in \mathcal{T}(\omega)} p_\theta(v \mid \mathcal{I}, q)}{\sum_{\omega' \in \Omega} \sum_{v \in \mathcal{T}(\omega')} p_\theta(v \mid \mathcal{I}, q)},
    \label{eq:vora_prob}
\end{equation}
where $\mathcal{T}(\omega)$ denotes the token IDs corresponding to answer option $\omega$.

\noindent\textbf{Residue-free.}
We sample $K=8$ frames and extract edited-object crops using FiVE-Bench source-object masks~\cite{li2025five}. Each crop is evaluated using three choices: a clean target, a source-target mixture, and the source object. To reduce option-order bias, we reverse the answer choices and average the normalized clean-target probabilities:
\begin{equation}
    \mathrm{VORA}_{\mathrm{res}}(V) = \frac{100}{2K} \sum_{k=1}^{K} \sum_{o=1}^{2} P_o(\mathrm{clean} \mid \mathcal{C}(V_{t_k})),
    \label{eq:vora_res}
\end{equation}
where $\mathcal{C}$ denotes the object crop.

\noindent\textbf{Background preservation.}
For background evaluation, the VLM receives corresponding uncropped source and edited \begin{table}[t]
\centering
\vspace{-0.225pt}
\caption{\textbf{Ablation study of Source-PAG and Target-PAG.} Using Wan-Edit, we compare the baseline, Source-PAG only, Target-PAG only, and Dual-PAG to investigate the individual and combined contributions of the two guidance components. Higher values indicate better performance for all metrics.}
\label{tab:pag-ablation}
\renewcommand{\arraystretch}{0.856}
\setlength{\tabcolsep}{3.52pt}
\vspace{-0.045pt}
\resizebox{\columnwidth}{!}{\scriptsize%
\begin{tabular}{lcccc}
\toprule
Method & CLIP-T $\uparrow$ & CLIP-F $\uparrow$ & PickScore $\uparrow$ & FiVE-Acc $\uparrow$ \\
\midrule
Baseline & 0.2588 & 0.9671 & 19.7565 & 25.00 \\
Source-PAG only & 0.2715 & 0.9617 & 19.7124 & 26.92 \\
Target-PAG only & 0.2737 & \textbf{0.9688} & 19.7867 & 36.54 \\
Dual-PAG & \textbf{0.3007} & 0.9686 & \textbf{20.2173} & \textbf{57.69} \\
\bottomrule
\end{tabular}%
}\par\vspace{0.27pt}
\vspace{0.6pt}
\end{table}
frames and estimates background preservation using a yes/no question. The normalized yes probability is averaged over eight frame pairs. Residue-free and Background are scored independently for each edited video, whereas VORA Overall rates the overall editing quality of each video and normalizes the two scores within each baseline--Dual-PAG pair to sum to 100. Further details are provided in the supplementary material.

\vspace{-0.4pt}
\subsection{Human Evaluation and VORA Validation}
\label{sec:human}

\begin{figure}[t]
  \setlength{\unitlength}{1bp}%
  \begin{picture}(236.25,132.6)
  \put(11.813,88.676){\includegraphics[width=102.054bp]{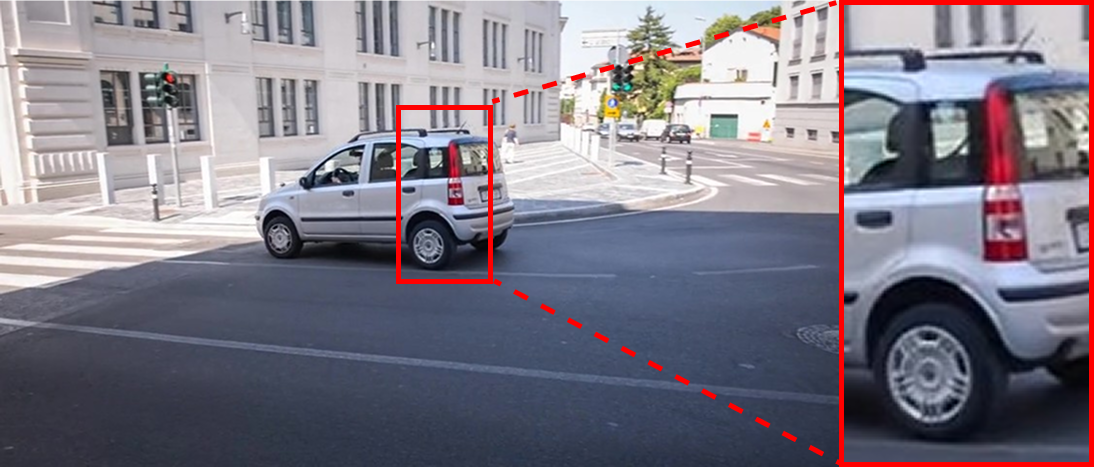}}
  \put(114.769,88.676){\includegraphics[width=102.044bp]{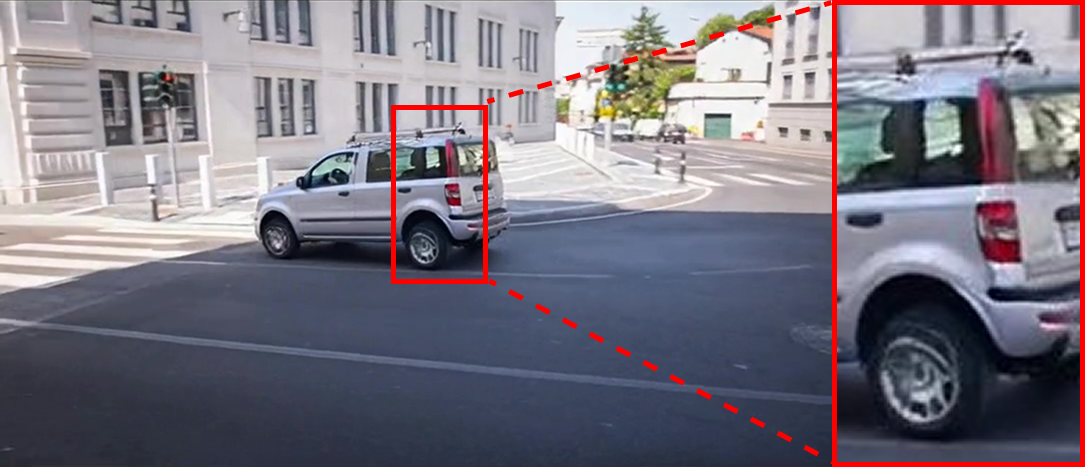}}
  \put(54.000,77.920){\scalebox{0.9}{\footnotesize Source}}
  \put(158.820,77.920){\scalebox{0.9}{\footnotesize CFG}}
  \put(11.813,28.120){\includegraphics[width=102.044bp]{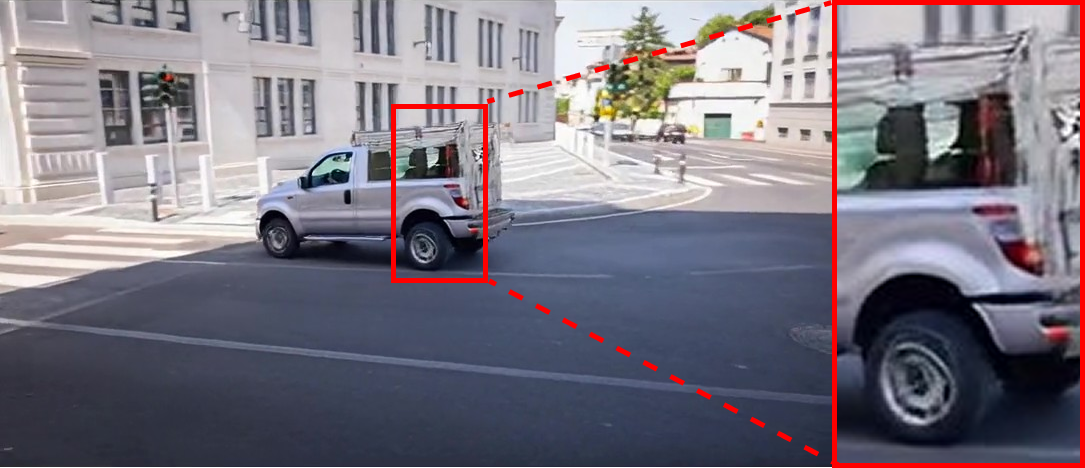}}
  \put(114.769,28.120){\includegraphics[width=102.046bp]{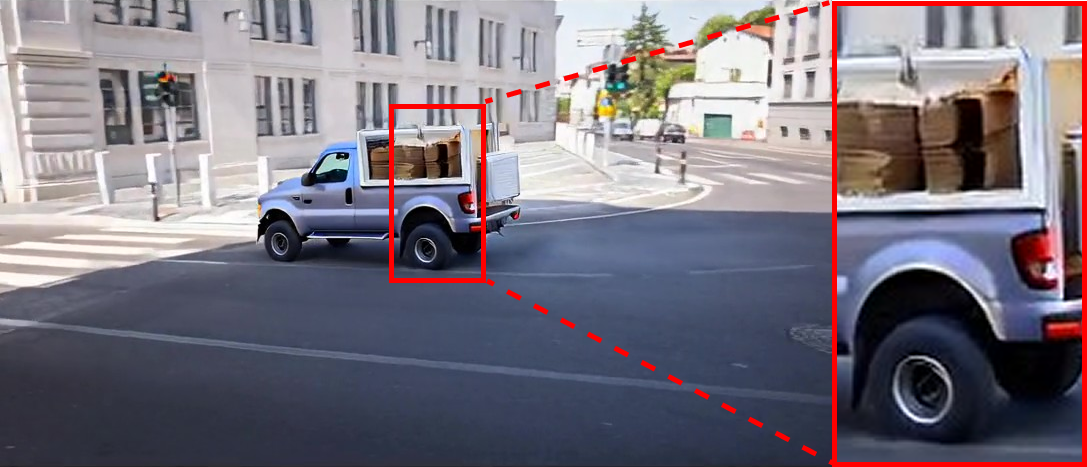}}
  \put(50.100,17.360){\scalebox{0.9}{\footnotesize CFG $\times 2$}}
  \put(150.930,17.360){\scalebox{0.9}{\footnotesize Dual-PAG}}
  \put(12.820,3.260){\scalebox{0.9}{\textbf{Prompt:} ''A small (\textcolor{red}{car}$\rightarrow$\textcolor[rgb]{0,0.6,0}{truck}) is driving down the street.''}}
  \end{picture}
  \caption{\textbf{Qualitative comparison of CFG scaling and Dual-PAG.} In FlowAlign car-to-truck editing, CFG scaling leaves residual source geometry, while Dual-PAG forms a clearer truck structure with a visible cargo bed. Red boxes highlight the edited region and its magnified view.}
  \label{fig:cfg}
  \vspace{-6pt}
\end{figure}%

In the swan-to-duck example in Fig.~\ref{fig:qualitative}, VEFlow generates a duck but retains the swan's neck, whereas Dual-PAG removes this residue. To examine whether this trend holds perceptually, we conduct a blind A/B study with 20 participants on ten video pairs, one rigid and one non-rigid replacement per backbone, as summarized in Tab.~\ref{tab:user-vora}. On these pairs, the average VORA residue-free score increases from 20.3 to 31.9, following the same trend as human judgments on all five backbones and achieving 71\% agreement with human judgments on source residue.

\subsection{Quantitative Results}
\label{sec:quantitative}

As shown in Tab.~\ref{tab:quantitative}, Dual-PAG improves FiVE-Acc across all five editing methods, achieving an average gain of 13.66pp. In particular, FiVE-Acc increases by 22.70pp and 27.34pp on Wan-Edit and FlowAlign, respectively, while FlowDirector, which has the highest baseline accuracy, achieves an 8.25pp improvement. These gains are primarily driven by larger improvements in FiVE-MC than in FiVE-YN for four of the five methods, except FlowAnchor, suggesting more reliable target-object recognition. Furthermore, the average VORA Residue-free score increases from 11.72 to 14.84, with improvements across all five methods, particularly on Wan-Edit (9.8 to 15.4). This supports a consistent trend toward reduced source residue alongside improved object replacement accuracy. CLIP-T and PickScore also increase across all backbones. Performance decreases are observed only in CLIP-F and Subject Consistency on FlowAlign, both by no more than 1.2\% relative to the baseline, while its FiVE-Acc more than doubles.

\begin{table}[h]
\centering
\vspace{0.82pt}
\caption{\textbf{Comparison with CFG scaling.} Using VEFlow, we compare standard CFG, doubled CFG strength, and Dual-PAG to examine whether increasing CFG strength can reproduce the editing improvements achieved by Dual-PAG. Higher values indicate better performance for all metrics.}
\label{tab:cfg-scaling}
\renewcommand{\arraystretch}{0.847}
\setlength{\tabcolsep}{3.495pt}
\vspace{0.03pt}
\makebox[\columnwidth][l]{\scalebox{1.3}{\scriptsize%
\begin{tabular}{lcccc}
\toprule
Method & CLIP-T$\uparrow$ & CLIP-F$\uparrow$ & PickScore$\uparrow$ & FiVE-Acc$\uparrow$ \\
\midrule
CFG only & 0.3021 & 0.9648 & 19.90 & 48.08 \\
CFG $\times 2$ & 0.3269 & 0.9660 & 20.25 & 73.08 \\
Dual-PAG & \textbf{0.3328} & \textbf{0.9681} & \textbf{20.41} & \textbf{76.92} \\
\bottomrule
\end{tabular}%
}}\par\vspace{-6.25pt}
\end{table}

\subsection{Ablation Studies}
\label{sec:ablation}

\paragraph{PAG ablation.}
Table~\ref{tab:pag-ablation} investigates the individual and complementary roles of Source-PAG and Target-PAG. Source-PAG alone slightly improves FiVE-Acc from 25.00 to 26.92, while Target-PAG alone increases it to 36.54. This may be because Source-PAG suppresses source structure without directly reinforcing target formation. Combining both branches, Dual-PAG achieves a FiVE-Acc of 57.69, outperforming Target-PAG alone by 21.15 pp. As shown in Fig.~\ref{fig:component}(b), Source-PAG removes much of the cat's structure, while Target-PAG forms a ferret but retains cat-like features. Combining both produces a more complete ferret with reduced source residue. These results suggest that source suppression and target formation complement each other to improve object replacement accuracy.

\begin{table}[h]
\centering
\vspace{2.27pt}
\caption{\textbf{Ablation study of spatial localization strategies.} Using Wan-Edit, we compare Baseline, global Dual-PAG, and attention- and velocity-based masking in terms of background (BG) preservation and editing accuracy. Higher is better for BG-PSNR, BG-SSIM, and FiVE-Acc. Lower is better for BG-LPIPS. Bold indicates the best result among the Dual-PAG variants.}
\label{tab:localization}
\renewcommand{\arraystretch}{1.0}
\setlength{\tabcolsep}{3.51pt}
\vspace{0.01pt}
\resizebox{\columnwidth}{!}{\scriptsize%
\begin{tabular}{lcccc}
\toprule
Method & BG-PSNR $\uparrow$ & BG-SSIM $\uparrow$ & BG-LPIPS $\downarrow$ & FiVE-Acc $\uparrow$ \\
\midrule
Baseline & 29.214 & 0.9432 & 0.0439 & 25.00 \\
Global & 22.265 & 0.8239 & 0.1482 & 55.77 \\
Attention Mask & \textbf{27.222} & \textbf{0.9383} & \textbf{0.0532} & 50.00 \\
Velocity Mask & 24.794 & 0.9037 & 0.0823 & \textbf{57.69} \\
\bottomrule
\end{tabular}%
}\par\vspace{-11.58pt}
\end{table}

\paragraph{Comparison with CFG scaling.}
To examine whether increasing CFG strength can reproduce the effect of Dual-PAG, Tab.~\ref{tab:cfg-scaling} compares standard CFG, doubled CFG, and Dual-PAG. Doubling the CFG scale improves FiVE-Acc from 48.08 to 73.08, while Dual-PAG achieves the highest score of 76.92. In the car-to-truck example in Fig.~\ref{fig:cfg}, stronger CFG retains residual car-like geometry, whereas Dual-PAG forms a more distinct truck cargo bed. This suggests that Dual-PAG may provide structure-specific corrections beyond simply increasing guidance strength.

\vspace{3.5pt}
\paragraph{Spatial localization.}
The localization results in Tab.~\ref{tab:localization} show that the baseline achieves strong background preservation but a low FiVE-Acc of 25.00. Global PAG increases FiVE-Acc to 55.77 but reduces BG-PSNR to 22.265. Attention masking improves BG-PSNR to 27.222, while velocity masking achieves the highest FiVE-Acc of 57.69.

\vspace{2.5pt}
\section{Conclusion}
\label{sec:conclusion}

We presented Dual-PAG, a bidirectional perturbed-attention guidance framework for inversion-free video editing that combines source-residue suppression and target-structure enhancement with text-derived localization. Experiments across five editing backbones demonstrate consistent improvements in object replacement accuracy, while qualitative results show reduced source residue and improved target geometry.

\section*{LLM Usage Statement}

We used ChatGPT to assist with manuscript drafting, language editing, and refinement of figure and table captions, as well as discussions of experimental design and result interpretation. The authors take full responsibility for the research, experimental results, and all scientific claims presented in this paper.

{
    \small
    \bibliographystyle{ieeenat_fullname}
    \bibliography{refs}
}

\clearpage
\setcounter{section}{0}
\setcounter{subsection}{0}
\setcounter{figure}{0}
\setcounter{table}{0}
\setcounter{equation}{0}
\setcounter{footnote}{0}
\renewcommand{\theHsection}{S.\arabic{section}}
\renewcommand{\theHfigure}{S.\arabic{figure}}
\renewcommand{\theHtable}{S.\arabic{table}}
\renewcommand{\theHequation}{S.\arabic{equation}}
\renewcommand{\theHfootnote}{S.\arabic{footnote}}
\renewcommand{\theHsubsection}{S.\arabic{section}.\arabic{subsection}}
\renewcommand{\thetitle}{Dual-PAG: Bidirectional Perturbed-Attention Guidance\\for Residue-Free Video Editing}

\maketitlesupplementary

\noindent This supplementary material complements the main paper as follows.
\begin{itemize}[leftmargin=*,itemsep=1pt,topsep=2pt]
\item \cref{S:sec:impl}: implementation details and evaluation clips.
\item \cref{S:sec:metrics}: the VORA protocol.
\item \cref{S:sec:qual}: qualitative results, including FlowAnchor (\cref{S:sec:qual-fa}).
\item \cref{S:sec:strength}: PAG strengths.
\item \cref{S:sec:sign}: PAG signs.
\item \cref{S:sec:sched}: PAG scheduling and cost.
\item \cref{S:sec:limit}: limitations.
\end{itemize}
Unless stated otherwise, ``Baseline'' denotes the original editing method with PAG disabled and ``Dual'' (``+Ours'' in the figures) the method with Dual-PAG.

\section{Implementation Details}\label{S:sec:impl}
\subsection{Common setup}\label{S:sec:common}
All five editing methods, Wan-Edit~\cite{S:li2025five} (FlowEdit~\cite{S:kulikov2025flowedit} adapted to video), FlowAlign~\cite{S:kim2025flowaligntrajectoryregularizedinversionfreeflowbased}, FlowDirector~\cite{S:li2025flowdirector0}, FlowAnchor~\cite{S:chen2026flowanchor}, and VEFlow~\cite{S:zhang2025veflow}, are built on Wan2.1-T2V-1.3B~\cite{S:wan2025wan} and generate $832\times480$ videos.

Across all five methods, Dual-PAG perturbs the self-attention~\cite{S:vaswani2017attention} of DiT~\cite{S:peebles2023diT} blocks $\{14,16,18,20\}$ by replacing the attention map with the identity matrix, as in PAG~\cite{S:ahn2024self} (\textcolor{cvprblue}{Eq.~(5)}). At each step where Dual-PAG is applied, the Target-PAG correction is added and the Source-PAG correction is subtracted, weighted by $\ltar$ and $\lsrc$, respectively. Both corrections are spatially restricted using a velocity-discrepancy mask derived from the difference between the source- and target-conditioned predictions~\cite{S:chen2026flowanchor,S:couairon2023diffedit}.

The velocity mask is obtained by computing the channel-wise norm of the velocity discrepancy at each position and normalizing it by its maximum plus $10^{-8}$. Unless otherwise specified, the same mask construction procedure is used across all editing methods. The APG~\cite{S:sadat2025eliminating} projection computes a single inner product over channels, frames, and spatial positions, with a denominator of $\|D\|^2+10^{-8}$. PAG uses the source and target prompts associated with each edit.

All five methods obtain their timesteps from the UniPC scheduler~\cite{S:zhao2023unipc}. Wan-Edit uses UniPC updates, whereas the other four methods use Euler updates, following their respective implementations. For each method, we compare the original editing pipeline (Baseline) with its Dual-PAG counterpart (Dual) under identical inference configurations, except for the addition of Dual-PAG. The method-specific inference settings and PAG strengths are described below.

\paragraph{Wan-Edit.} We set $\lsrc/\ltar=0.6/0.8$ and use a 50-step sampling schedule with a shift of 5, source and target CFG~\cite{S:ho2021classifierfree} scales of 3 and 6, respectively, and a random seed of 30. The editing process is performed over the last 35 steps.

\paragraph{FlowAlign.} We set $\lsrc/\ltar=0.6/0.8$ and use a 50-step sampling schedule with a shift of 3 and a target CFG scale of 6. The editing process is performed over the last 35 steps. The random seed is not fixed, following the original implementation.

\paragraph{FlowDirector.} We set $\lsrc/\ltar=0.1/0.5$ and use a 20-step sampling schedule with a shift of 12, source and target CFG scales of 3 and 6, respectively, and a random seed of 42. The method-specific parameters are set to $n_{\max}=15$, $n_{\mathrm{avg}}=1$, and $\omega=2.75$. The editing process is performed over the last 15 steps.

\paragraph{FlowAnchor.} We set $\lsrc/\ltar=0.1/0.5$ and use a 25-step sampling schedule with a shift of 3, a target CFG scale of 1.0, and a random seed of 42. We use the official implementation (commit \texttt{68bc1e4}) with its example configuration, including a row/column strength of 0.3. The editing process is performed over the last 23 steps, and Dual-PAG is applied after AMM.

\paragraph{VEFlow.} We set $\lsrc/\ltar=0.3/0.5$ and use a 50-step sampling schedule with a shift of 5, source and target CFG scales of 1.5 and 5, respectively, and a random seed of 42. As the official code is unavailable, we implement VEFlow ourselves. The editing process is performed over the last 45 steps. Following the flow modulation schedule, Dual-PAG is applied during steps 6--25, while steps 26--50 use the unmodulated velocity.

\subsection{Evaluation clips and prompts}\label{S:sec:clips}
The PAG strength and sign experiments (\cref{S:sec:strength,S:sec:sign}) use the 26 non-rigid replacement edits 0075--0100 of FiVE-Bench; \cref{S:tab:clips} lists their source and target prompts.
% Table 1: FiVE-Bench non-rigid clips 0075-0100 and their prompts
\begin{table*}[!p]
\centering
\scriptsize
\setlength{\tabcolsep}{3pt}
\renewcommand{\arraystretch}{1.02}
\caption{FiVE-Bench~\cite{S:li2025five} non-rigid edits 0075--0100: source and target prompts. Clip 0096 also changes the background from coast to space.}
\label{S:tab:clips}
\begin{tabular}{@{}l>{\raggedright\arraybackslash}p{0.11\textwidth}>{\raggedright\arraybackslash}p{0.39\textwidth}>{\raggedright\arraybackslash}p{0.39\textwidth}@{}}
\toprule
ID & Edit & Source prompt & Target prompt \\
\midrule
0075 & bicycle $\to$ skateboard & A bicycle is rolling steadily along a cobblestone street, with historic buildings and flower boxes lining the road. The camera remains fixed, capturing the bicycle's smooth motion. & A skateboard is gliding steadily along a cobblestone street, with historic buildings and flower boxes lining the road. The camera remains fixed, capturing the skateboard's smooth motion. \\
0076 & rabbit $\to$ drone & A rabbit is hopping quickly through a meadow, with wildflowers and tall grass swaying in the breeze. The camera remains fixed, focusing on the rabbit's rapid movements. & A drone is buzzing quickly through a meadow, with wildflowers and tall grass swaying in the breeze. The camera remains fixed, focusing on the drone's rapid movements. \\
0077 & hawk $\to$ paraglider & A hawk is soaring majestically over a rocky canyon, with the sun casting long shadows on the ground. The camera quickly tilts upward to track the hawk's flight. & A paraglider is soaring majestically over a rocky canyon, with the sun casting long shadows on the ground. The camera quickly tilts upward to track the paraglider's flight. \\
0078 & cat $\to$ ferret & A cat is pouncing playfully on a toy in a cozy living room, with a sofa and a window in the background. The camera remains fixed, focusing on the cat's playful behavior. & A ferret is darting playfully around a toy in a cozy living room, with a sofa and a window in the background. The camera remains fixed, focusing on the ferret's playful behavior. \\
0079 & bus $\to$ hovercraft & A bus is driving steadily through a rainy city street, with wet pavement and glowing streetlights. The camera slowly follows the bus as it moves through the scene. & A hovercraft is gliding steadily through a rainy city street, with wet pavement and glowing streetlights. The camera slowly follows the hovercraft as it moves through the scene. \\
0080 & motorcycle $\to$ cheetah & A motorcycle is speeding along a winding mountain road, with cliffs and trees lining the route. The camera quickly follows the motorcycle as it zooms past. & A cheetah is sprinting along a winding mountain path, with cliffs and trees lining the route. The camera quickly follows the cheetah as it zooms past. \\
0081 & horse $\to$ car & A horse is galloping powerfully across a sandy beach, with waves crashing and seagulls flying overhead. The camera remains fixed, capturing the horse's dynamic motion. & A car is driving powerfully across a sandy beach, with waves crashing and seagulls flying overhead. The camera remains fixed, capturing the dolphin's dynamic motion. \\
0082 & tram $\to$ sleigh & A tram is moving steadily through a snowy city street, with holiday decorations and lights lining the road. The camera slowly follows the tram as it passes by. & A sleigh is gliding steadily through a snowy city street, with holiday decorations and lights lining the road. The camera slowly follows the sleigh as it passes by. \\
0083 & boat $\to$ swan & A boat is sailing smoothly across a calm river, with trees and a small dock in the background. The camera remains fixed, capturing the boat's serene motion. & A swan is gliding smoothly across a calm river, with trees and a small dock in the background. The camera remains fixed, capturing the swan's serene motion. \\
0084 & squirrel $\to$ monkey & A squirrel is climbing quickly up a tree trunk, with leaves and branches in the background. The camera quickly tilts upward to follow the squirrel's ascent. & A monkey is swinging quickly up a tree trunk, with leaves and branches in the background. The camera quickly tilts upward to follow the monkey's ascent. \\
0085 & tram $\to$ horse-drawn carriage & A tram is moving steadily through a city square, with fountains and statues in the background. The camera slowly follows the tram as it passes by. & A horse-drawn carriage is moving steadily through a city square, with fountains and statues in the background. The camera slowly follows the carriage as it passes by. \\
0086 & red sports car $\to$ rocket & A red sports car is speeding down a winding mountain road with pine trees lining the sides. The camera remains fixed, capturing the car's swift motion. & A rocket is launching up a winding mountain path with pine trees lining the sides. The camera remains fixed, capturing the rocket's swift ascent. \\
0087 & seagull $\to$ kite & A seagull is gliding effortlessly over the ocean waves under a bright blue sky. The camera tracks the bird's flight smoothly. & A kite is soaring effortlessly over the ocean waves under a bright blue sky. The camera tracks the kite's flight smoothly. \\
0088 & cyclist $\to$ rollerblader & A cyclist is pedaling vigorously along a tree-lined path in a city park. The camera follows the cyclist at a steady pace. & A rollerblader is gliding vigorously along a tree-lined path in a city park. The camera follows the rollerblader at a steady pace. \\
0089 & dog $\to$ seal & A dog is wagging its tail excitedly while sitting on a sandy beach with waves crashing in the background. The camera remains fixed, focusing on the dog's joyful expression. & A seal is clapping its flippers excitedly while lounging on a sandy beach with waves crashing in the background. The camera remains fixed, focusing on the seal's joyful expression. \\
0090 & deer $\to$ snowmobile & A deer is bounding through a snowy forest, kicking up powdery snow with each leap. The camera follows the deer's movement with a smooth pan. & A snowmobile is racing through a snowy forest, kicking up powdery snow with each turn. The camera follows the snowmobile's movement with a smooth pan. \\
0091 & hawk $\to$ hot air balloon & A hawk is circling high above a rocky canyon under a clear blue sky. The camera tracks the bird's flight with a slow zoom. & A hot air balloon is drifting high above a rocky canyon under a clear blue sky. The camera tracks the balloon's flight with a slow zoom. \\
0092 & fox $\to$ robot & A fox is trotting cautiously through a snowy forest, leaving small paw prints behind. The camera follows the fox's movement with a slow pan. & A robot is navigating cautiously through a snowy forest, leaving small tracks behind. The camera follows the robot's movement with a slow pan. \\
0093 & helicopter $\to$ UFO & A helicopter is hovering above a dense jungle, its blades creating a strong downdraft. The camera remains fixed, capturing the helicopter's stationary position. & A UFO is hovering above a dense jungle, its lights creating a mysterious glow. The camera remains fixed, capturing the UFO's stationary position. \\
0094 & swan $\to$ paper boat & A swan is swimming gracefully across a still pond surrounded by reeds. The camera remains fixed, capturing the swan's elegant movements. & A paper boat is floating gracefully across a still pond surrounded by reeds. The camera remains fixed, capturing the paper boat's gentle movements. \\
0095 & crow $\to$ drone & A crow is perched on a branch, cawing loudly in a dense forest. The camera zooms in slowly to focus on the bird. & A drone is hovering above a branch, buzzing loudly in a dense forest. The camera zooms in slowly to focus on the drone. \\
0096 & car $\to$ spaceship & A car is driving along a winding coastal road with waves crashing against the cliffs below. The camera tracks the car's movement with a fast pan. & A spaceship is flying along a winding cosmic path with stars twinkling against the void below. The camera tracks the spaceship's movement with a fast pan. \\
0097 & bird $\to$ dragon & A bird is building a nest in a tree, carefully arranging twigs and leaves. The camera zooms in slowly to capture the bird's meticulous work. & A dragon is building a nest in a tree, carefully arranging twigs and leaves. The camera zooms in slowly to capture the dragon's meticulous work. \\
0098 & squirrel $\to$ bear & A squirrel is nibbling on a nut while perched on a tree branch in a quiet forest. The camera zooms in slowly to focus on the squirrel. & A bear is nibbling on a nut while perched on a tree branch in a quiet forest. The camera zooms in slowly to focus on the bear. \\
0099 & jogger $\to$ robot & A jogger is running along a path through a park, with colorful flowers blooming on either side. The camera follows the jogger's movement with a steady pan. & A robot is rolling along a path through a park, with colorful flowers blooming on either side. The camera follows the robot's movement with a steady pan. \\
0100 & deer $\to$ unicorn & A deer is drinking from a clear stream in a forest, with sunlight filtering through the trees. The camera zooms in slowly to capture the serene moment. & A unicorn is sipping from a clear stream in a forest, with sunlight filtering through the trees. The camera zooms in slowly to capture the magical moment. \\
\bottomrule
\end{tabular}
\end{table*}

\clearpage

\section{Evaluation Metrics}\label{S:sec:metrics}
\subsection{VORA}\label{S:sec:vora}
VORA uses a vision-language model (VLM) to assess object replacement. Unlike CLIP-T~\cite{S:radford2021clip}, it checks whether the target is clean, mixed with the source, or still the source. It reports three scores on a 0--100 scale.

\begin{itemize}[leftmargin=*,itemsep=1pt,topsep=2pt]
\item \emph{Residue-free}: how likely the edited object is judged a clean target without source traces. It is computed on crops around the source object.
\item \emph{Background}: how likely the background of the edited video is judged unchanged from the source video.
\item \emph{Overall}: a pairwise preference between the Base and Dual results for the same edit, so that the two scores sum to 100.
\end{itemize}

VORA uses Qwen2-VL-7B-Instruct~\cite{S:wang2024qwen2vlenhancingvisionlanguagemodels} and reads the answer probabilities from the first output token instead of sampling an answer, following UVE~\cite{S:NEURIPS2025_1874f129}.

\paragraph{Definition.} Let $S$ be the source video and $V\in\{B,D\}$ an edited video, where $B$ and $D$ are the Base and Dual results for the same edit.

\noindent\textit{Answer probabilities.} Given input images $\mathcal I$ and a question $q$ with answer options $\Omega$, the VLM generates a single token, and we take the softmax distribution $p_\theta(\cdot\mid\mathcal I,q)$ of that token over the vocabulary. The probability of an option $\omega\in\Omega$ is the mass on the tokens of its answer, renormalized over the options:
\begin{equation}
P(\omega\mid\mathcal I,q)=
\frac{\sum_{v\in\mathcal V(\omega)}p_\theta(v\mid\mathcal I,q)}
{\sum_{\omega'\in\Omega}\sum_{v\in\mathcal V(\omega')}p_\theta(v\mid\mathcal I,q)}.
\label{S:eq:1}
\end{equation}
For letter or digit answers, $\mathcal V(\omega)$ contains the single-token encodings of the answer with and without a leading space. For yes/no answers, following UVE, $\mathcal V(\textit{yes})$ and $\mathcal V(\textit{no})$ are the vocabulary entries that equal ``yes'' and ``no'' up to case. No sampling is involved, so the scores are deterministic.

\noindent\textit{Frames and crops.} $S$ and $V$ are resized to $832\times480$ and truncated to their common length $n$, and we take $K=8$ evenly spaced frames $t_k=\lfloor k(n-1)/(K-1)\rfloor$, $k=0,\ldots,K-1$. For Residue-free and Overall, each frame is cropped around the object using the FiVE source-object mask $M_t$~\cite{S:li2025five}. The crop box is the bounding box of $M_t$, enlarged by $30\%$ of its width and height on every side, widened to at least $200$\,px per side, and clipped to the frame. The same box is applied to $S_t$, $B_t$, and $D_t$. Each crop is upscaled with bicubic interpolation so that its shorter side is $672$\,px, and is passed to the VLM with at most $480\times480$ pixels. If the mask is empty, the full frame is used. We denote the crop of frame $V_t$ by $\mathcal C(V_t)$.

\noindent\textit{Residue-free.} For each frame, the VLM sees a single crop $\mathcal C(V_t)$ of the edited video and no source image, and answers
\begin{quote}\small\ttfamily
Which best describes the main object in this image? A. $x$ B. $y$ C. $z$. Answer A, B or C.
\end{quote}
The three options are filled in with the object names from the FiVE annotations:
\begin{equation*}
\begin{aligned}
c&=\text{``a clean }\langle\textit{target}\rangle\text{''},\\
m&=\text{``a mix of a }\langle\textit{target}\rangle\\
 &\qquad\text{and a }\langle\textit{source}\rangle\text{''},\\
s&=\text{``a }\langle\textit{source}\rangle\text{''}.
\end{aligned}
\end{equation*}
To cancel a preference for a particular letter, each crop is queried with two option orders, $\pi_1:(x,y,z)=(c,m,s)$ and $\pi_2:(x,y,z)=(s,m,c)$. With $P_\pi(\cdot\mid\mathcal C(V_t))$ denoting the option probabilities of \cref{S:eq:1} under order $\pi$,
\begin{equation}
\text{Residue-free}(V)=\frac{1}{2K}\sum_{k=0}^{K-1}\sum_{\pi\in\{\pi_1,\pi_2\}}P_\pi\big(c\mid\mathcal C(V_{t_k})\big).
\label{S:eq:2}
\end{equation}
\ie, one minus the probability that the object is judged a mixture or the source.

\noindent\textit{Background.} Background is judged on full, uncropped frames at their original resolution. From each of $S$ and $V$, we take $K=8$ evenly spaced frames over that video's own length, $S_{u_k}$ and $V_{v_k}$, and pair them in order. For each pair, the VLM sees the source frame followed by the edited frame, each with at most $640\times480$ pixels, and answers
\begin{quote}\small\ttfamily
The first image is a frame from a source video; the second is the corresponding frame from an edited version. Ignoring the main subject, is the background and surrounding scene kept the same? Answer yes or no.
\end{quote}
The score is the probability of \textit{yes} averaged over the pairs:
\begin{equation}
\text{Background}(V)=\frac{1}{K}\sum_{k=0}^{K-1}P\big(\textit{yes}\mid S_{u_k},V_{v_k}\big).
\label{S:eq:3}
\end{equation}

\noindent\textit{Overall.} For each frame, the VLM sees three crops, the source followed by the two edits, and answers
\begin{quote}\small\ttfamily
Image 1 is a frame from the original video. Images 2 and 3 show the same moment after two different edits, both aiming for: "$\langle$target prompt$\rangle$". Overall, which edit is better? Answer 2 or 3.
\end{quote}
To cancel position bias, write $S_k=\mathcal C(S_{t_k})$, $B_k=\mathcal C(B_{t_k})$, and $D_k=\mathcal C(D_{t_k})$. Let $p_k^{(1)}=P(\texttt{2}\mid S_k,D_k,B_k)$ and $p_k^{(2)}=P(\texttt{3}\mid S_k,B_k,D_k)$ be the probabilities of choosing $D$ under the two image orders. The score is
\begin{equation}
\text{Overall}(D)=\frac{1}{2K}\sum_{k=0}^{K-1}\big(p_k^{(1)}+p_k^{(2)}\big).
\label{S:eq:4}
\end{equation}
By construction, $\text{Overall}(B)=1-\text{Overall}(D)$.

\noindent\textit{Reporting.} All three scores are multiplied by $100$ and averaged over the evaluated videos. Residue-free and Background are computed for $B$ and $D$ independently, so their two scores do not sum to $100$ and are compared through their difference. Overall is a single comparison between $B$ and $D$, so its two scores sum to $100$.
\begin{table}[!htbp]
\centering
\setlength{\tabcolsep}{3pt}
\caption{PAG strength (clips of \cref{S:tab:clips}, $n{=}26$ per row). Within each backbone, the first block varies $\lsrc$ and the second $\ltar$; the reference ($\dagger$) is listed once and, within each backbone, the highest value of each metric is in bold. Baseline is the backbone without \ours. FiVE-Acc is a percentage and VORA Residue-free is on a 0--100 scale.}
\label{S:tab:strength}
\resizebox{\columnwidth}{!}{%
\begin{tabular}{@{}llccccc@{}}
\toprule
Backbone & $\lsrc/\ltar$ & CLIP-T$\uparrow$ & CLIP-F$\uparrow$ & PickScore$\uparrow$ & FiVE-Acc$\uparrow$ & \begin{tabular}[c]{@{}c@{}}VORA\\Res.-free$\uparrow$\end{tabular} \\
\midrule
\multirow{8}{*}{Wan-Edit} & Baseline & 0.2585 & 0.9684 & 19.76 & 26.92 & 4.9 \\
\cmidrule(l){2-7}
  & 0 / 0.8 & 0.2737 & \textbf{0.9688} & 19.79 & 36.54 & 7.4 \\
  & 0.3 / 0.8 & 0.2807 & 0.9677 & 19.94 & 42.31 & 9.6 \\
  & 0.6 / 0.8$^\dagger$ & 0.2867 & 0.9682 & 20.03 & \textbf{51.92} & 9.3 \\
  & 0.9 / 0.8 & \textbf{0.2892} & 0.9667 & \textbf{20.11} & \textbf{51.92} & 9.9 \\
\cmidrule(l){2-7}
  & 0.6 / 0 & 0.2715 & 0.9617 & 19.71 & 26.92 & 6.5 \\
  & 0.6 / 0.4 & 0.2823 & 0.9654 & 19.99 & \textbf{51.92} & 8.4 \\
  & 0.6 / 1.2 & 0.2856 & 0.9686 & 19.93 & 48.08 & \textbf{11.1} \\
\midrule
\multirow{8}{*}{FlowDirector} & Baseline & 0.3087 & 0.9636 & 20.32 & 63.46 & 17.5 \\
\cmidrule(l){2-7}
  & 0 / 0.5 & 0.3175 & 0.9657 & 20.51 & 71.15 & 25.2 \\
  & 0.05 / 0.5 & 0.3176 & 0.9662 & 20.49 & 73.08 & 26.3 \\
  & 0.1 / 0.5$^\dagger$ & 0.3178 & 0.9664 & 20.51 & 71.15 & 26.6 \\
  & 0.2 / 0.5 & 0.3213 & 0.9654 & \textbf{20.55} & 73.08 & \textbf{26.7} \\
\cmidrule(l){2-7}
  & 0.1 / 0 & 0.3100 & 0.9634 & 20.31 & 65.38 & 18.7 \\
  & 0.1 / 0.25 & 0.3157 & 0.9649 & 20.44 & 69.23 & 24.7 \\
  & 0.1 / 1.0 & \textbf{0.3226} & \textbf{0.9671} & 20.51 & \textbf{76.92} & 25.7 \\
\bottomrule
\end{tabular}%
}

\end{table}

\begin{table}[!htbp]
\centering
\setlength{\tabcolsep}{3pt}
\caption{PAG signs (FiVE-Bench non-rigid 0075--0100, $n{=}26$). The reference is Dual-PAG with $\lsrc/\ltar=0.6/0.8$ on Wan-Edit and $0.1/0.5$ on FlowDirector. $T$ and $S$ denote the Target-PAG and Source-PAG terms; each signed row reverses the indicated terms. Within each backbone, the highest value of each metric is in bold. FiVE-Acc is a percentage; VORA Residue-free is on a 0--100 scale.}
\label{S:tab:sign}
\resizebox{\columnwidth}{!}{%
\begin{tabular}{@{}llccccc@{}}
\toprule
Backbone & Method & CLIP-T$\uparrow$ & CLIP-F$\uparrow$ & PickScore$\uparrow$ & FiVE-Acc$\uparrow$ & \begin{tabular}[c]{@{}c@{}}VORA\\Res.-free$\uparrow$\end{tabular} \\
\midrule
\multirow{5}{*}{Wan-Edit} & Baseline & 0.2585 & 0.9684 & 19.76 & 26.92 & 4.9 \\
   & $T-S$ (original) & \textbf{0.2867} & 0.9682 & \textbf{20.03} & \textbf{51.92} & \textbf{9.3} \\
   & $T+S$ & 0.2550 & 0.9689 & 19.49 & 21.15 & 4.7 \\
   & $-T-S$ & 0.2583 & 0.9633 & 19.07 & 15.38 & 7.6 \\
   & $-T+S$ & 0.2285 & \textbf{0.9719} & 19.58 & 3.85 & 1.2 \\
\midrule
\multirow{5}{*}{FlowDirector} & Baseline & 0.3087 & 0.9636 & 20.32 & 63.46 & 17.5 \\
   & $T-S$ (original) & \textbf{0.3178} & 0.9664 & \textbf{20.51} & \textbf{71.15} & \textbf{26.6} \\
   & $T+S$ & 0.3171 & \textbf{0.9670} & 20.50 & \textbf{71.15} & 24.3 \\
   & $-T-S$ & 0.2939 & 0.9594 & 19.76 & 36.54 & 9.7 \\
   & $-T+S$ & 0.2895 & 0.9594 & 19.81 & 34.62 & 7.7 \\
\bottomrule
\end{tabular}%
}
\vspace{0.4pt}% matches the column layout of the original
\end{table}

\begin{table}[!htbp]
\centering
\scriptsize
\setlength{\tabcolsep}{2.5pt}
\caption{\textbf{Ablation study on PAG scheduling.} Using FlowDirector, we compare early, late, uniform, and full-step PAG schedules to investigate the effect of guidance timing and frequency on editing performance. PAG Steps (\%) denotes the proportion of sampling steps at which PAG is applied. Higher values indicate better performance for all evaluation metrics.}
\label{S:tab:sched}
\resizebox{\columnwidth}{!}{
\begin{tabular}{lccccc}
\toprule
Schedule
& PAG Steps (\%)
& CLIP-T$\uparrow$
& CLIP-F$\uparrow$
& PickScore$\uparrow$
& FiVE-Acc$\uparrow$
 \\
\midrule
Baseline & 0   & 0.3410 & 0.9695 & 20.96 & 61.54 \\
Early   & 25  & 0.3425 & 0.9699 & 21.01 & 69.23 \\
Early   & 40  & \textbf{0.3432} & 0.9702 & \textbf{21.03} & 69.23 \\
Late    & 40  & 0.3408 & 0.9697 & 20.97 & 65.38 \\
Uniform & 40  & 0.3428 & 0.9691 & 20.99 & 63.46 \\
\midrule
Full    & 100 & 0.3425 & \textbf{0.9708} & \textbf{21.03} & \textbf{71.15} \\
\bottomrule
\end{tabular}  
}
\end{table}

\subsection{User Study}\label{S:sec:user}
% Figure 1: images and labels placed at the positions of the original layout
\begin{figure}[t]
  \setlength{\unitlength}{1bp}%
  \begin{picture}(236.25,287.644)
  \put(0,0){\includegraphics[width=236.237bp,height=287.644bp]{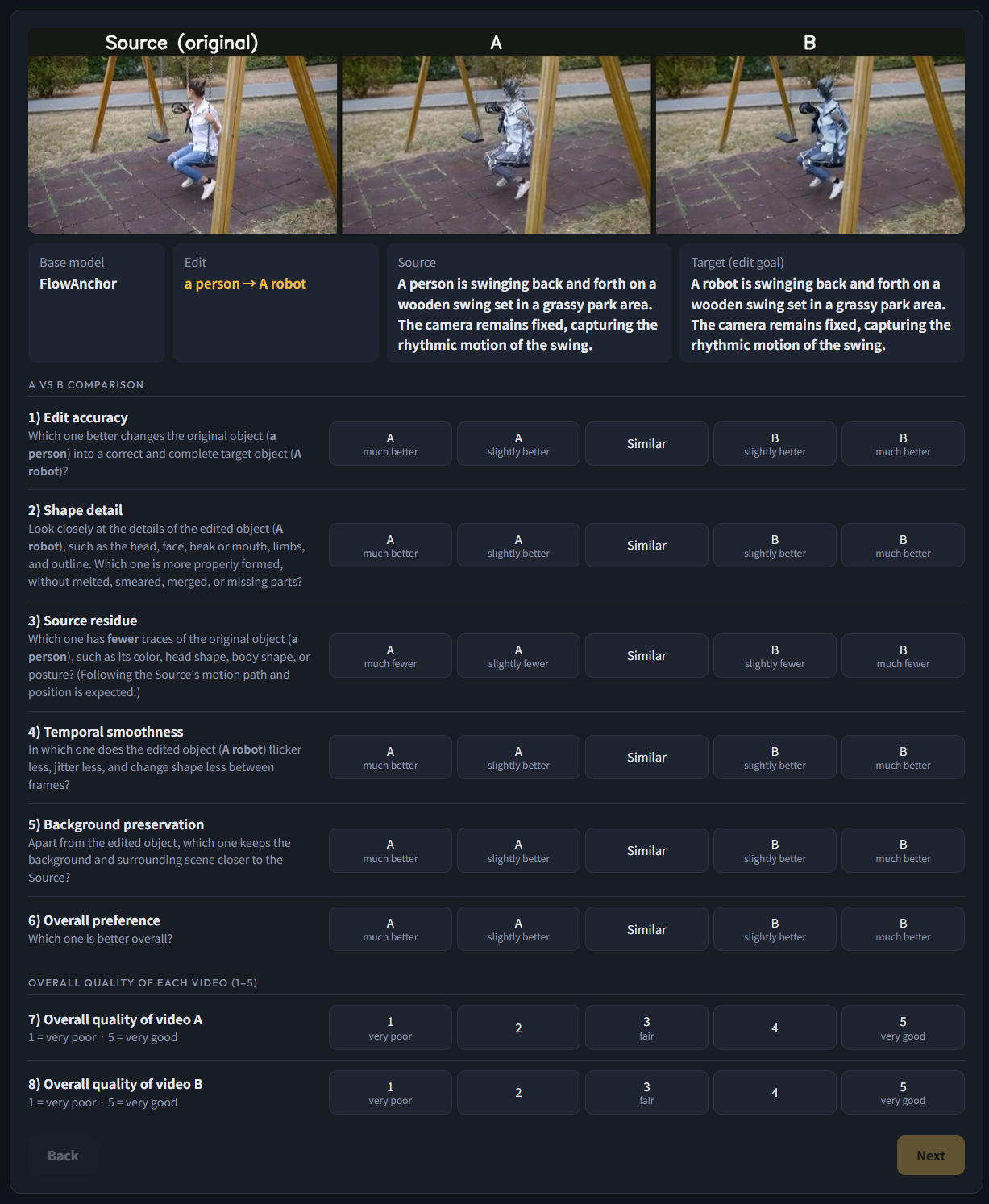}}
  \end{picture}\par
  \caption{\textbf{Example trial from the blind FiVE-Bench user study.} The requested edit replaces a person on a swing with a robot. Participants viewed the source video alongside two synchronized FlowAnchor edits labeled A and B, without knowing which used Dual-PAG. They compared the edits on six criteria, including which retained fewer visible traces of the person, and separately rated the overall quality of each edit on a five-point scale.}
  \label{S:fig:user-ui}
\end{figure}

% Figure 2: images and labels placed at the positions of the original layout
\begin{figure*}[t]
  \setlength{\unitlength}{1bp}%
  \begin{picture}(495,355.006)
  \put(0,0){\includegraphics[width=494.96bp,height=355.006bp]{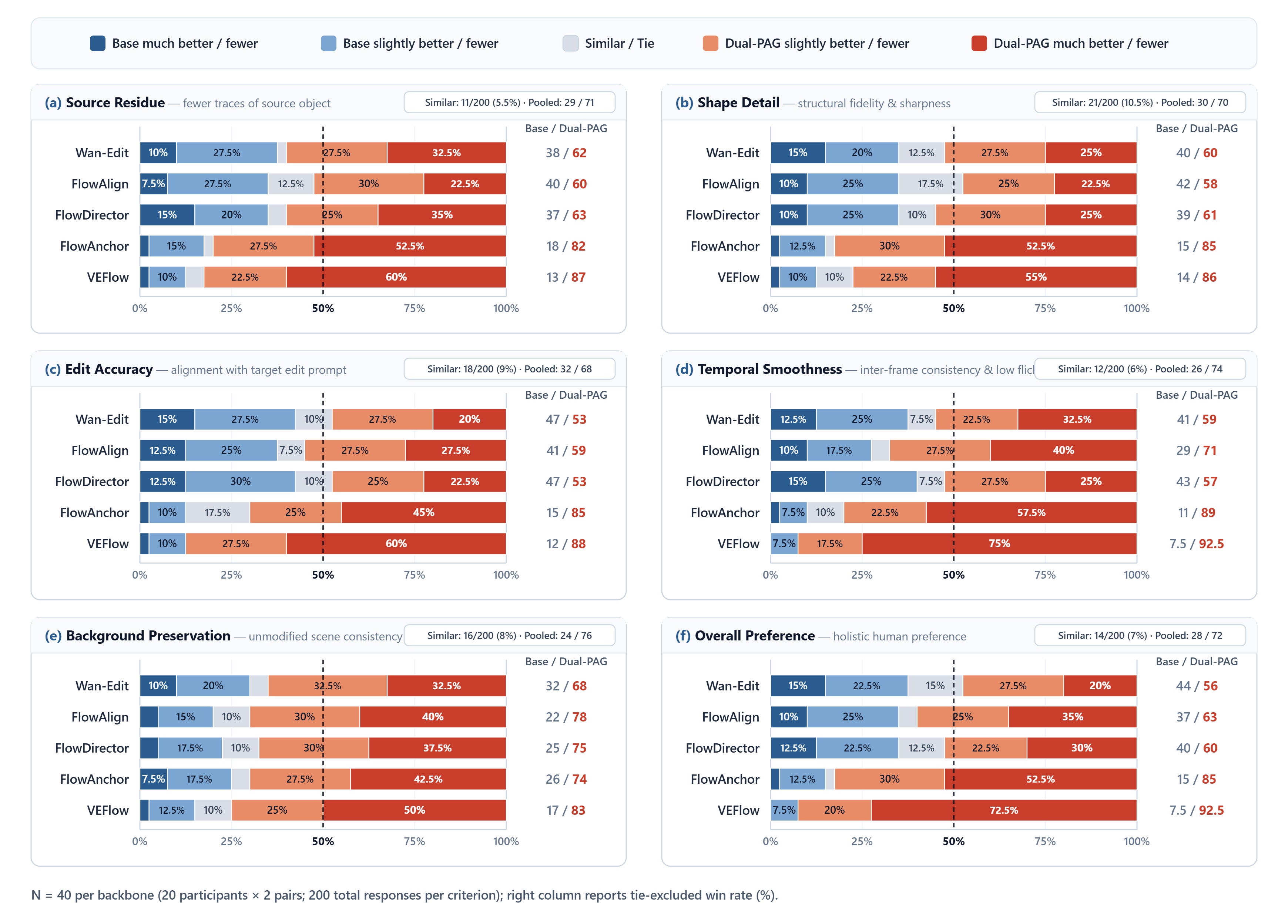}}
  \end{picture}\par
  \caption{\textbf{Human preferences across five video editing backbones.} Each bar summarizes 40 responses from 20 participants judging two edit pairs for one backbone and criterion. Light and dark blue indicate slight and strong preferences for the baseline, respectively. Orange and red indicate slight and strong preferences for Dual-PAG, respectively. Gray denotes a tie. The percentages on the right report Base / Dual-PAG preference shares for each backbone. The pooled shares at the top of each panel combine votes across all five backbones. Both exclude ties and count slight and strong preferences equally. In (a), a preference indicates that the selected edit retained fewer visible traces of the source object.}
  \label{S:fig:user-pref}
\end{figure*}

\paragraph{Participants and edit pairs.} Twenty computer vision experts took part in a blind A/B study of FiVE-Bench object replacements. For each of the five backbones, we randomly sampled one rigid and one non-rigid replacement from its eligible clips using seed 2026. The resulting 10 pairs used distinct source videos. Each pair compared the baseline and Dual-PAG outputs for the same source video and editing instruction.

\paragraph{Presentation.} As shown in \cref{S:fig:user-ui}, participants viewed the source video on the left, edit A in the center, and edit B on the right. The three videos looped in sync, and participants could pause playback or switch to full screen. The interface displayed the backbone name, the source and target objects, and both prompts. Participants did not know which edit used Dual-PAG. We randomly assigned Dual-PAG to A in five pairs and B in the other five. These assignments were fixed across participants, and we randomized the trial order for each participant.

\paragraph{Evaluation criteria.} For each pair, participants compared A and B on six criteria: edit accuracy, target-object detail, source residue, temporal consistency, background preservation, and overall preference. For source residue, we asked which edit retained fewer visible features of the source object, such as its color, head or body shape, or pose. The instructions clarified that following the source object's motion path or position was expected and should not count as residue. For each criterion, participants could express a slight or strong preference for either edit or judge the two similar. They also rated the overall quality of A and B separately on a scale from 1 (very poor) to 5 (very good).

\paragraph{Attention check and aggregation.} In addition to the 10 evaluation trials, we included one attention check that paired an edited video with its unedited source. We retained responses only from participants who selected the edited video as more accurate and excluded the check itself from all summaries. The stacked bars in \cref{S:fig:user-pref} show the distribution of all five response categories, including ties, for each backbone and each of the six criteria. To compute the preference shares shown to the right of each bar and in Table 2 of the main paper, we pooled votes across the corresponding edit pairs, counted each slight or strong preference as one vote, and excluded ties from the denominator. We computed the mean opinion score (MOS) for each method by averaging its individual 1--5 quality ratings across participants and edit pairs.

\subsection{Evaluation of Source Residue}\label{S:sec:residue}
\begin{table}[!t]
\centering
\caption{\textbf{VORA Residue-free scores on the 10 user-study edit pairs.} Base and Dual denote the baseline and Dual-PAG, respectively. Higher scores indicate cleaner target replacements. Dual-PAG scored higher on 8 of the 10 pairs.}
\label{S:tab:vora-user}
\small
\begin{tabular*}{\columnwidth}{@{}l@{\hspace{6pt}\extracolsep{\fill}}rrrrrr@{}}
\toprule
 & \multicolumn{2}{c}{\hspace*{-3pt}Sample 1} & \multicolumn{2}{c}{Sample 2} & \multicolumn{2}{c}{\hspace*{3pt}Mean} \\
\cmidrule(l{5pt}r{8pt}){2-3}\cmidrule(l{8pt}r{8pt}){4-5}\cmidrule(l{8pt}r{0pt}){6-7}
Backbone & Base & Dual & Base & Dual & Base & Dual \\
\midrule
Wan-Edit & 13.4 & \textbf{54.3} & \textbf{1.8} & 1.5 & 7.6 & \textbf{27.9} \\
FlowAlign & 4.1 & \textbf{4.9} & 2.3 & \textbf{4.3} & 3.2 & \textbf{4.6} \\
FlowDirector & \textbf{29.7} & 24.8 & 13.9 & \textbf{51.6} & 21.8 & \textbf{38.2} \\
FlowAnchor & 21.4 & \textbf{29.1} & 32.6 & \textbf{37.3} & 27.0 & \textbf{33.2} \\
VEFlow & 58.2 & \textbf{64.5} & 25.6 & \textbf{47.1} & 41.9 & \textbf{55.8} \\
\midrule
\multicolumn{5}{@{}l}{Mean over all 10 pairs} & 20.3 & \textbf{31.9} \\
\bottomrule
\end{tabular*}
\end{table}

\paragraph{Comparison with human residue judgments.} In the user study, participants judged which of two edits retained fewer traces of the source object. VORA scores each edit independently, so we compared the higher-scoring edit in each pair with the one preferred by the human majority. Of the 200 responses, 11 were ties, and 134 of the remaining 189 votes (70.9\%) favored Dual-PAG (panel (a) of \cref{S:fig:user-pref}). For each of the five backbones, Dual-PAG received a majority of the non-tied votes and had a higher mean Residue-free score than the baseline (\cref{S:tab:vora-user}). At the level of individual edit pairs, the human majority favored Dual-PAG on all 10 pairs, and VORA scored it higher on 8 of them, yielding 80\% agreement with the human majority.

\paragraph{Rationale for per-edit scoring.} In the user study, participants chose which of two edits retained fewer traces of the source object. Such a choice depends on both edits, whereas we want the Residue-free score of a given edit to have the same interpretation regardless of its competitor. Because a replacement is expected to occupy the source object's location, we use the source mask to locate the crop and assess the object's appearance from visible features such as its silhouette and texture. VORA evaluates each crop independently using three alternatives (clean target, source--target mixture, and source object). We take the clean-target probability, scaled to 0--100, as the Residue-free score and compare the resulting score difference with human preferences for the same pair.
% Figure 3: images and labels placed at the positions of the original layout
\begin{figure*}[p]
  \setlength{\unitlength}{1bp}%
  \begin{picture}(495,588.71)
  \put(2.824,547.177){\includegraphics[width=59.642bp,height=33.134bp]{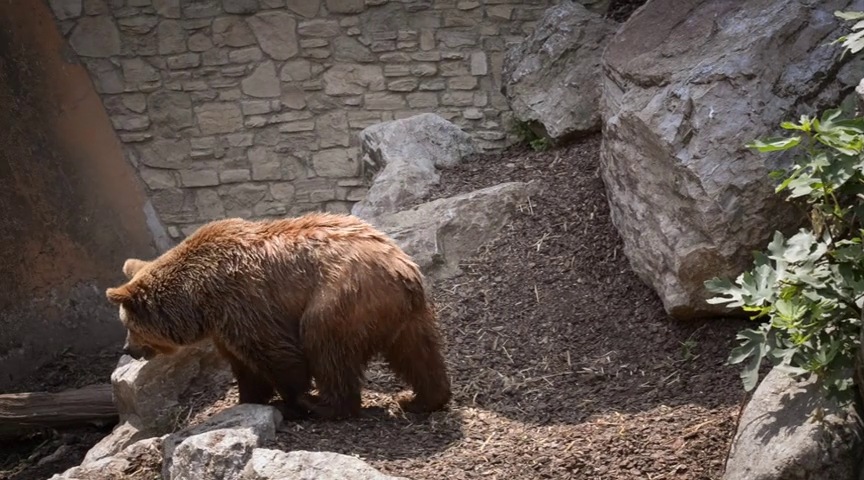}}
  \put(63.065,547.177){\includegraphics[width=59.642bp,height=33.134bp]{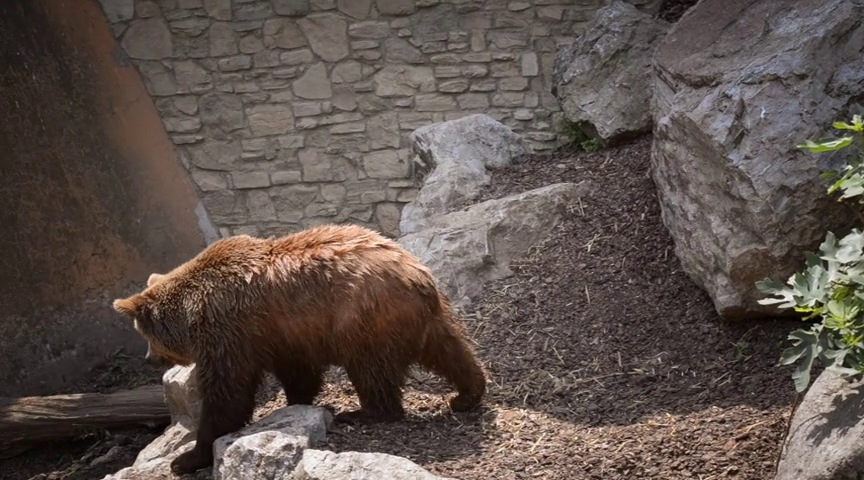}}
  \put(123.305,547.177){\includegraphics[width=59.642bp,height=33.134bp]{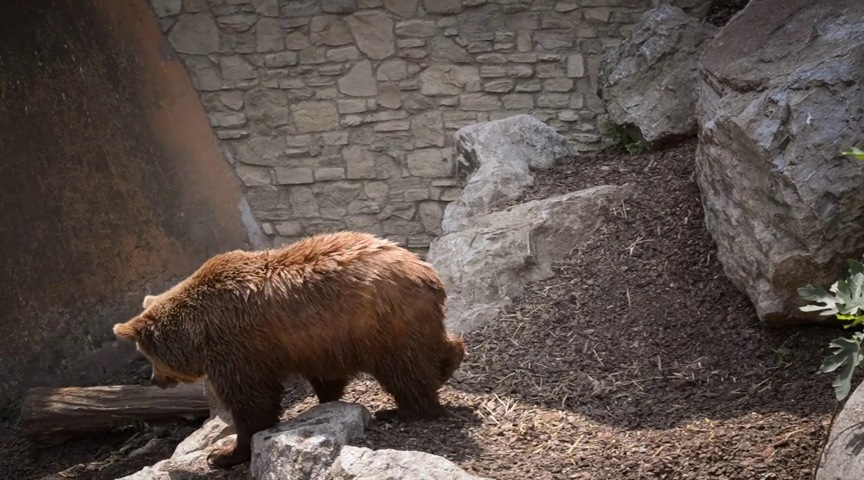}}
  \put(183.545,547.177){\includegraphics[width=59.642bp,height=33.134bp]{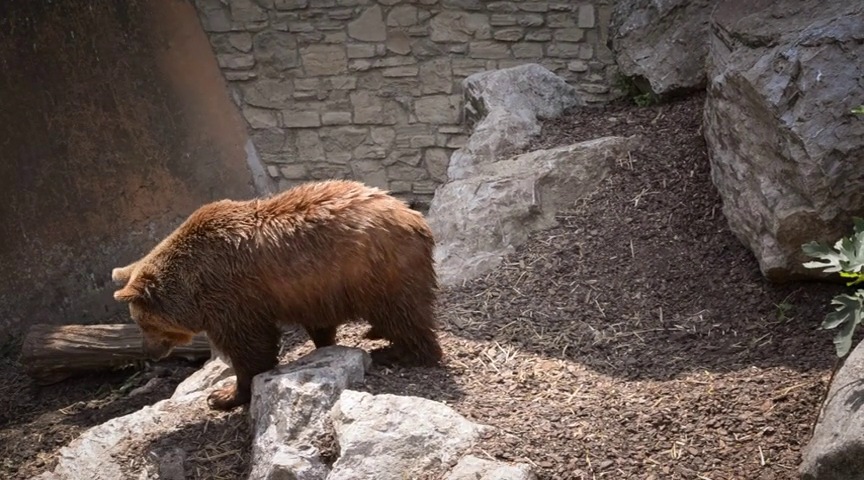}}
  \put(2.824,511.333){\includegraphics[width=59.646bp,height=34.411bp]{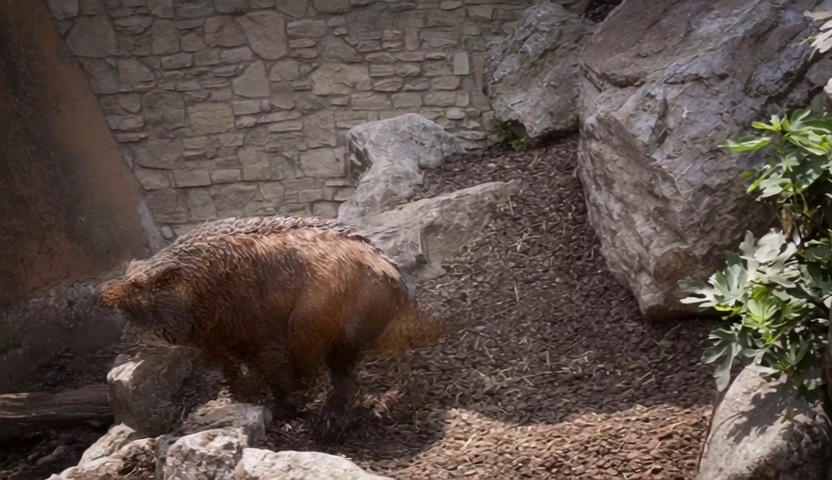}}
  \put(63.065,511.333){\includegraphics[width=59.646bp,height=34.411bp]{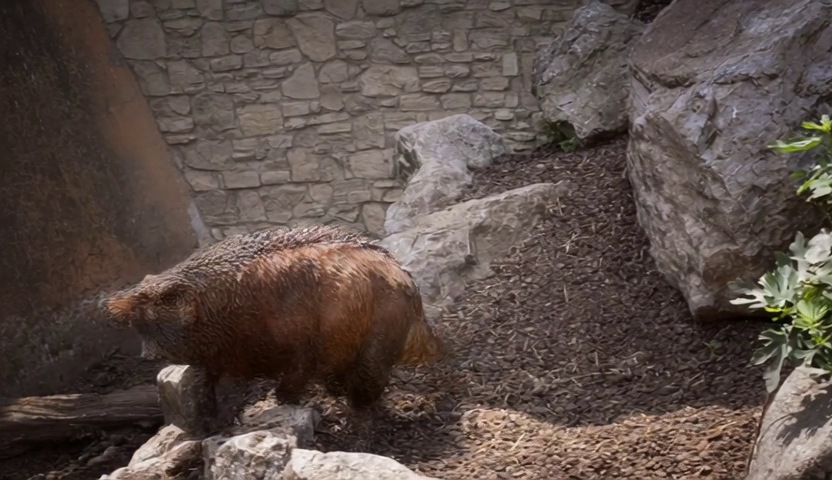}}
  \put(123.305,511.333){\includegraphics[width=59.646bp,height=34.411bp]{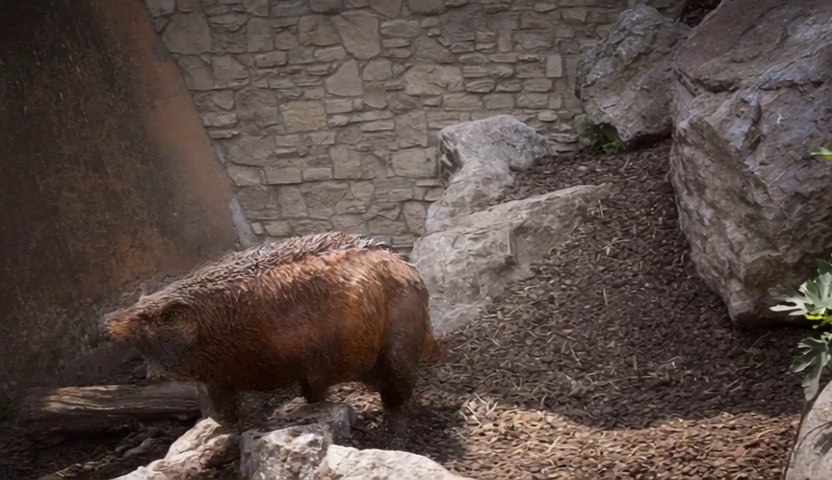}}
  \put(183.545,511.333){\includegraphics[width=59.646bp,height=34.411bp]{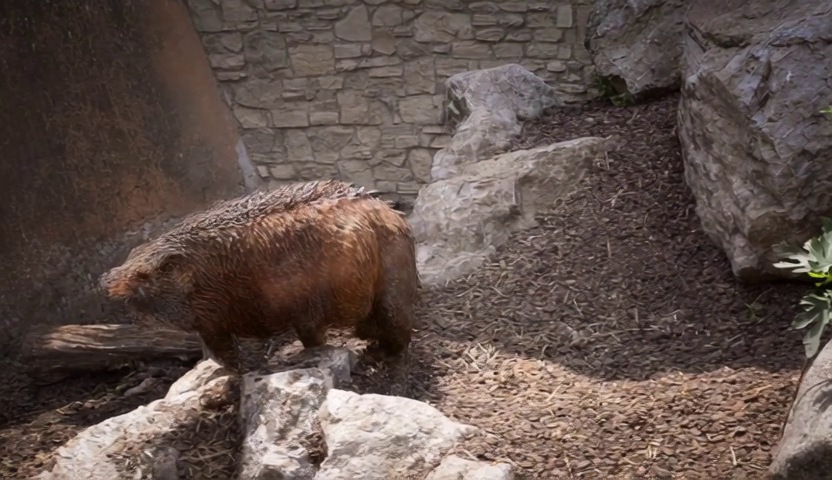}}
  \put(2.824,475.49){\includegraphics[width=59.646bp,height=34.411bp]{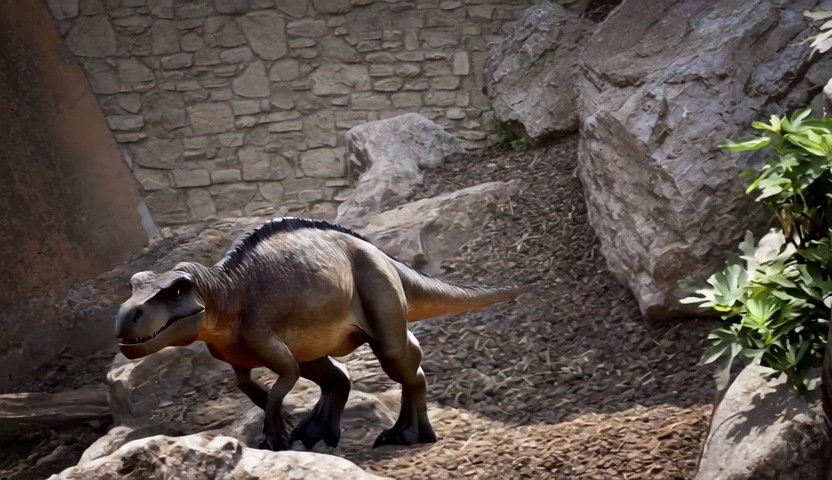}}
  \put(63.065,475.49){\includegraphics[width=59.646bp,height=34.411bp]{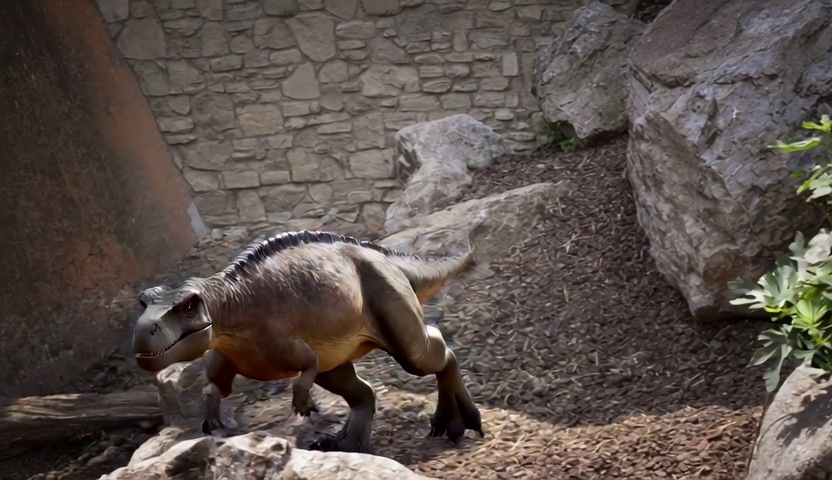}}
  \put(123.305,475.49){\includegraphics[width=59.646bp,height=34.411bp]{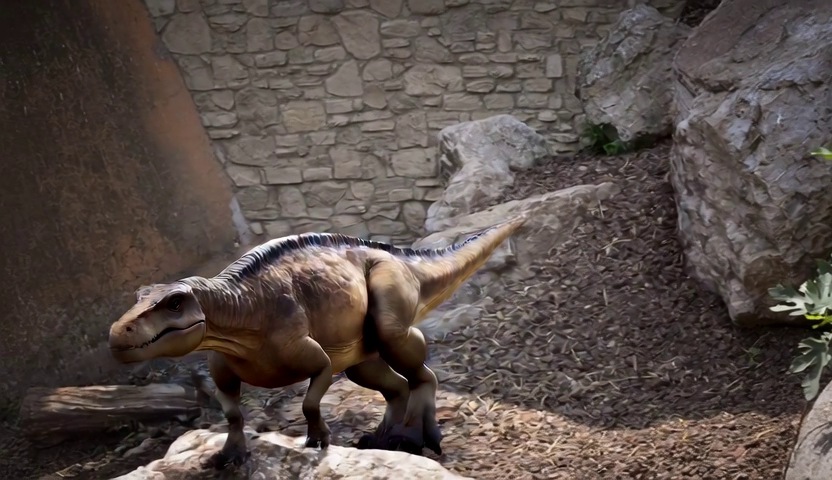}}
  \put(183.545,475.49){\includegraphics[width=59.646bp,height=34.411bp]{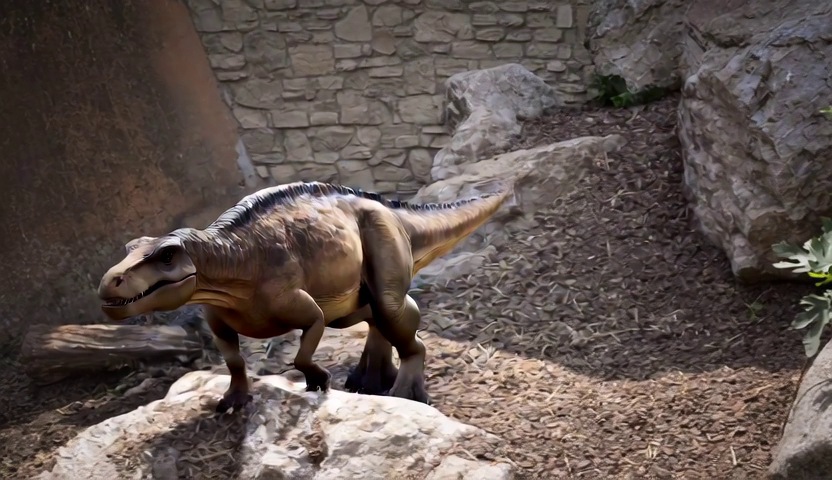}}
  \put(251.812,547.177){\includegraphics[width=59.642bp,height=33.134bp]{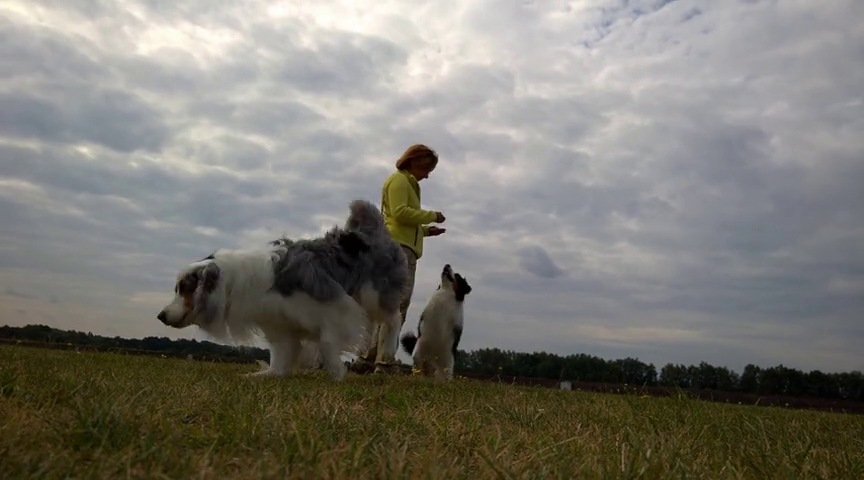}}
  \put(312.053,547.177){\includegraphics[width=59.642bp,height=33.134bp]{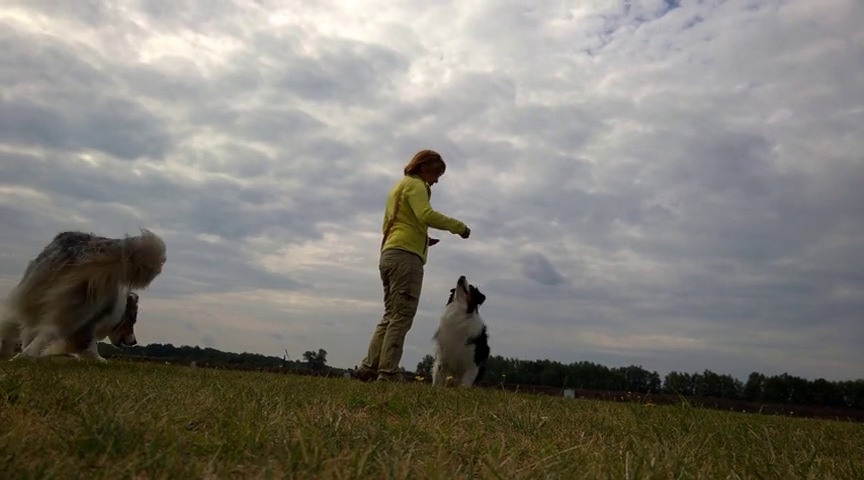}}
  \put(372.293,547.177){\includegraphics[width=59.642bp,height=33.134bp]{supp/figures/fig3/fig3_015.jpg}}
  \put(432.533,547.177){\includegraphics[width=59.642bp,height=33.134bp]{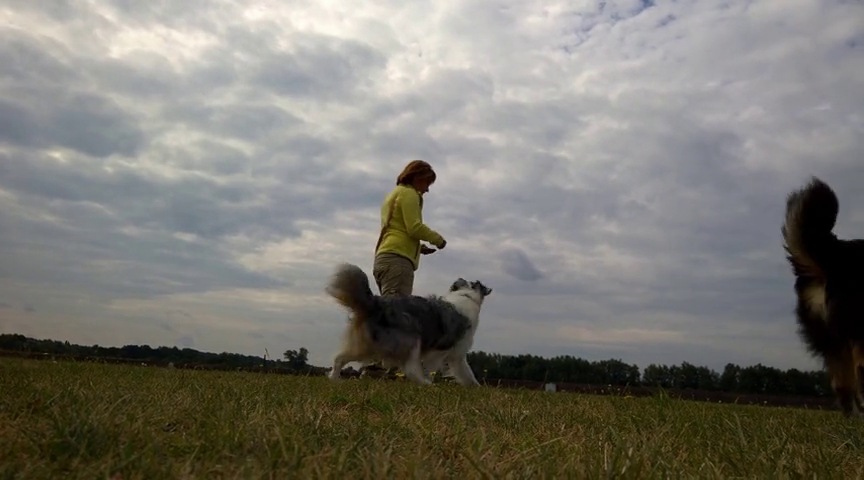}}
  \put(251.812,511.333){\includegraphics[width=59.646bp,height=34.411bp]{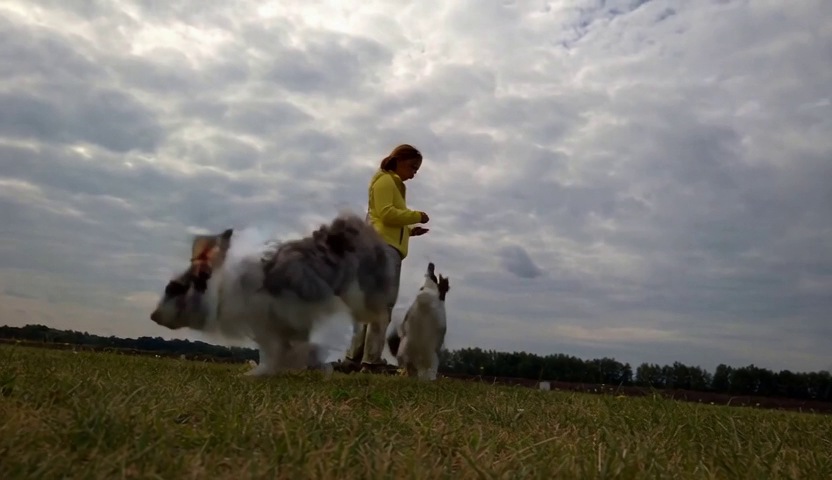}}
  \put(312.053,511.333){\includegraphics[width=59.646bp,height=34.411bp]{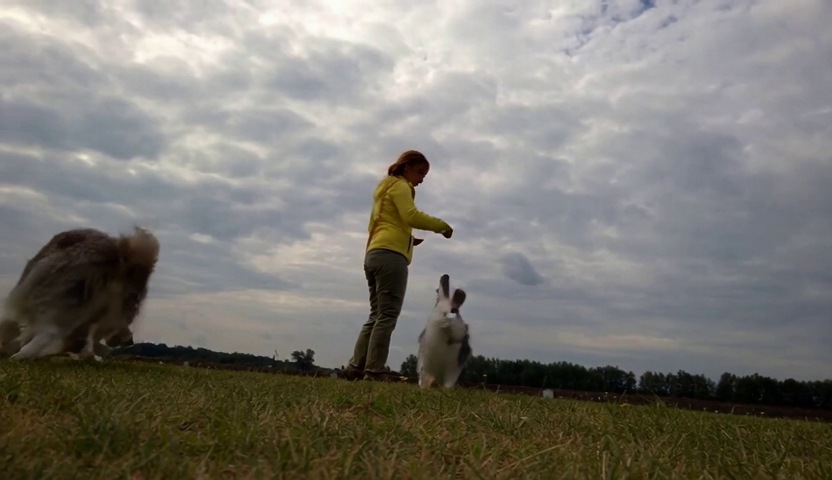}}
  \put(372.293,511.333){\includegraphics[width=59.646bp,height=34.411bp]{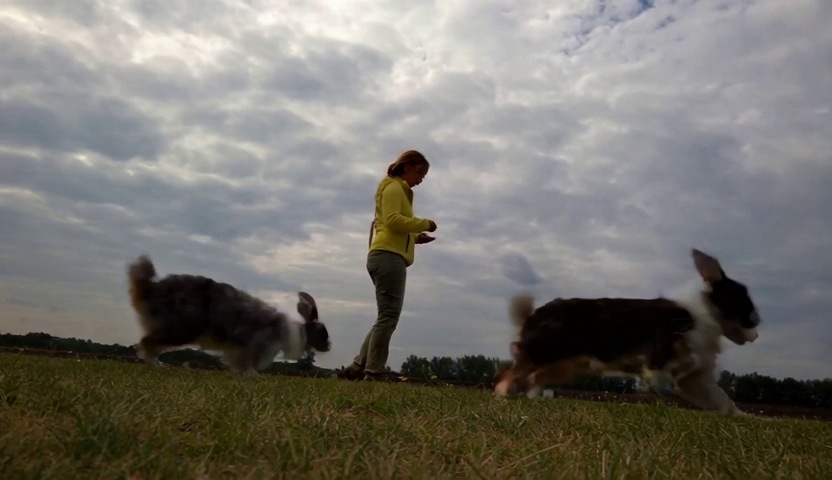}}
  \put(432.533,511.333){\includegraphics[width=59.646bp,height=34.411bp]{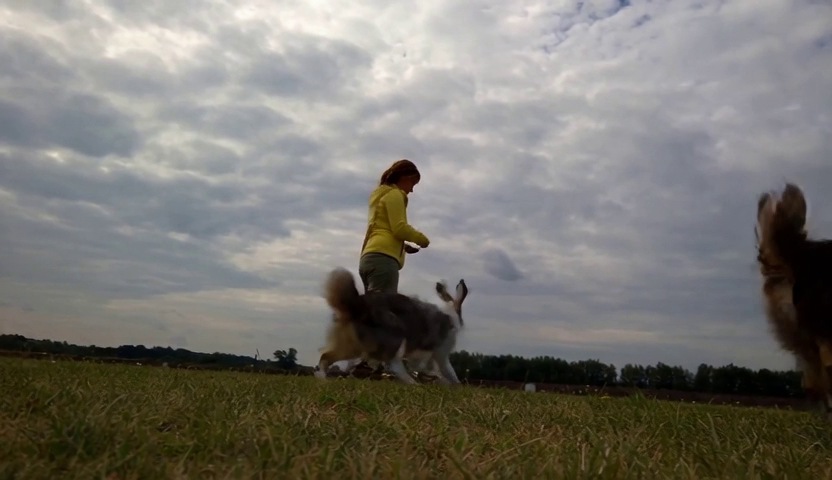}}
  \put(251.812,475.49){\includegraphics[width=59.646bp,height=34.411bp]{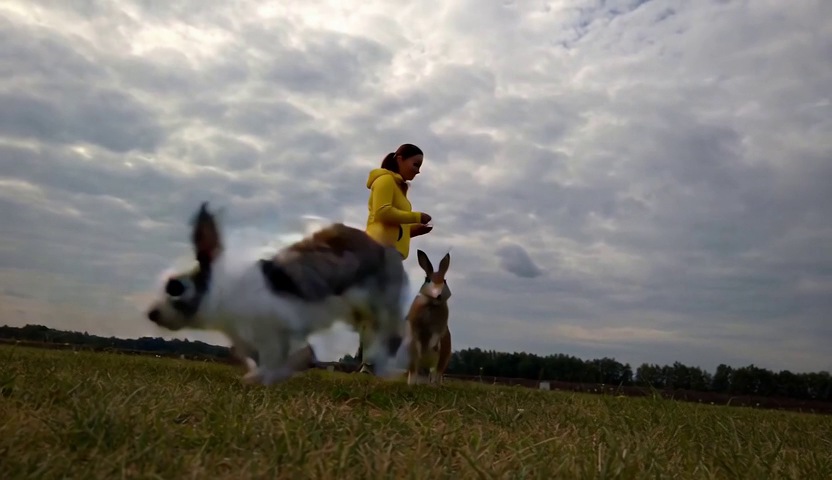}}
  \put(312.053,475.49){\includegraphics[width=59.646bp,height=34.411bp]{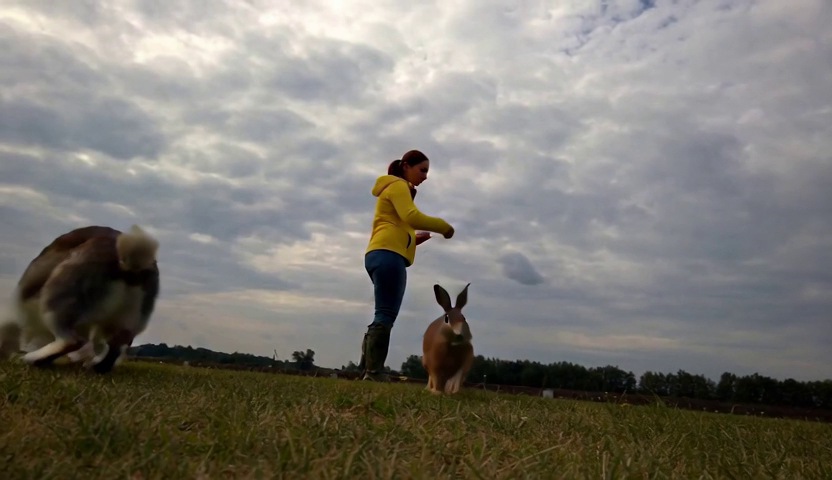}}
  \put(372.293,475.49){\includegraphics[width=59.646bp,height=34.411bp]{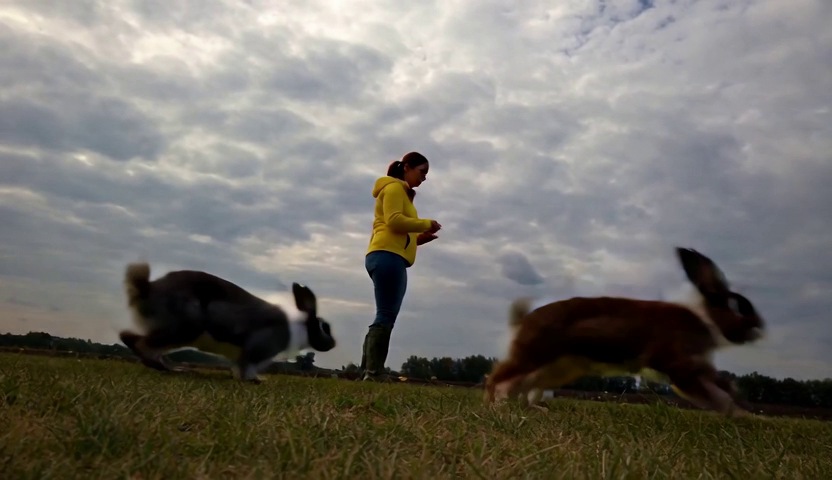}}
  \put(432.533,475.49){\includegraphics[width=59.646bp,height=34.411bp]{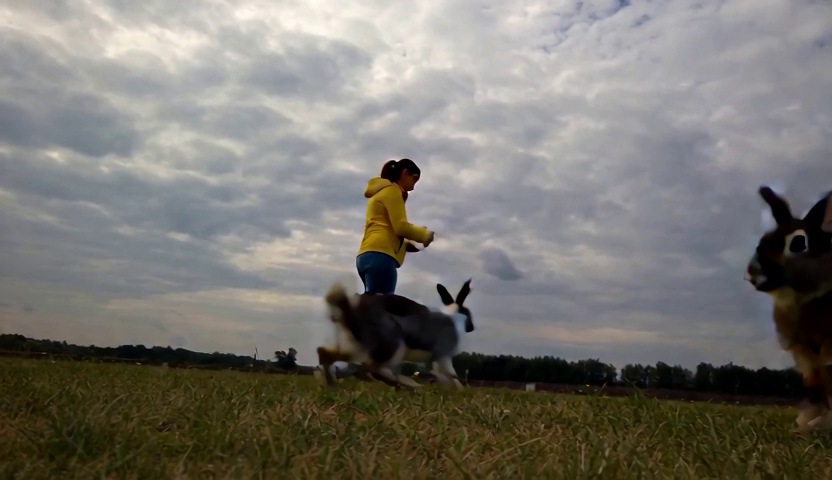}}
  \put(2.824,429.26){\includegraphics[width=59.642bp,height=33.134bp]{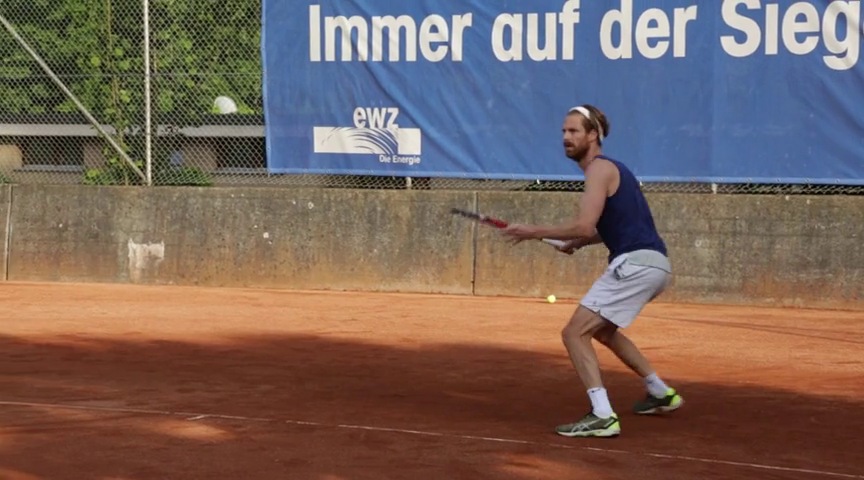}}
  \put(63.065,429.26){\includegraphics[width=59.642bp,height=33.134bp]{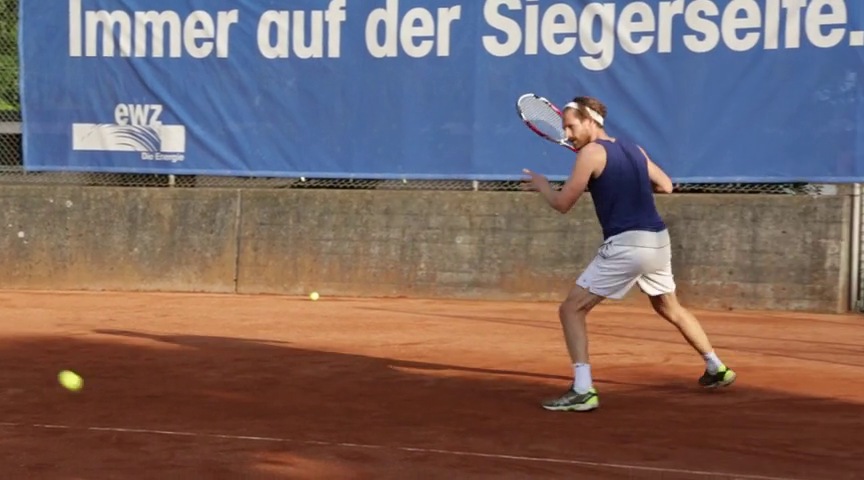}}
  \put(123.305,429.26){\includegraphics[width=59.642bp,height=33.134bp]{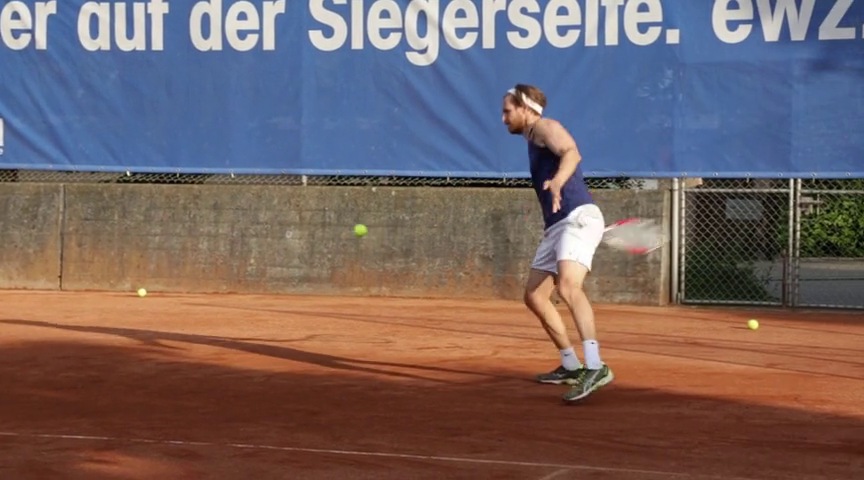}}
  \put(183.545,429.26){\includegraphics[width=59.642bp,height=33.134bp]{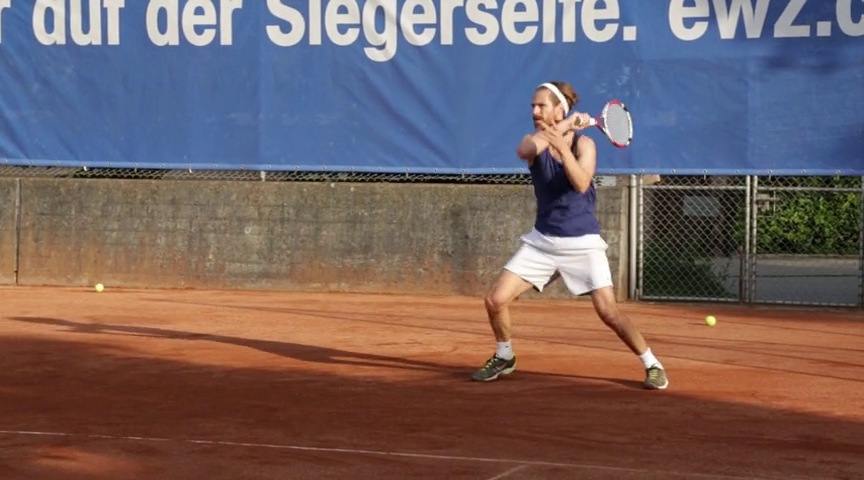}}
  \put(2.824,393.417){\includegraphics[width=59.646bp,height=34.411bp]{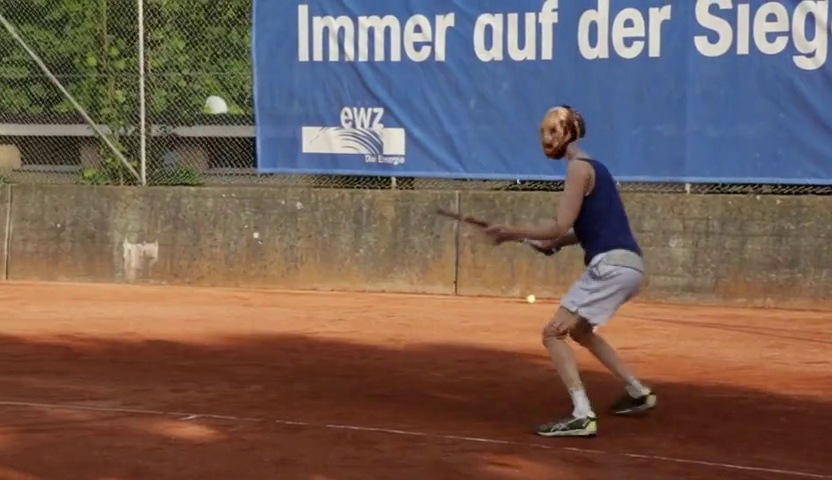}}
  \put(63.065,393.417){\includegraphics[width=59.646bp,height=34.411bp]{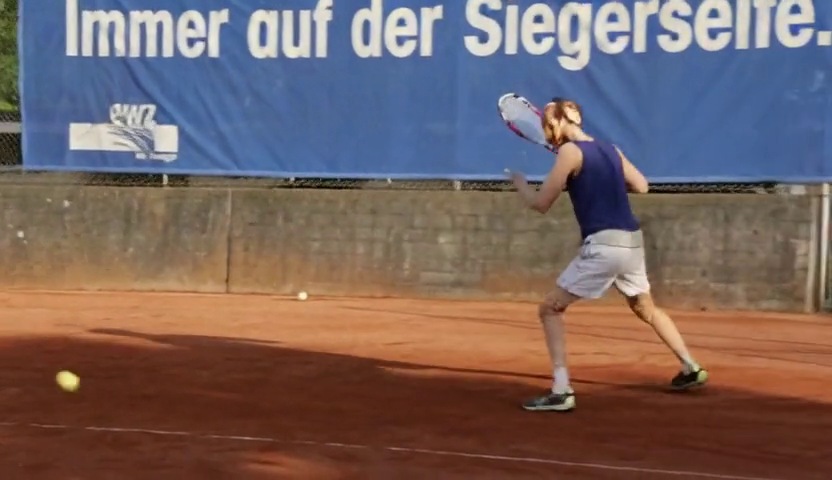}}
  \put(123.305,393.417){\includegraphics[width=59.646bp,height=34.411bp]{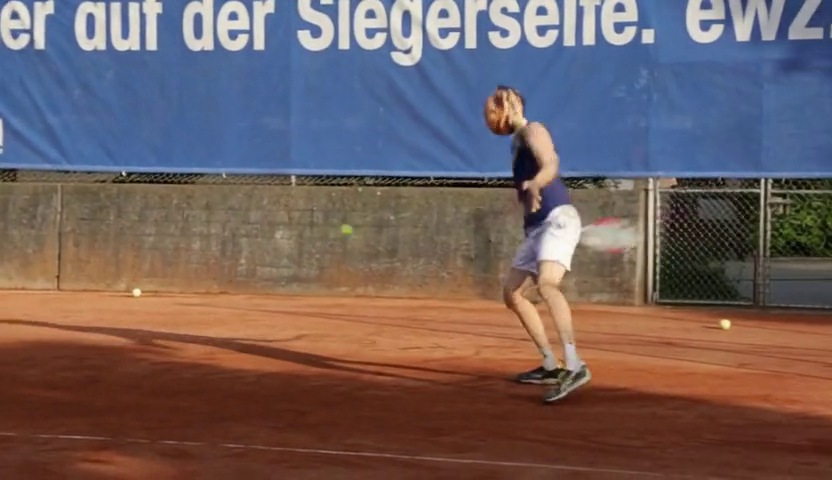}}
  \put(183.545,393.417){\includegraphics[width=59.646bp,height=34.411bp]{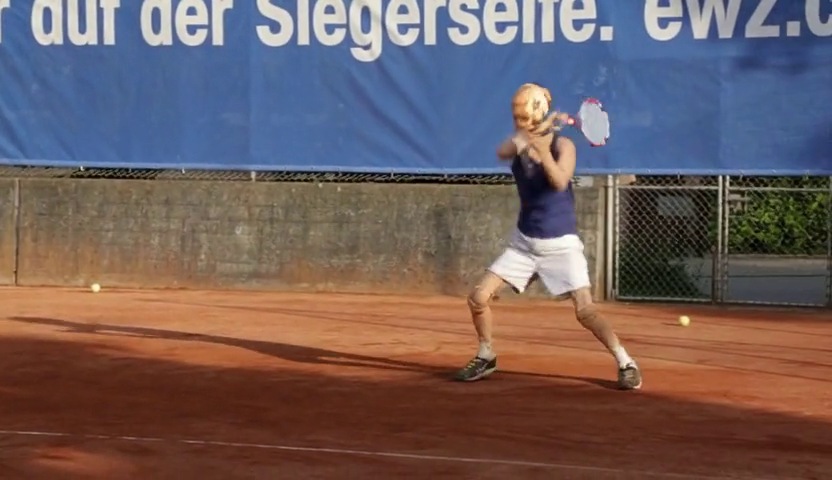}}
  \put(2.824,357.573){\includegraphics[width=59.646bp,height=34.411bp]{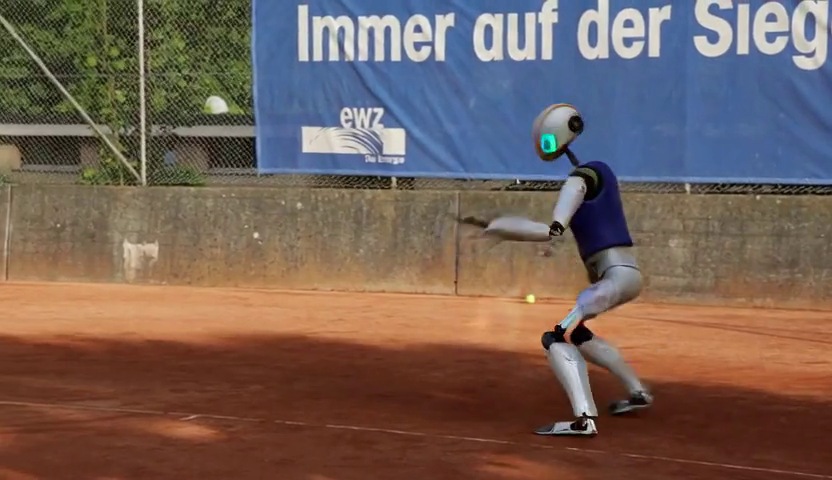}}
  \put(63.065,357.573){\includegraphics[width=59.646bp,height=34.411bp]{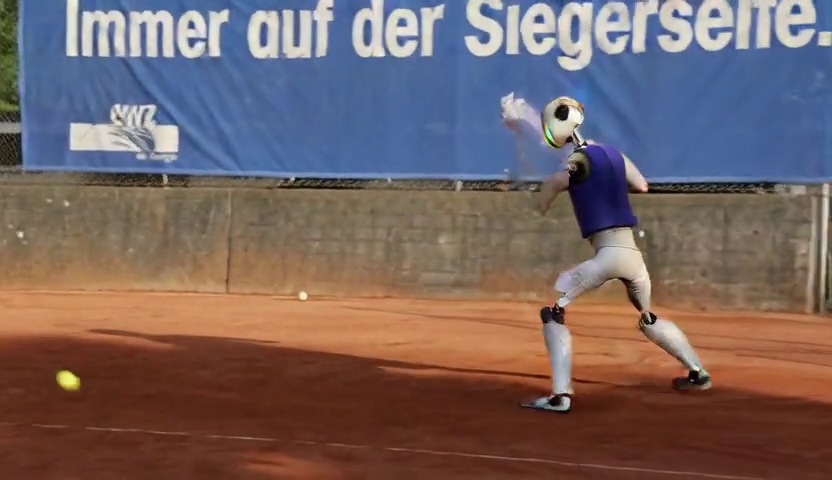}}
  \put(123.305,357.573){\includegraphics[width=59.646bp,height=34.411bp]{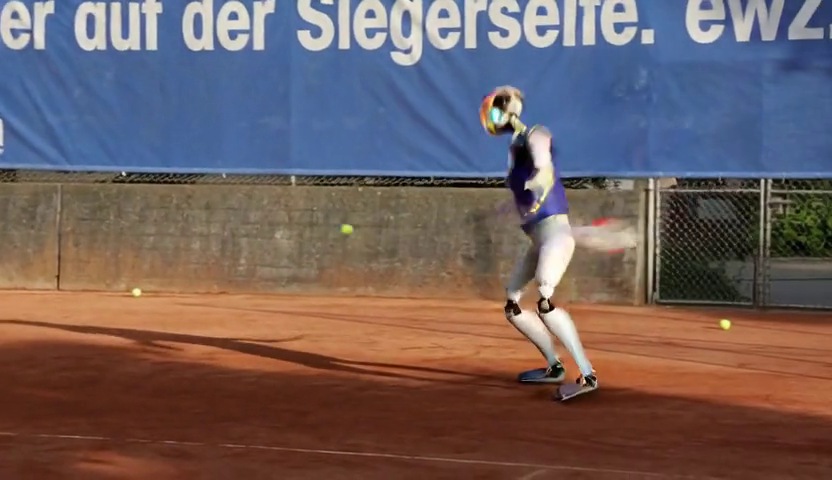}}
  \put(183.545,357.573){\includegraphics[width=59.646bp,height=34.411bp]{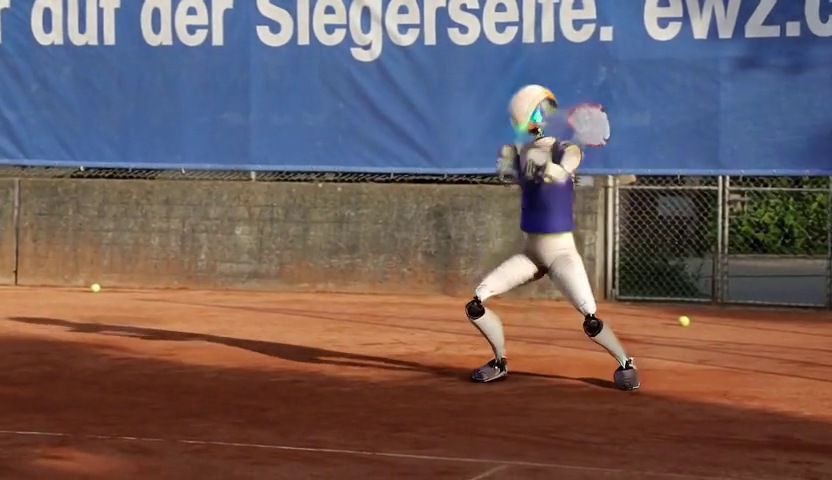}}
  \put(251.812,429.26){\includegraphics[width=59.642bp,height=33.134bp]{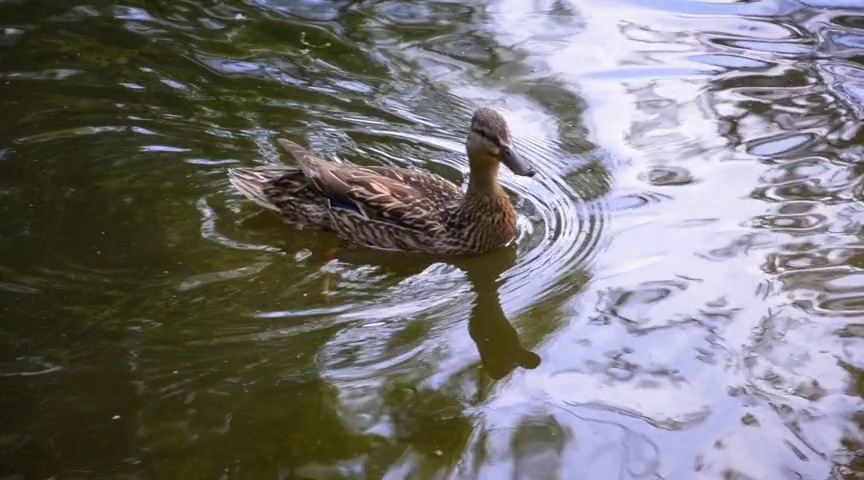}}
  \put(312.053,429.26){\includegraphics[width=59.642bp,height=33.134bp]{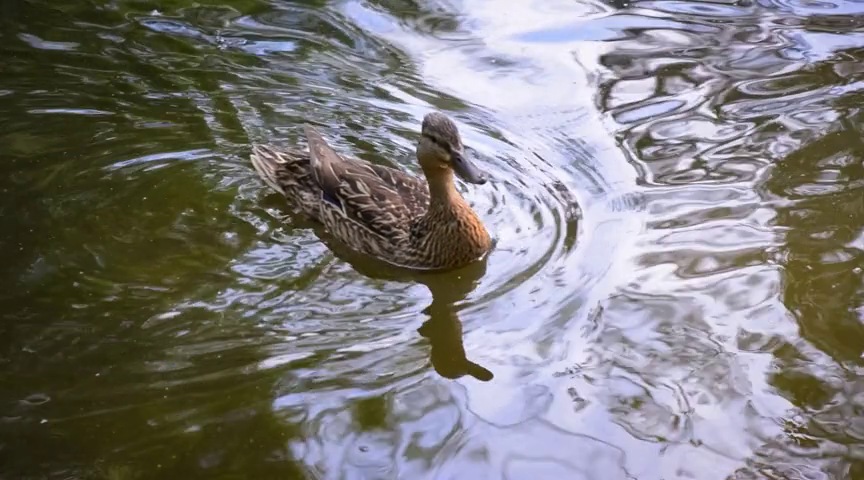}}
  \put(372.293,429.26){\includegraphics[width=59.642bp,height=33.134bp]{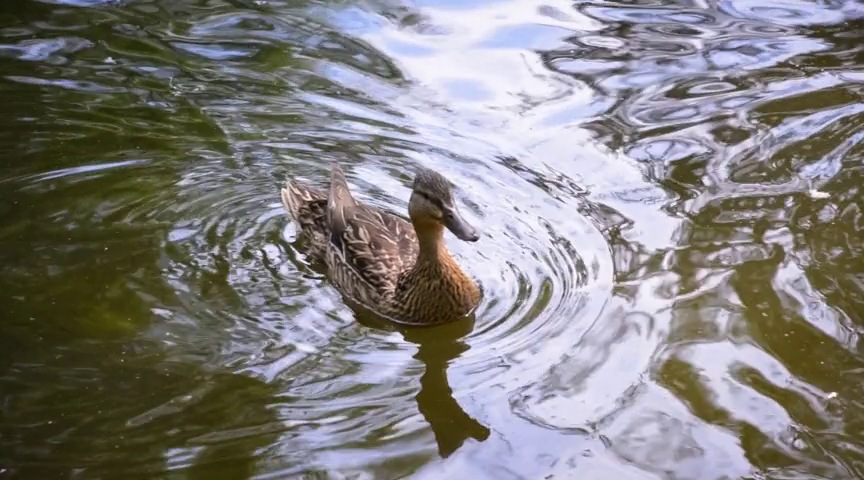}}
  \put(432.533,429.26){\includegraphics[width=59.642bp,height=33.134bp]{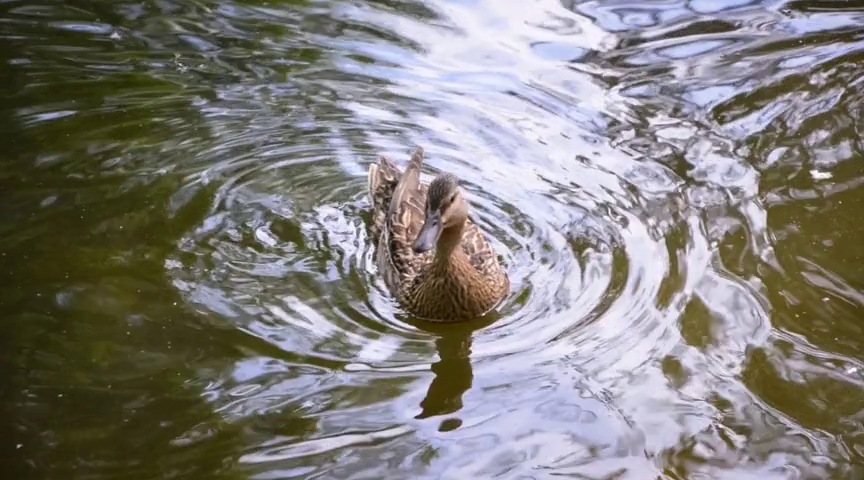}}
  \put(251.812,393.417){\includegraphics[width=59.646bp,height=34.411bp]{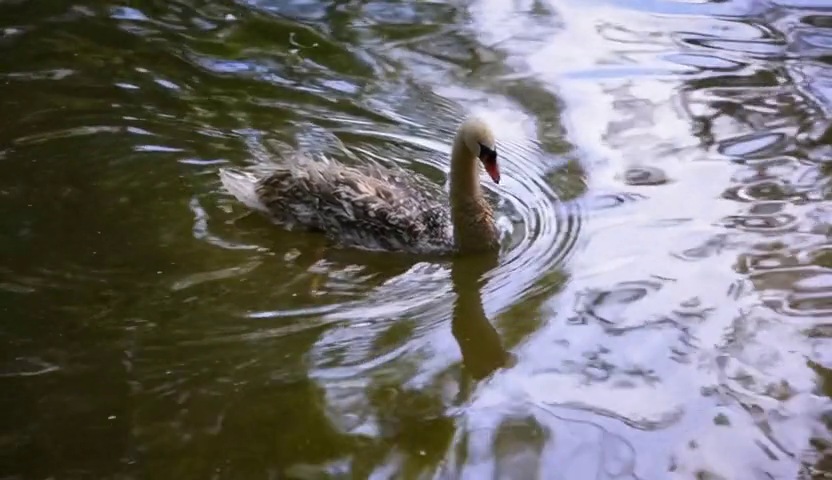}}
  \put(312.053,393.417){\includegraphics[width=59.646bp,height=34.411bp]{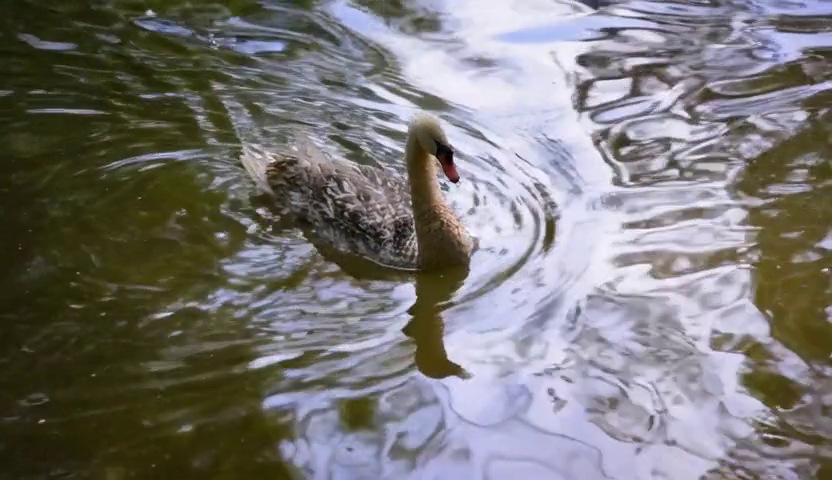}}
  \put(372.293,393.417){\includegraphics[width=59.646bp,height=34.411bp]{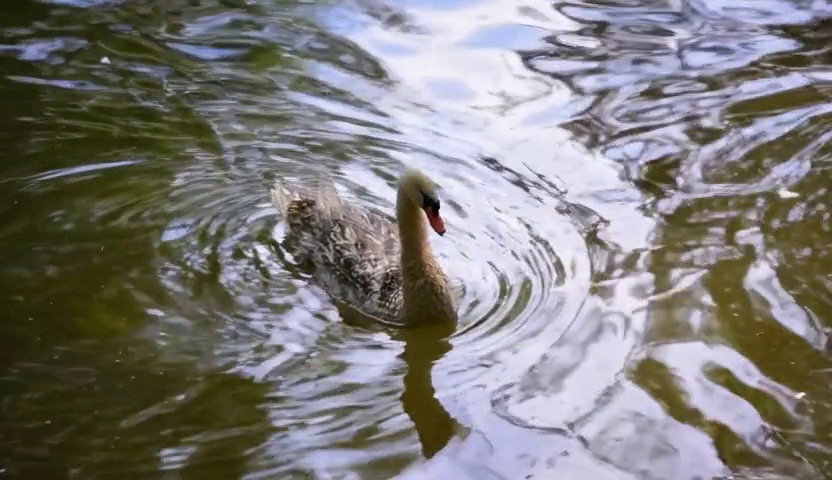}}
  \put(432.533,393.417){\includegraphics[width=59.646bp,height=34.411bp]{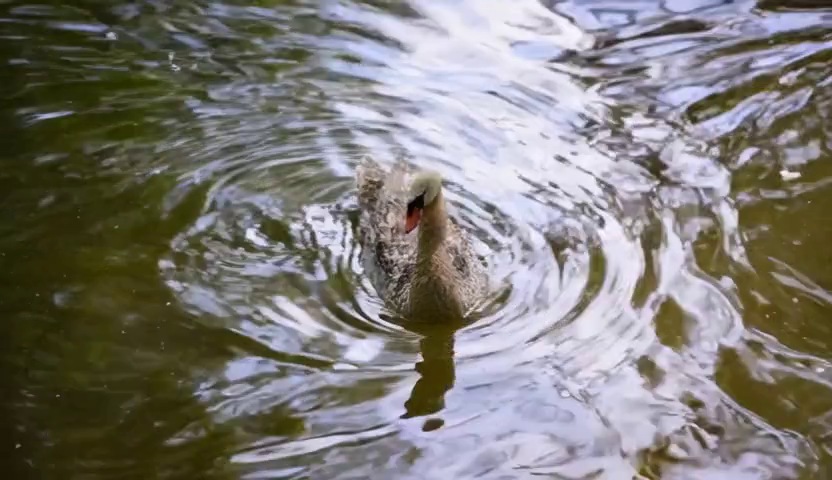}}
  \put(251.812,357.573){\includegraphics[width=59.646bp,height=34.411bp]{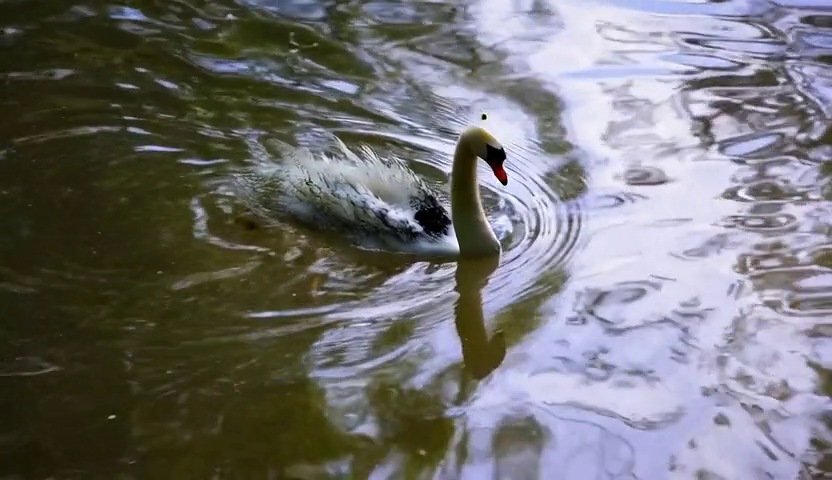}}
  \put(312.053,357.573){\includegraphics[width=59.646bp,height=34.411bp]{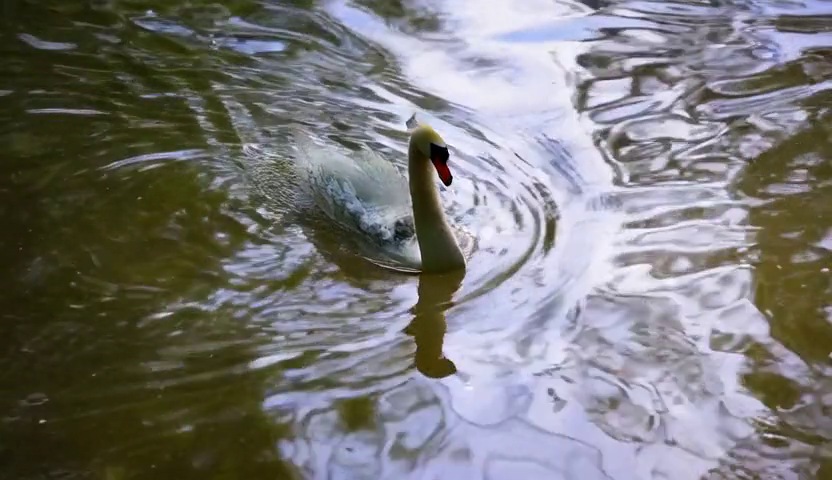}}
  \put(372.293,357.573){\includegraphics[width=59.646bp,height=34.411bp]{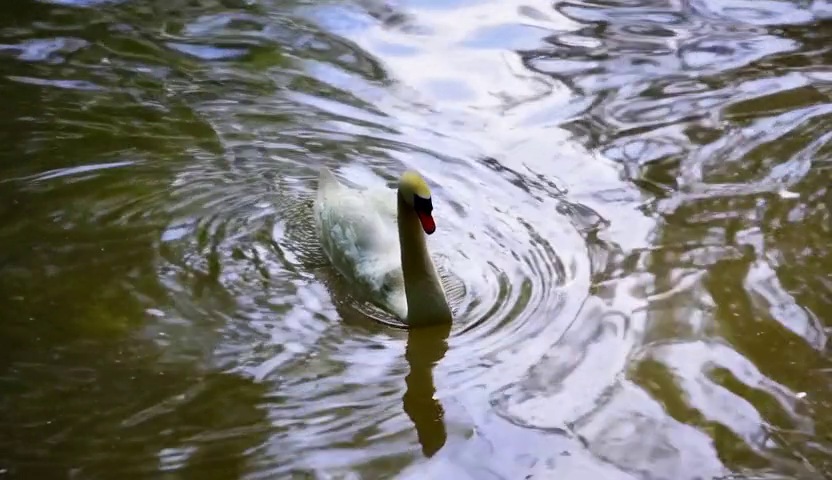}}
  \put(432.533,357.573){\includegraphics[width=59.646bp,height=34.411bp]{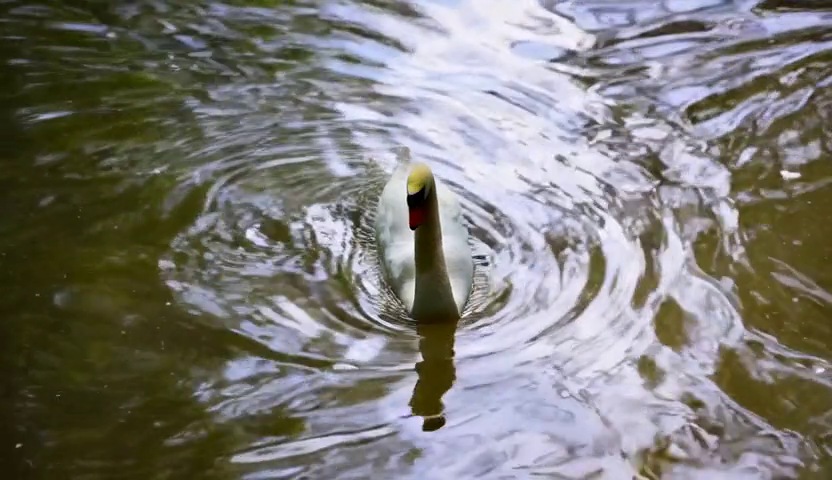}}
  \put(2.824,310.069){\includegraphics[width=59.646bp,height=34.411bp]{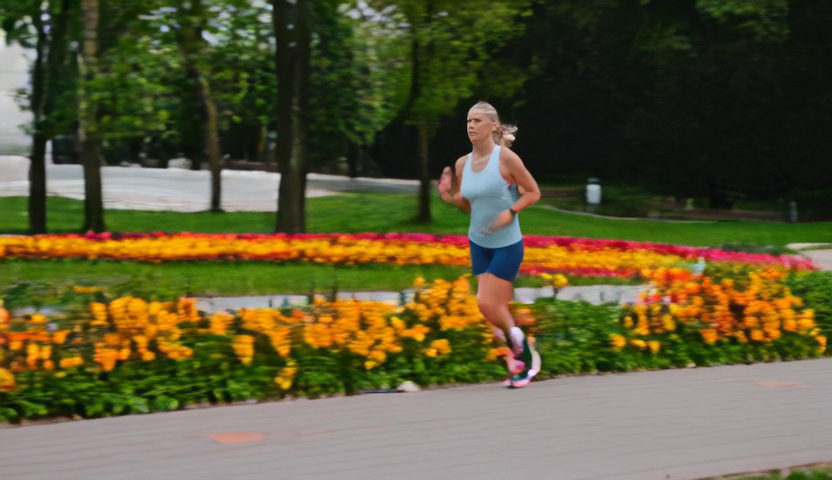}}
  \put(63.065,310.069){\includegraphics[width=59.646bp,height=34.411bp]{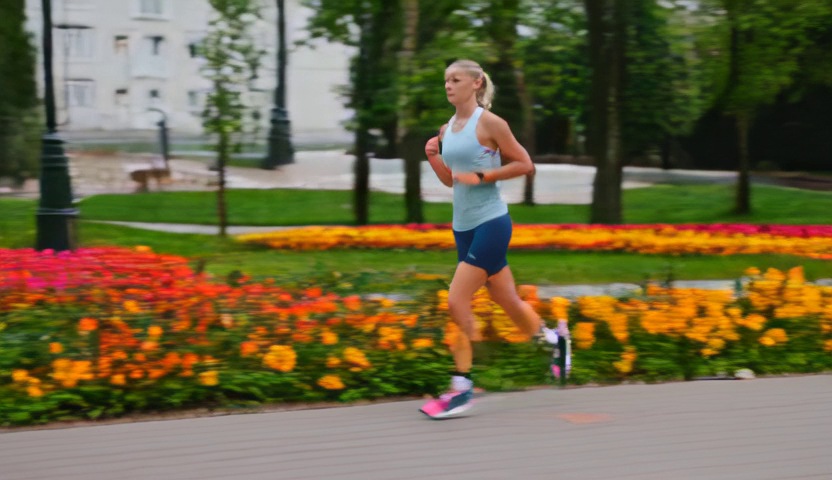}}
  \put(123.305,310.069){\includegraphics[width=59.646bp,height=34.411bp]{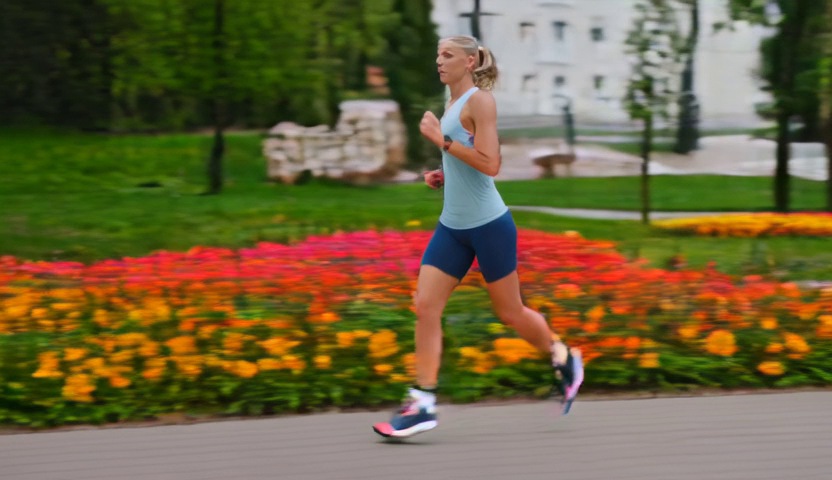}}
  \put(183.545,310.069){\includegraphics[width=59.646bp,height=34.411bp]{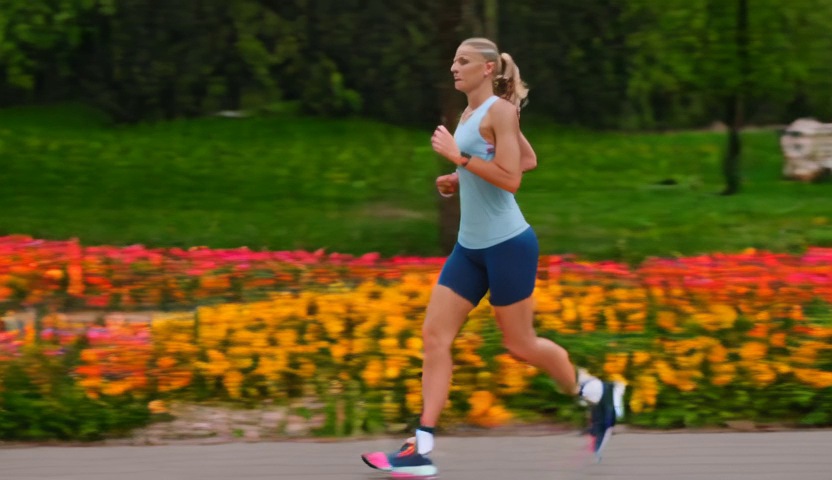}}
  \put(2.824,274.226){\includegraphics[width=59.646bp,height=34.411bp]{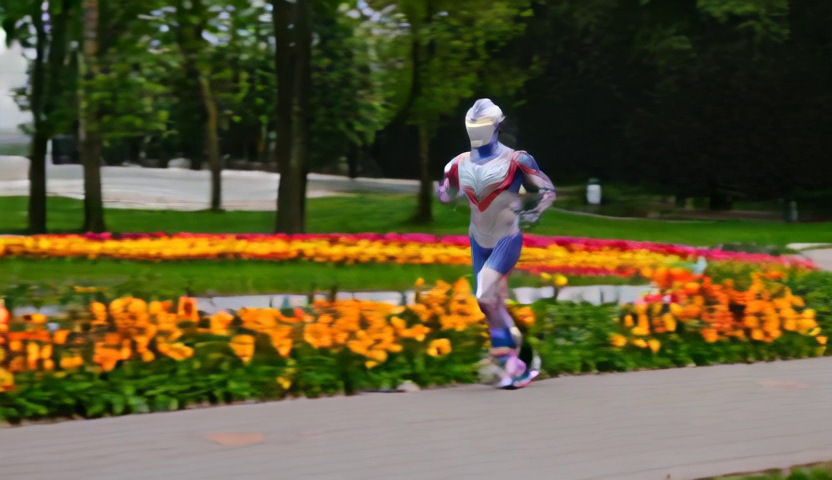}}
  \put(63.065,274.226){\includegraphics[width=59.646bp,height=34.411bp]{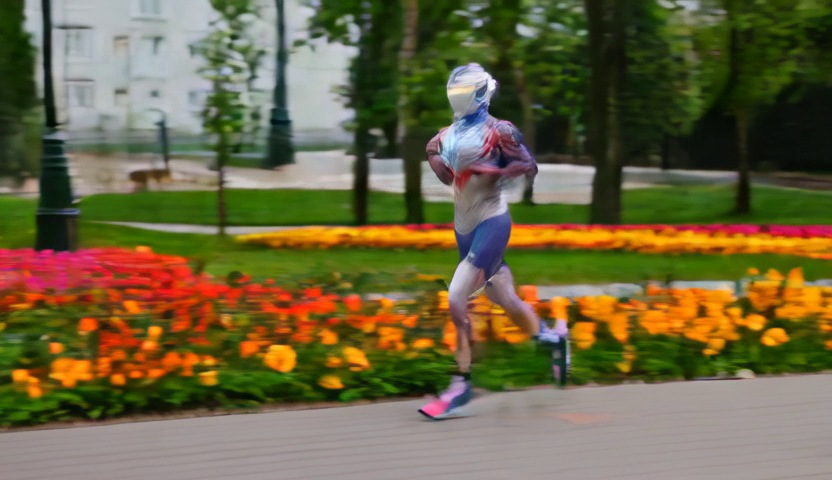}}
  \put(123.305,274.226){\includegraphics[width=59.646bp,height=34.411bp]{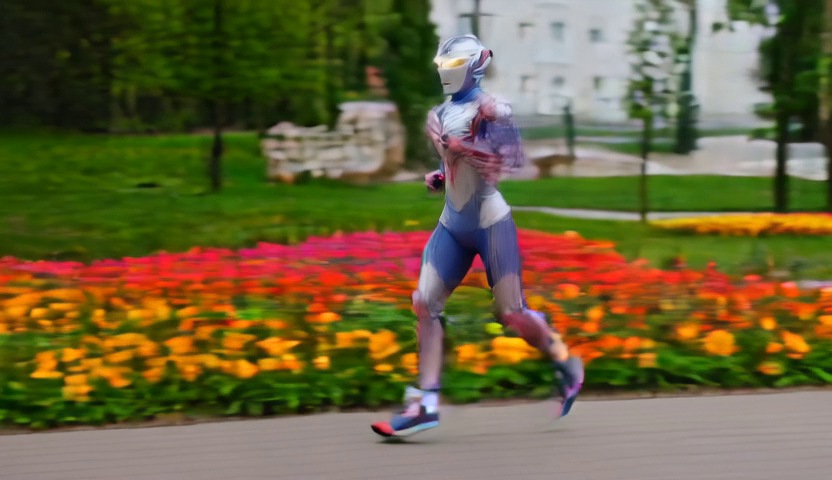}}
  \put(183.545,274.226){\includegraphics[width=59.646bp,height=34.411bp]{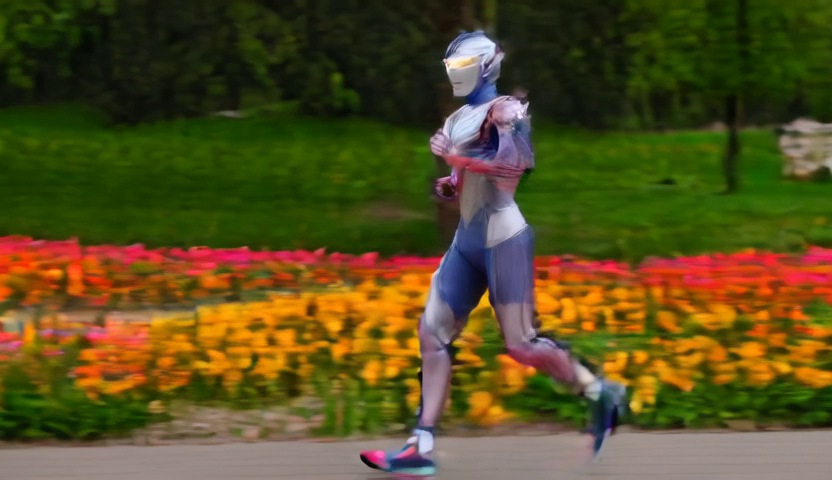}}
  \put(2.824,238.382){\includegraphics[width=59.646bp,height=34.411bp]{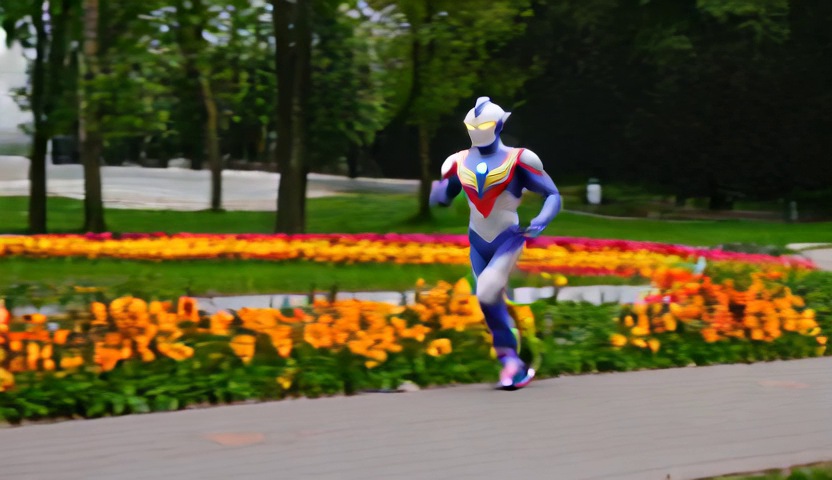}}
  \put(63.065,238.382){\includegraphics[width=59.646bp,height=34.411bp]{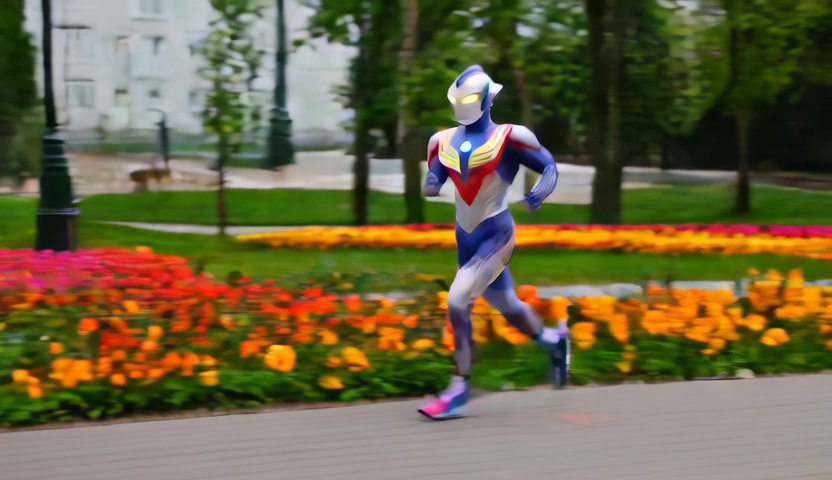}}
  \put(123.305,238.382){\includegraphics[width=59.646bp,height=34.411bp]{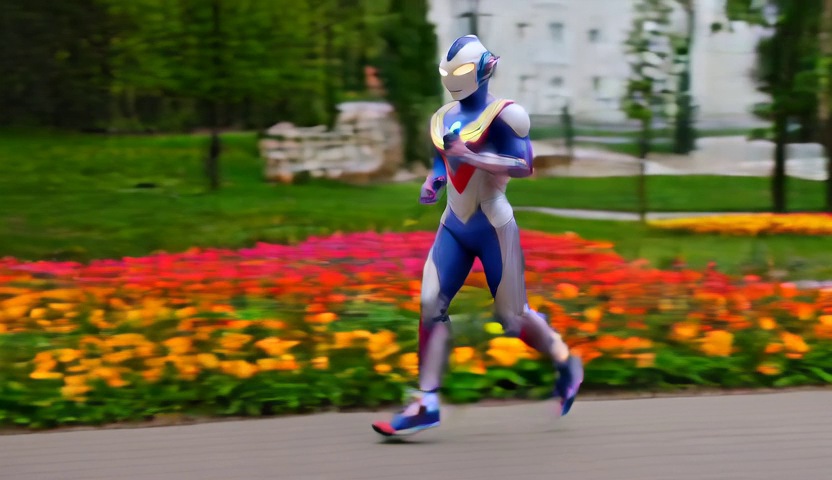}}
  \put(183.545,238.382){\includegraphics[width=59.646bp,height=34.411bp]{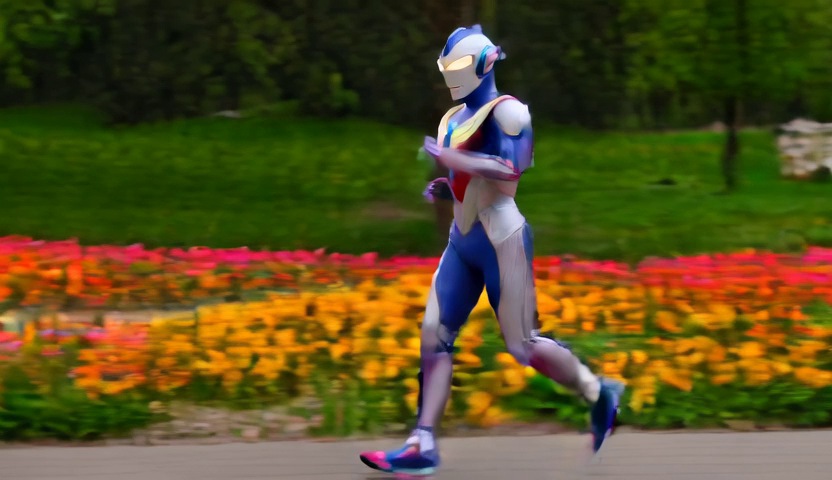}}
  \put(251.812,311.344){\includegraphics[width=59.642bp,height=33.134bp]{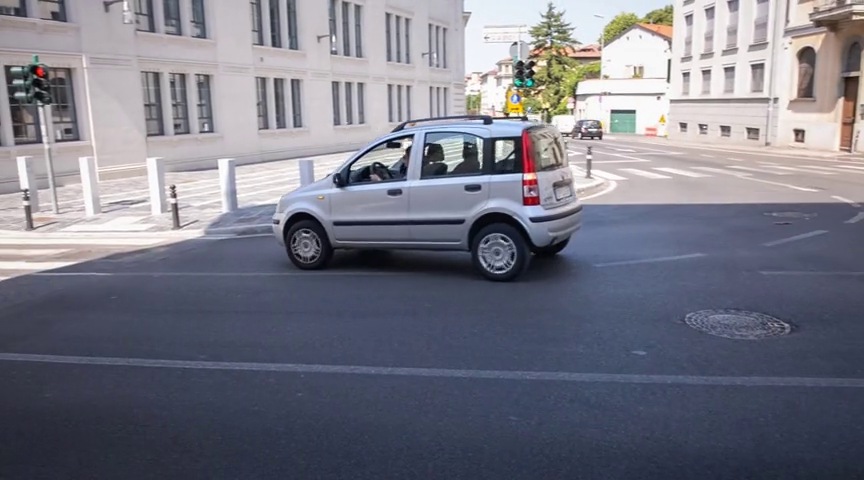}}
  \put(312.053,311.344){\includegraphics[width=59.642bp,height=33.134bp]{supp/figures/fig3/fig3_062.jpg}}
  \put(372.293,311.344){\includegraphics[width=59.642bp,height=33.134bp]{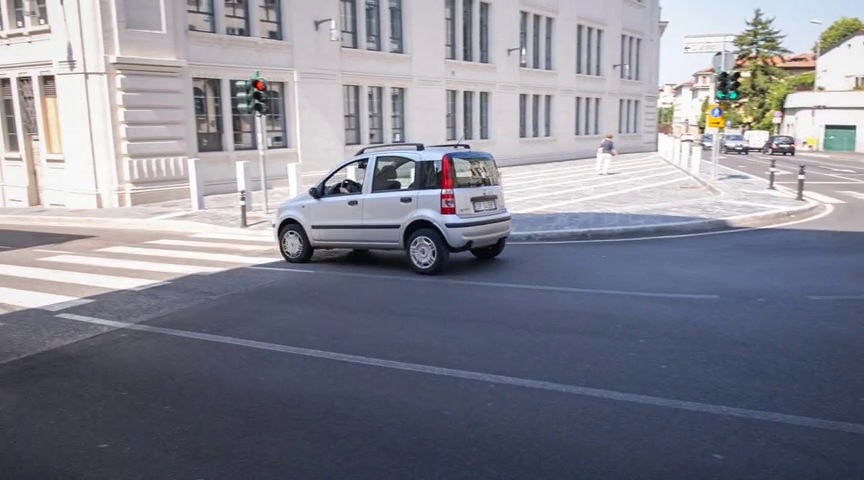}}
  \put(432.533,311.344){\includegraphics[width=59.642bp,height=33.134bp]{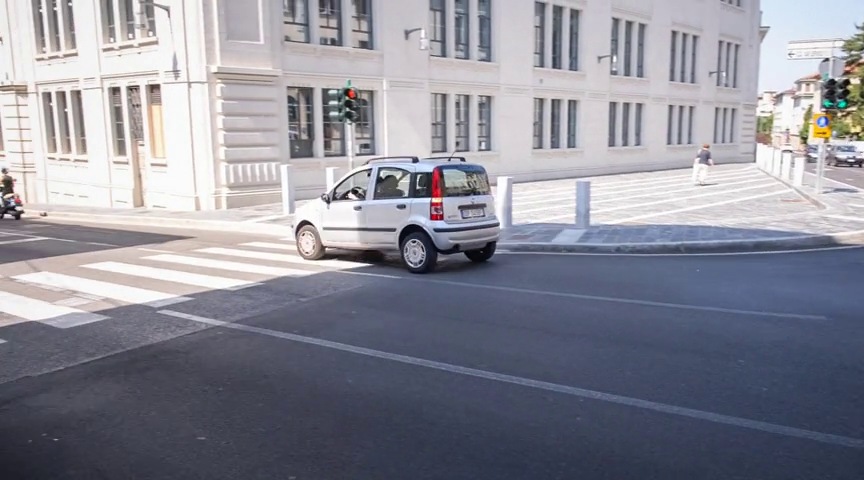}}
  \put(251.812,275.5){\includegraphics[width=59.646bp,height=34.411bp]{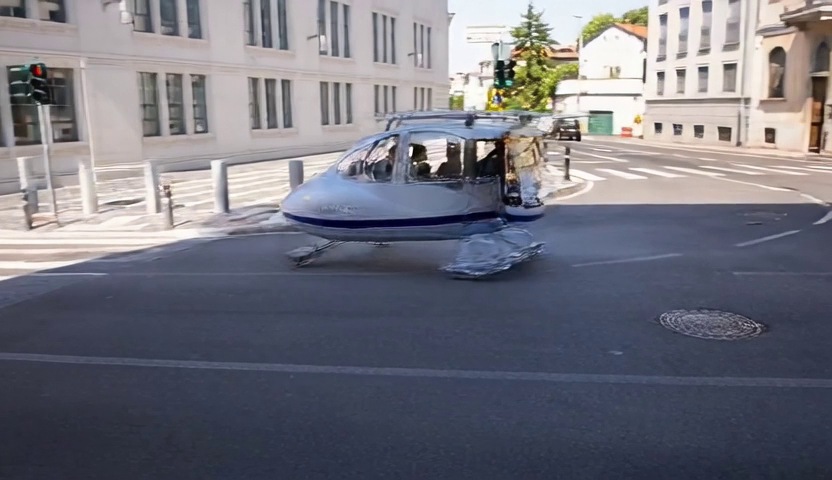}}
  \put(312.053,275.5){\includegraphics[width=59.646bp,height=34.411bp]{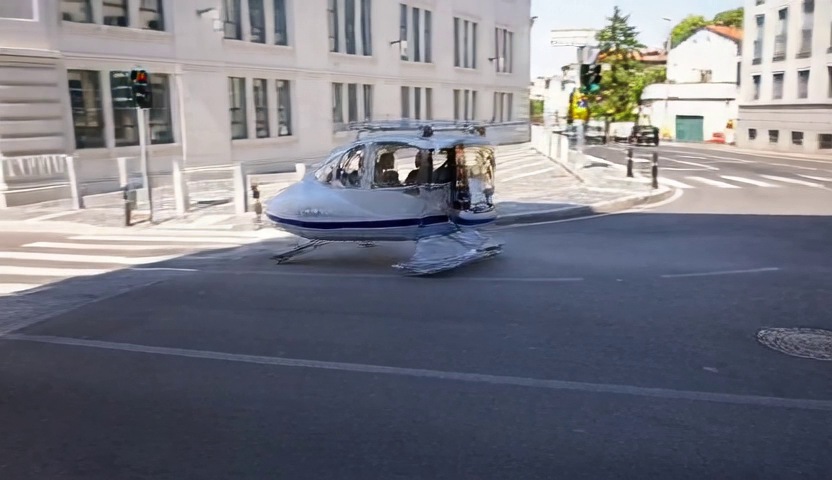}}
  \put(372.293,275.5){\includegraphics[width=59.646bp,height=34.411bp]{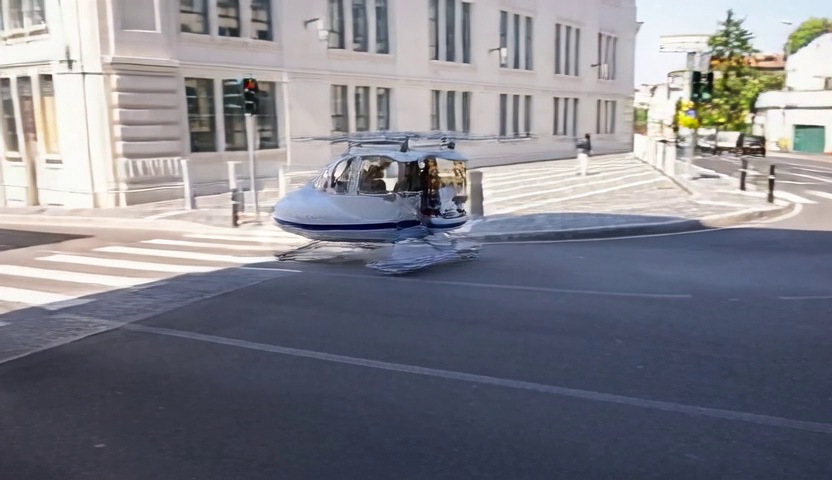}}
  \put(432.533,275.5){\includegraphics[width=59.646bp,height=34.411bp]{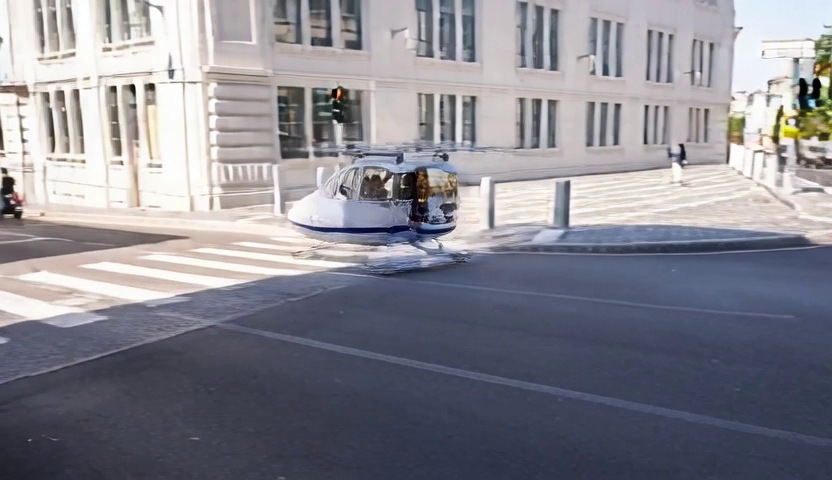}}
  \put(251.812,239.656){\includegraphics[width=59.646bp,height=34.411bp]{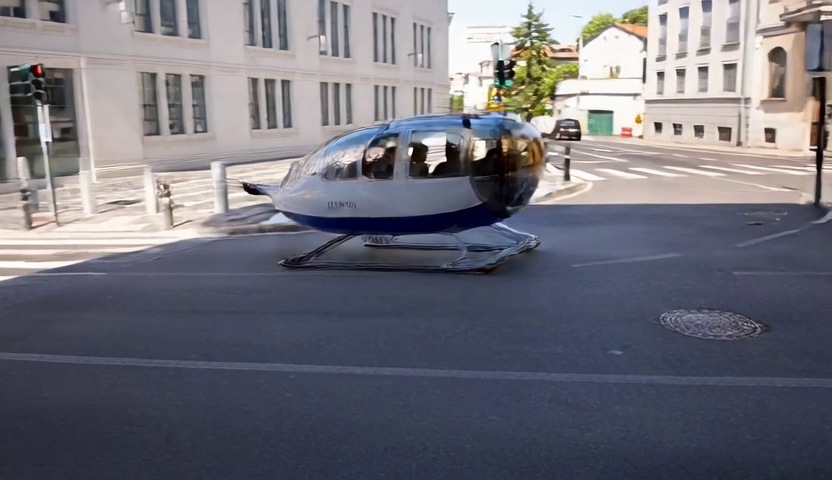}}
  \put(312.053,239.656){\includegraphics[width=59.646bp,height=34.411bp]{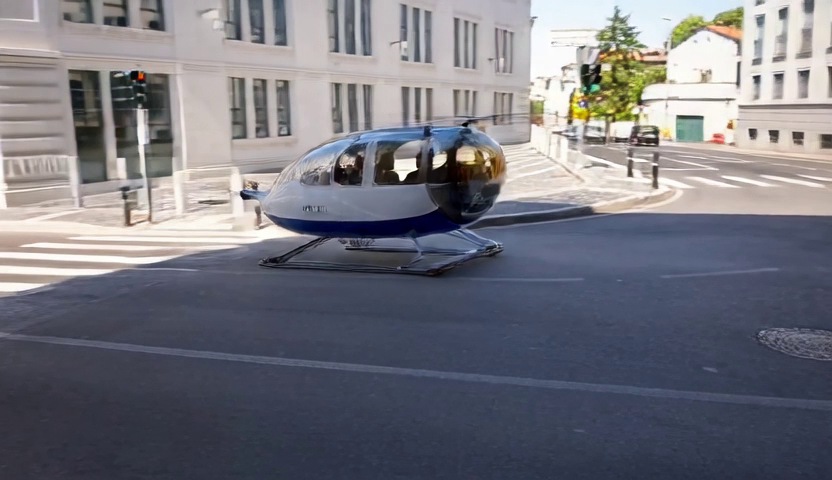}}
  \put(372.293,239.656){\includegraphics[width=59.646bp,height=34.411bp]{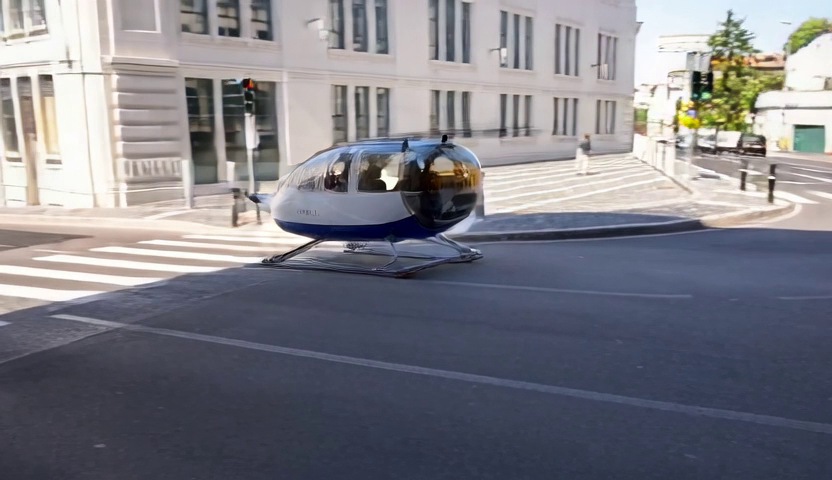}}
  \put(432.533,239.656){\includegraphics[width=59.646bp,height=34.411bp]{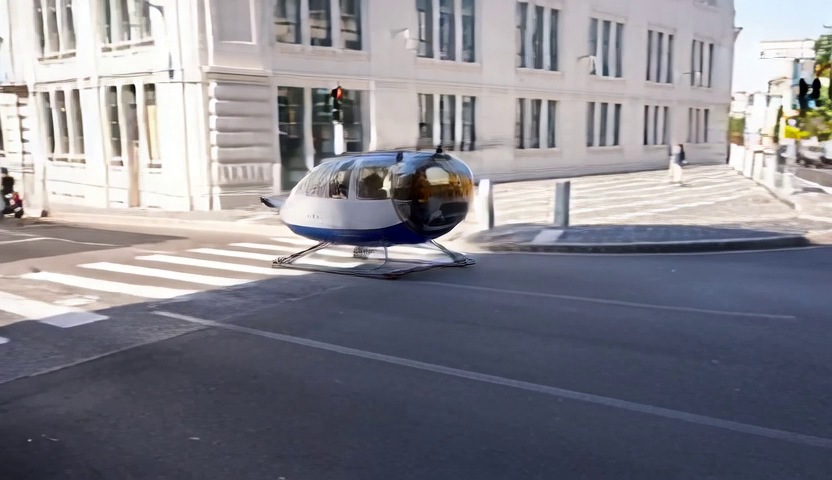}}
  \put(2.824,192.153){\includegraphics[width=59.642bp,height=33.134bp]{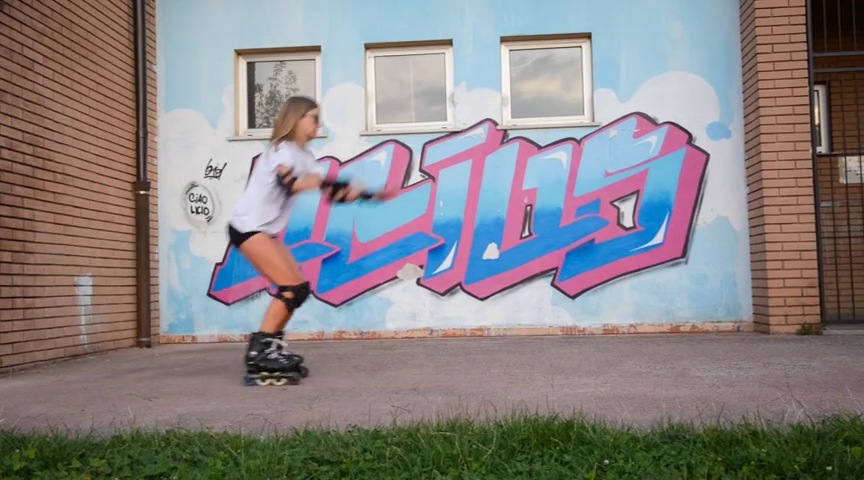}}
  \put(63.065,192.153){\includegraphics[width=59.642bp,height=33.134bp]{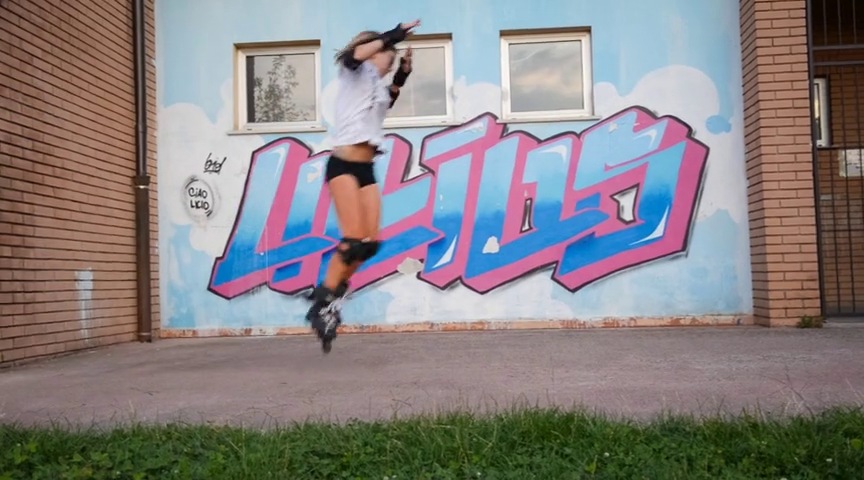}}
  \put(123.305,192.153){\includegraphics[width=59.642bp,height=33.134bp]{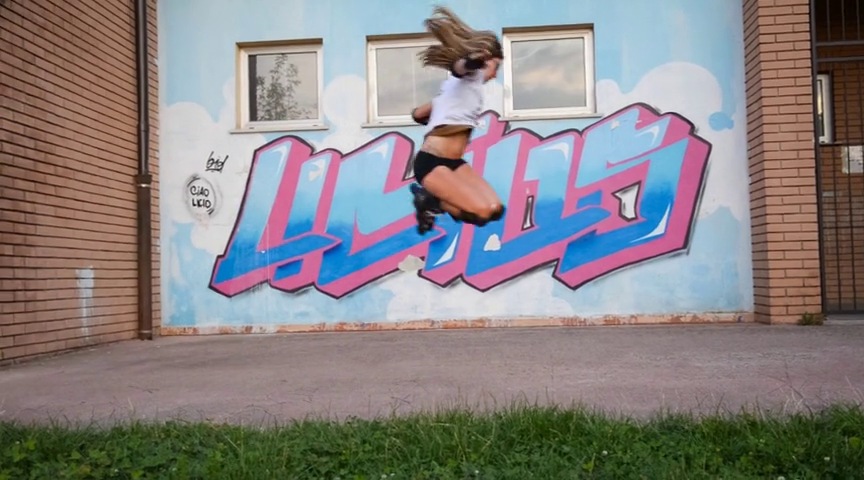}}
  \put(183.545,192.153){\includegraphics[width=59.642bp,height=33.134bp]{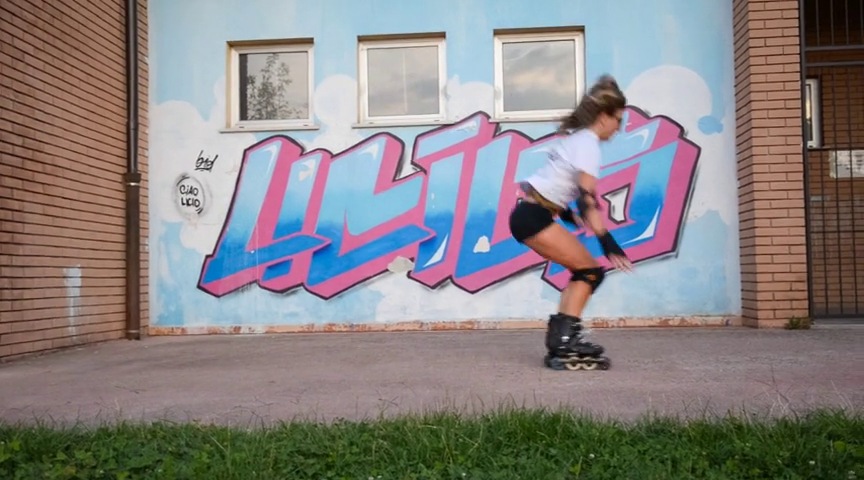}}
  \put(2.824,156.309){\includegraphics[width=59.646bp,height=34.411bp]{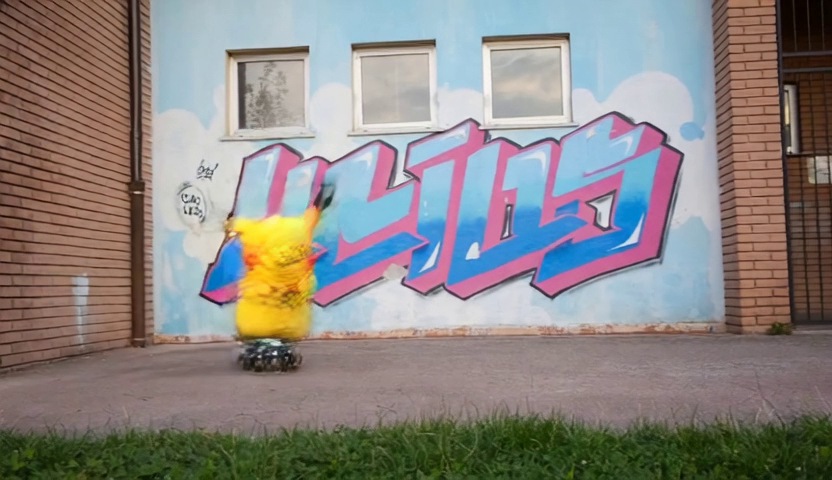}}
  \put(63.065,156.309){\includegraphics[width=59.646bp,height=34.411bp]{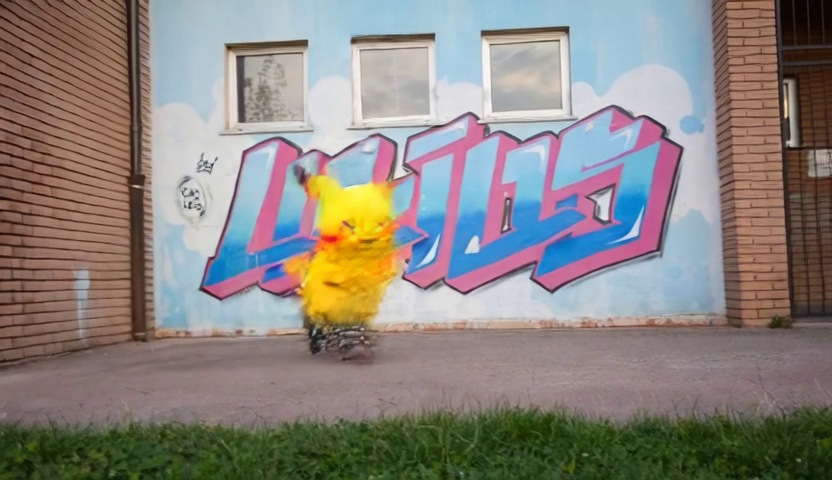}}
  \put(123.305,156.309){\includegraphics[width=59.646bp,height=34.411bp]{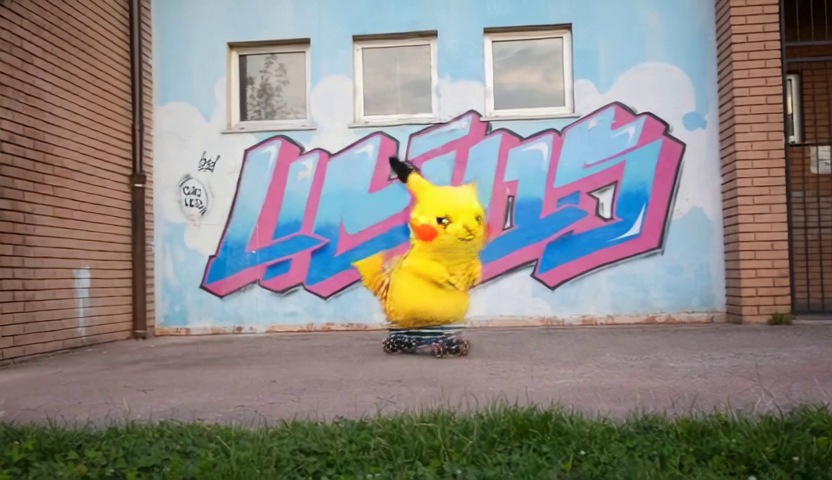}}
  \put(183.545,156.309){\includegraphics[width=59.646bp,height=34.411bp]{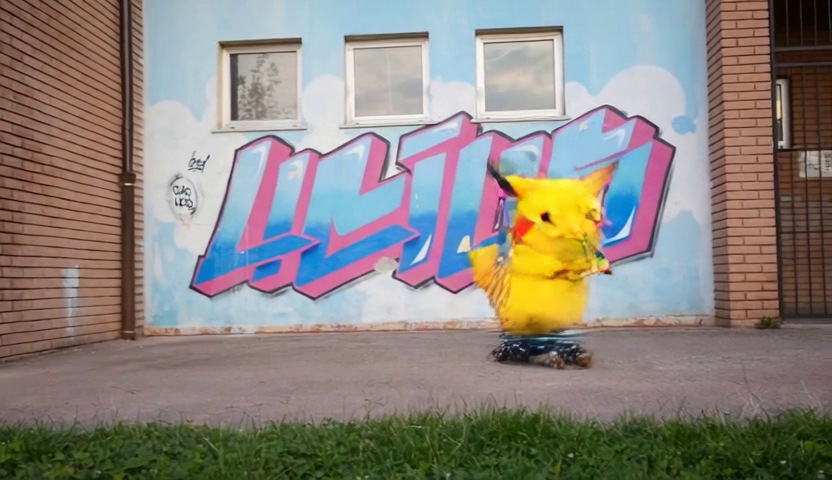}}
  \put(2.824,120.465){\includegraphics[width=59.646bp,height=34.411bp]{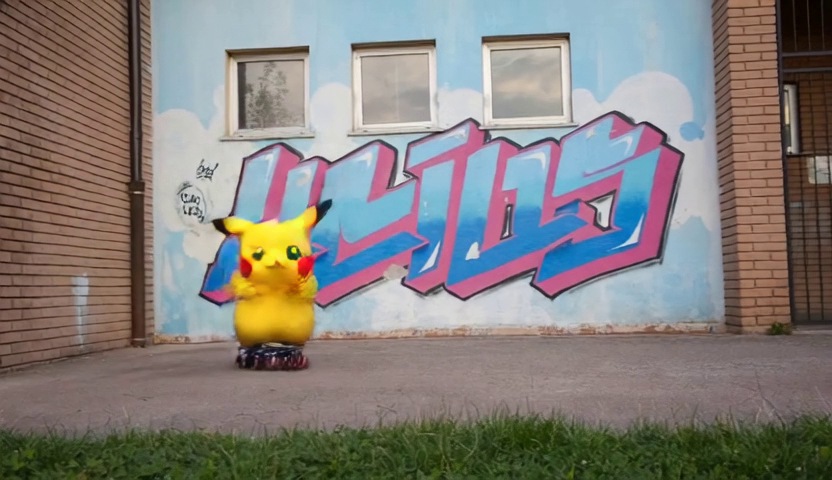}}
  \put(63.065,120.465){\includegraphics[width=59.646bp,height=34.411bp]{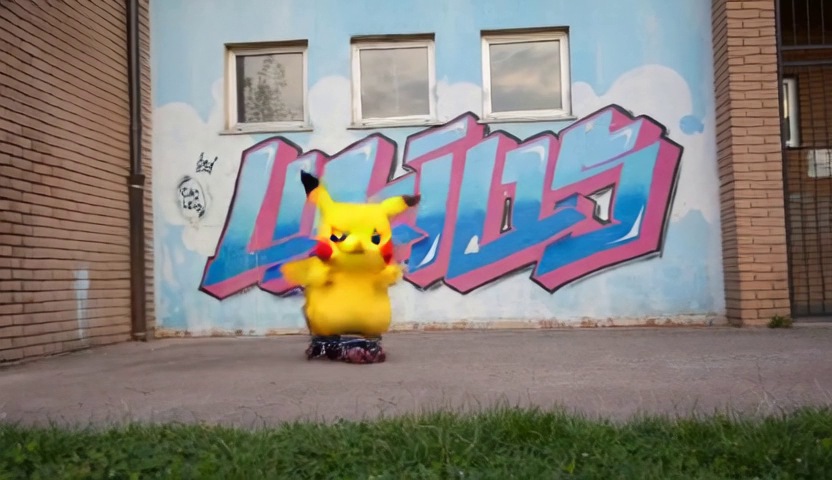}}
  \put(123.305,120.465){\includegraphics[width=59.646bp,height=34.411bp]{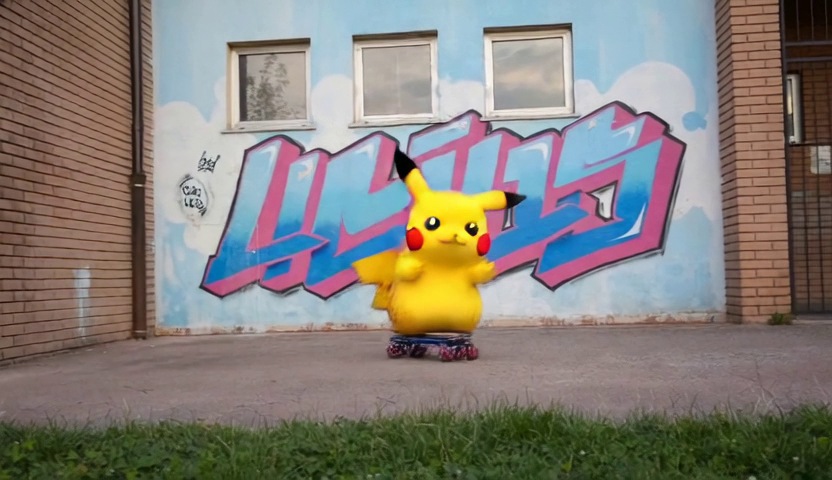}}
  \put(183.545,120.465){\includegraphics[width=59.646bp,height=34.411bp]{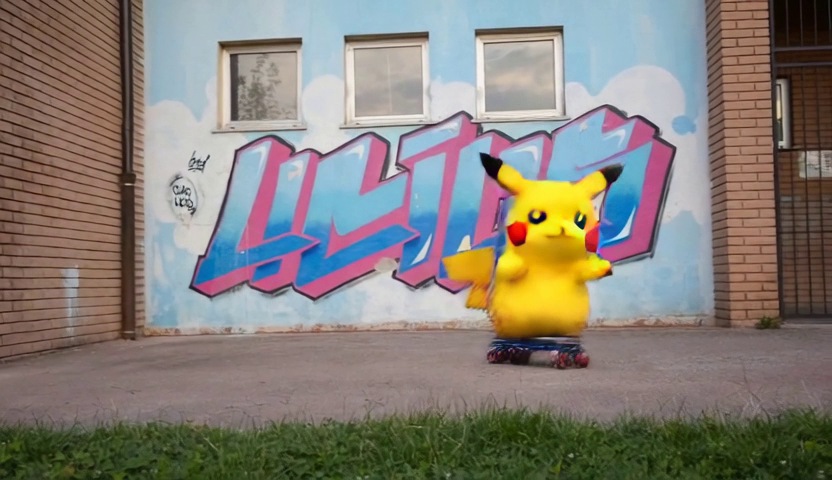}}
  \put(251.812,190.878){\includegraphics[width=59.646bp,height=34.411bp]{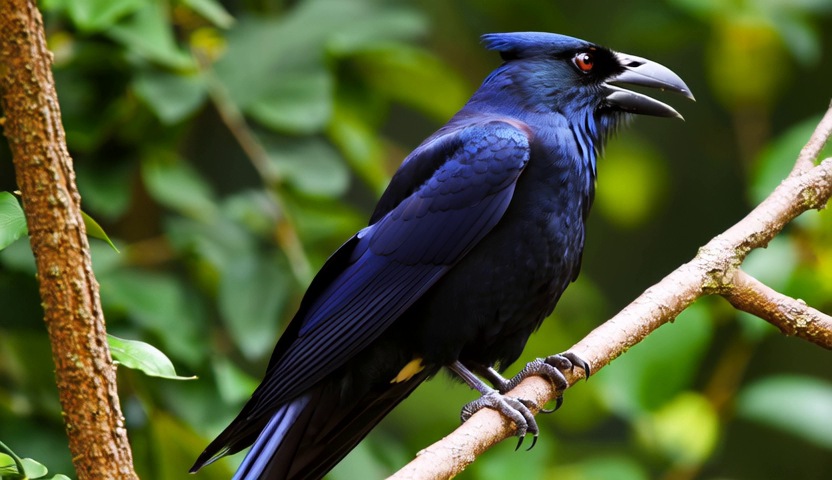}}
  \put(312.053,190.878){\includegraphics[width=59.646bp,height=34.411bp]{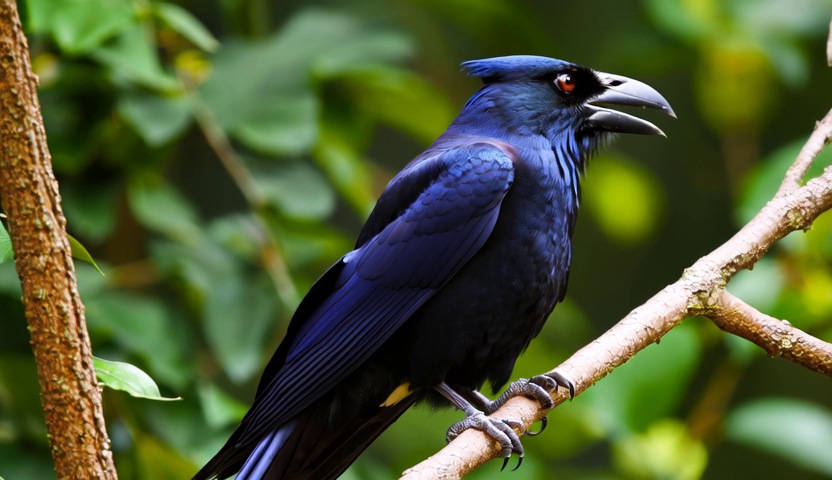}}
  \put(372.293,190.878){\includegraphics[width=59.646bp,height=34.411bp]{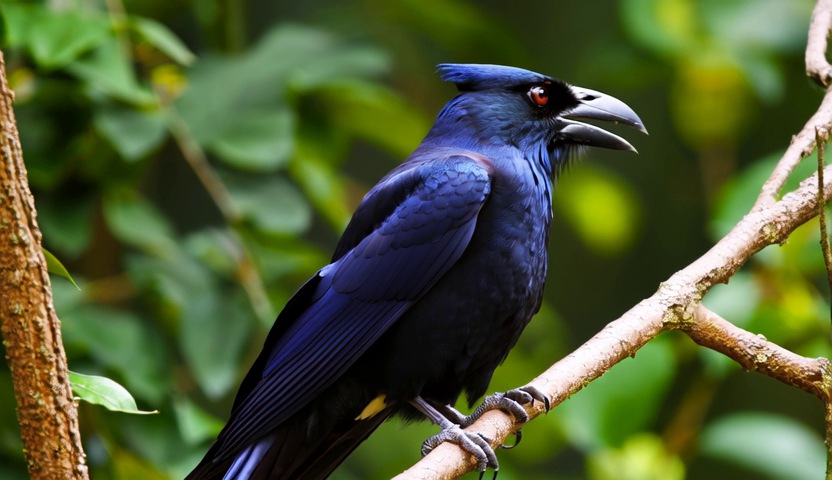}}
  \put(432.533,190.878){\includegraphics[width=59.646bp,height=34.411bp]{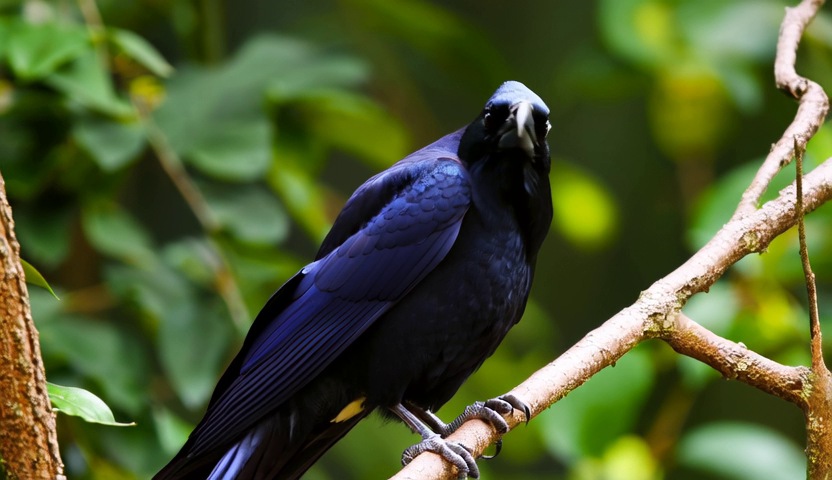}}
  \put(251.812,155.035){\includegraphics[width=59.646bp,height=34.411bp]{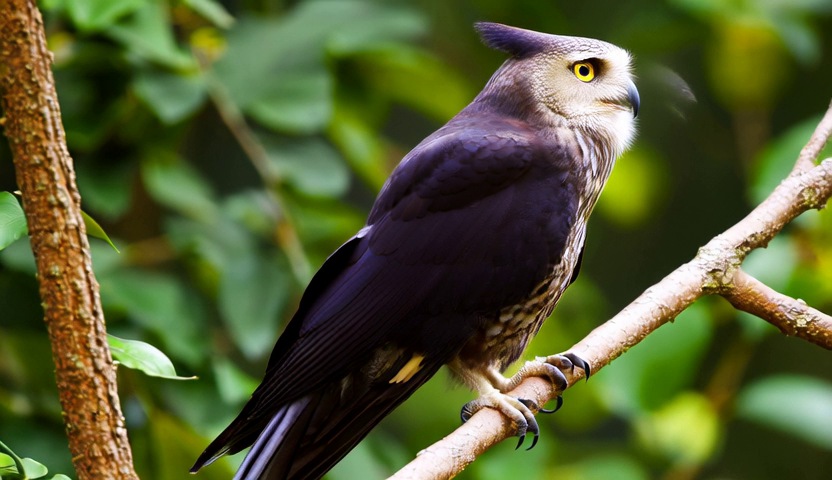}}
  \put(312.053,155.035){\includegraphics[width=59.646bp,height=34.411bp]{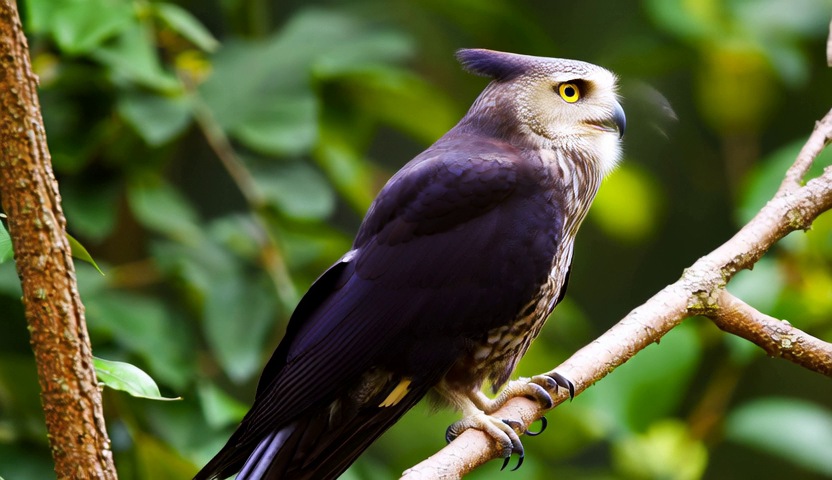}}
  \put(372.293,155.035){\includegraphics[width=59.646bp,height=34.411bp]{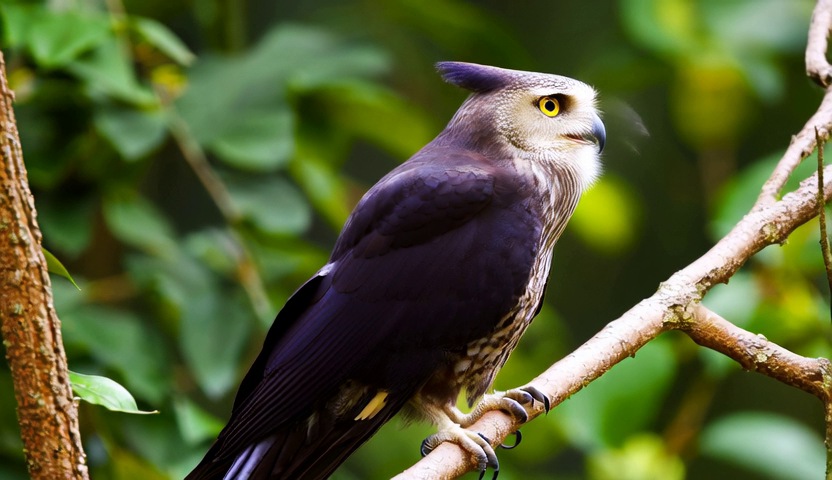}}
  \put(432.533,155.035){\includegraphics[width=59.646bp,height=34.411bp]{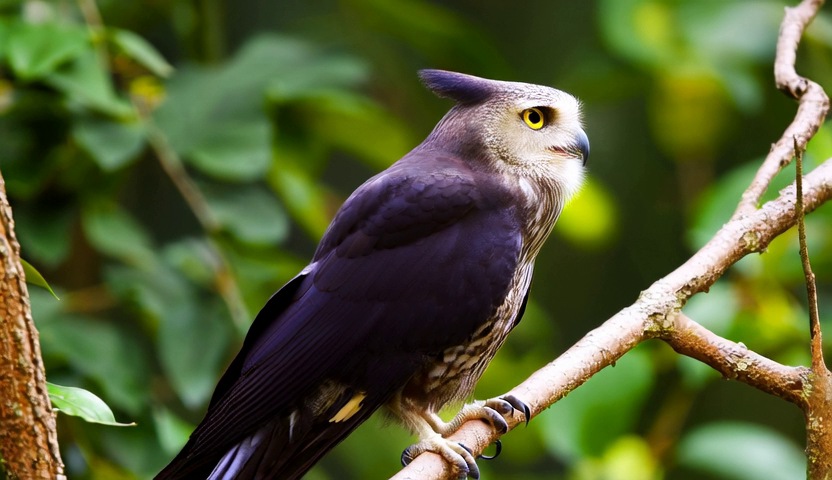}}
  \put(251.812,119.191){\includegraphics[width=59.646bp,height=34.411bp]{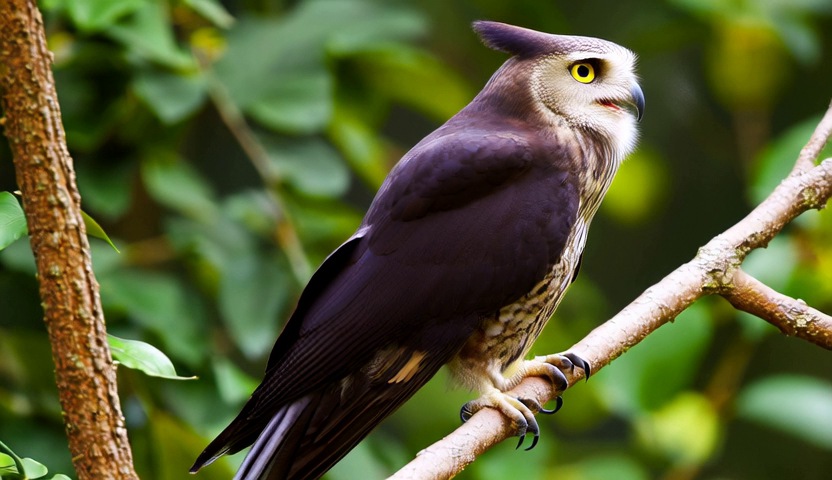}}
  \put(312.053,119.191){\includegraphics[width=59.646bp,height=34.411bp]{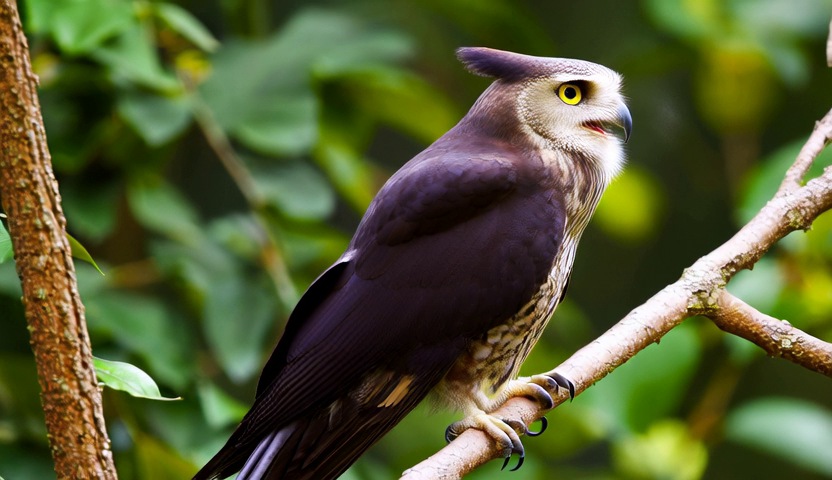}}
  \put(372.293,119.191){\includegraphics[width=59.646bp,height=34.411bp]{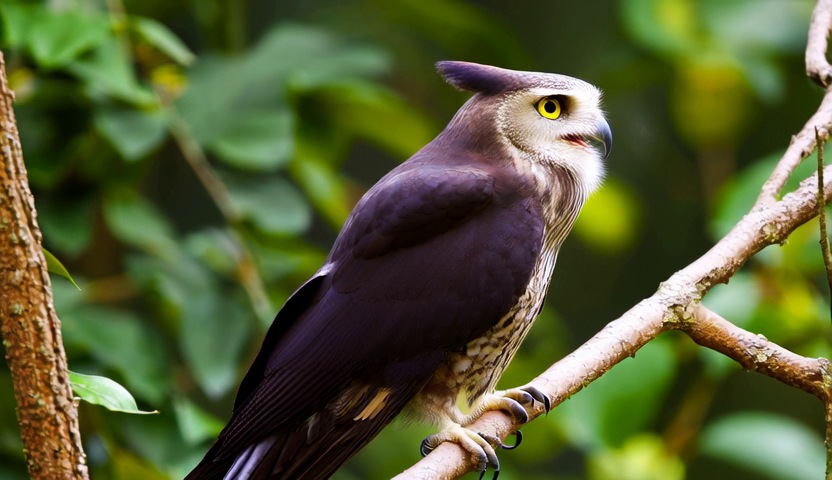}}
  \put(432.533,119.191){\includegraphics[width=59.646bp,height=34.411bp]{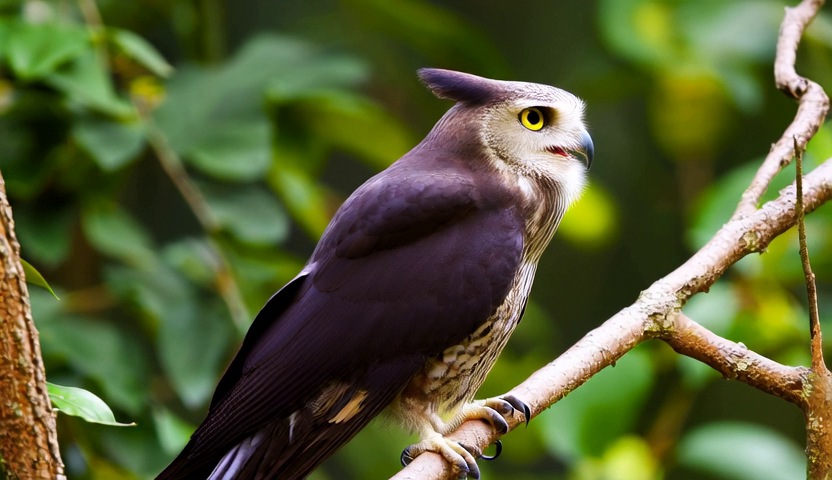}}
  \put(2.824,71.687){\includegraphics[width=59.646bp,height=34.411bp]{supp/figures/fig3/fig3_097.jpg}}
  \put(63.065,71.687){\includegraphics[width=59.646bp,height=34.411bp]{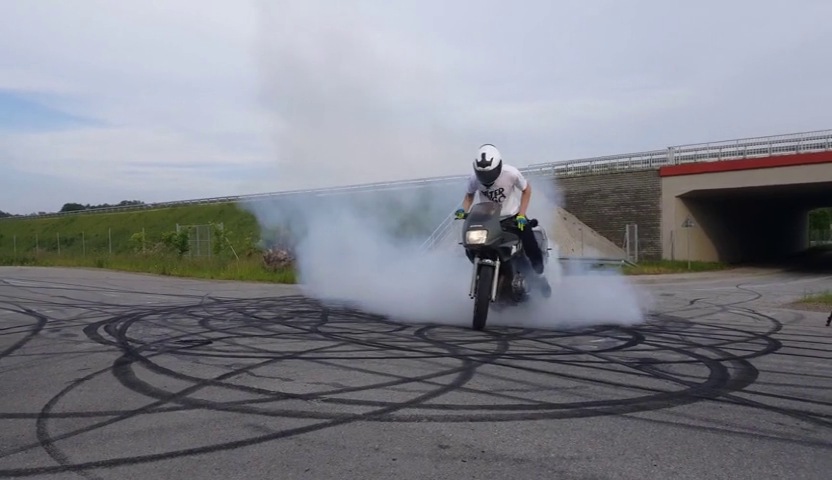}}
  \put(123.305,71.687){\includegraphics[width=59.646bp,height=34.411bp]{supp/figures/fig3/fig3_099.jpg}}
  \put(183.545,71.687){\includegraphics[width=59.646bp,height=34.411bp]{supp/figures/fig3/fig3_100.jpg}}
  \put(2.824,35.844){\includegraphics[width=59.646bp,height=34.411bp]{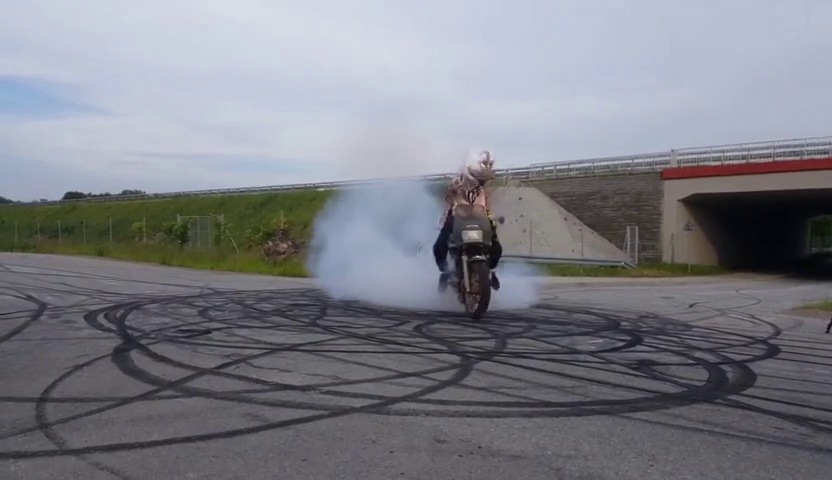}}
  \put(63.065,35.844){\includegraphics[width=59.646bp,height=34.411bp]{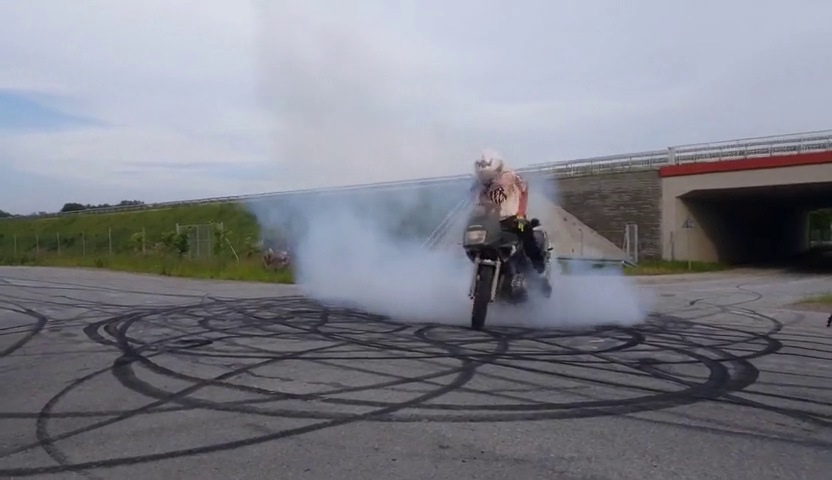}}
  \put(123.305,35.844){\includegraphics[width=59.646bp,height=34.411bp]{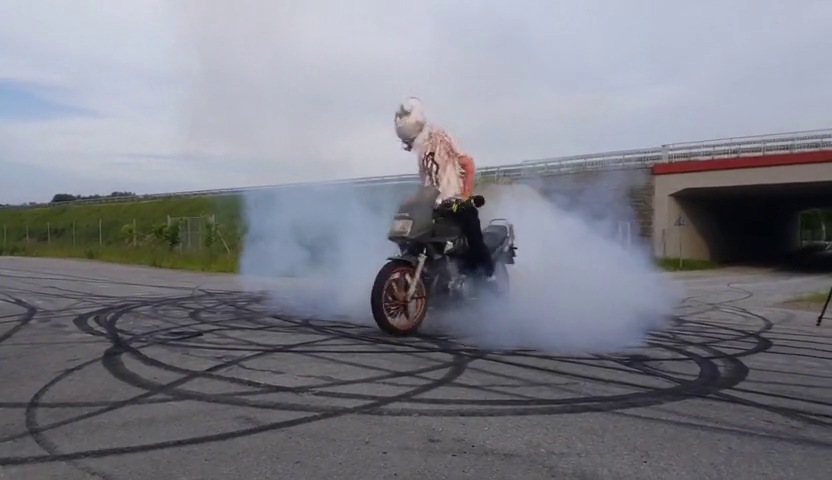}}
  \put(183.545,35.844){\includegraphics[width=59.646bp,height=34.411bp]{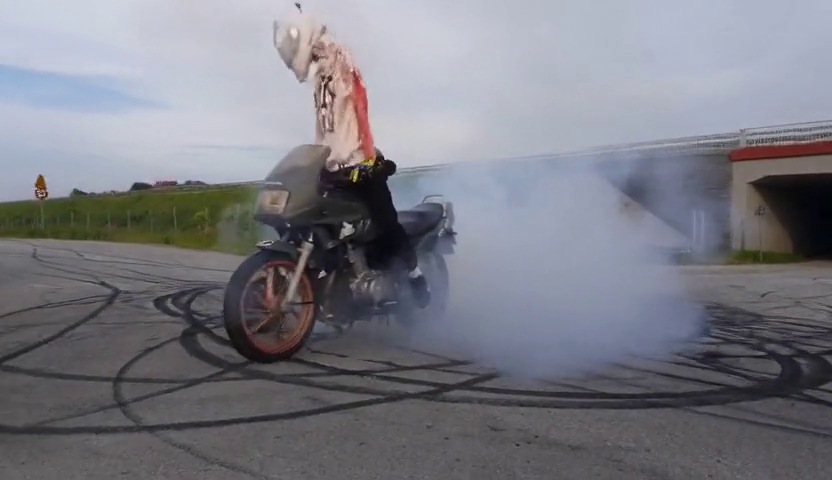}}
  \put(2.824,0){\includegraphics[width=59.646bp,height=34.411bp]{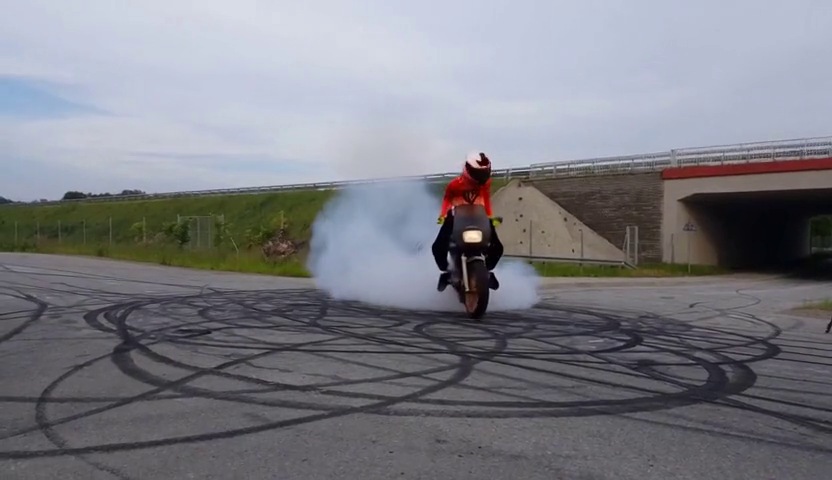}}
  \put(63.065,0){\includegraphics[width=59.646bp,height=34.411bp]{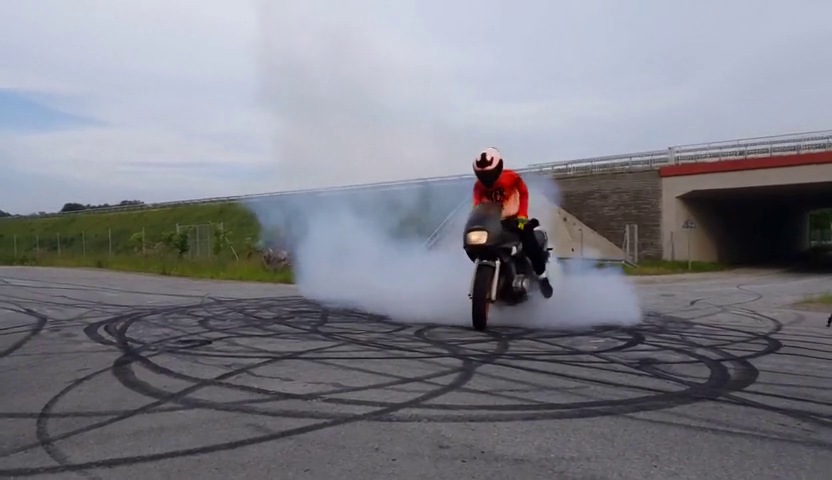}}
  \put(123.305,0){\includegraphics[width=59.646bp,height=34.411bp]{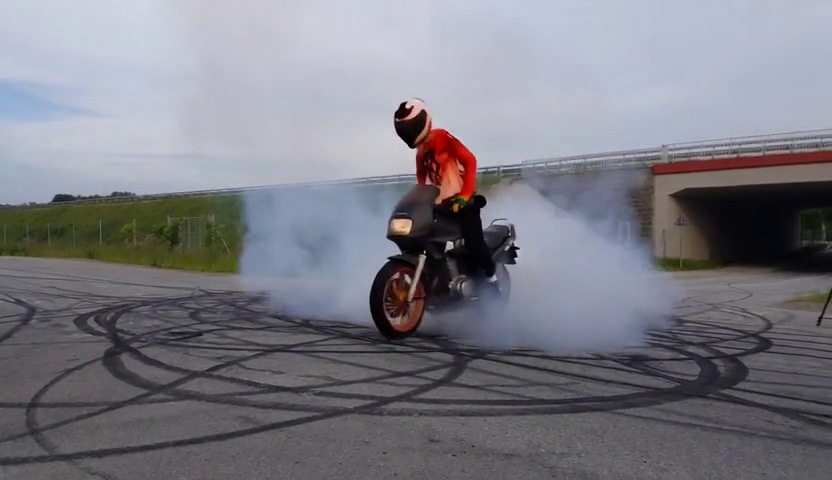}}
  \put(183.545,0){\includegraphics[width=59.646bp,height=34.411bp]{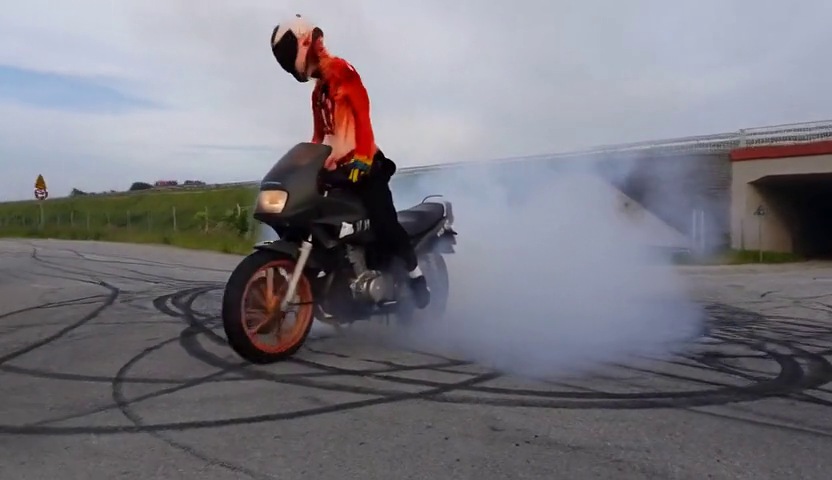}}
  \put(251.812,71.687){\includegraphics[width=59.646bp,height=34.411bp]{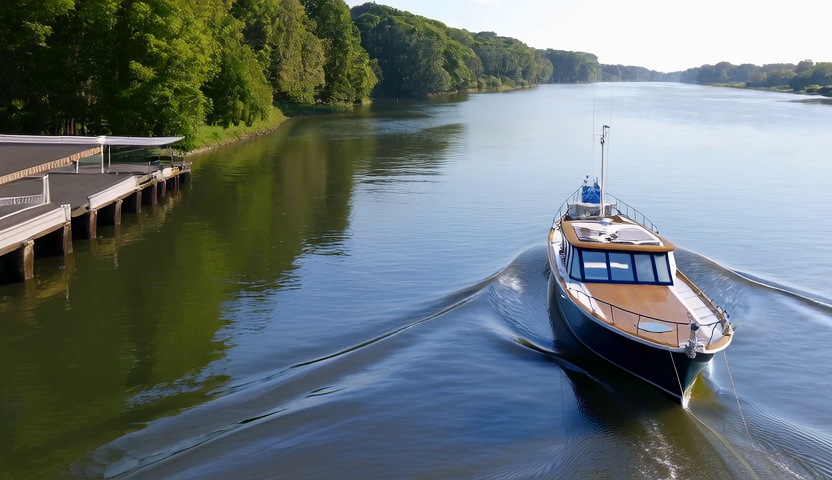}}
  \put(312.053,71.687){\includegraphics[width=59.646bp,height=34.411bp]{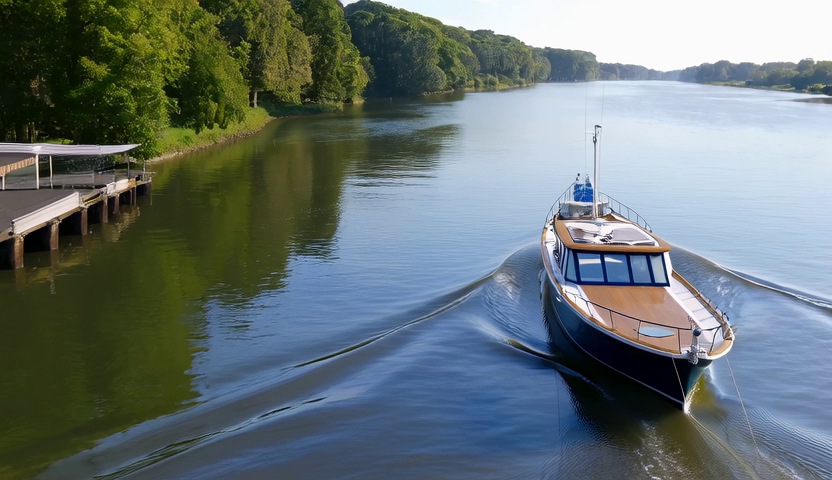}}
  \put(372.293,71.687){\includegraphics[width=59.646bp,height=34.411bp]{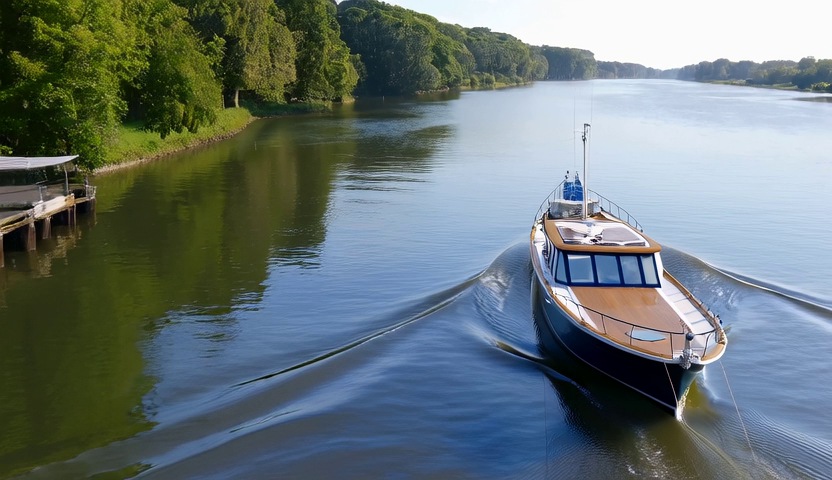}}
  \put(432.533,71.687){\includegraphics[width=59.646bp,height=34.411bp]{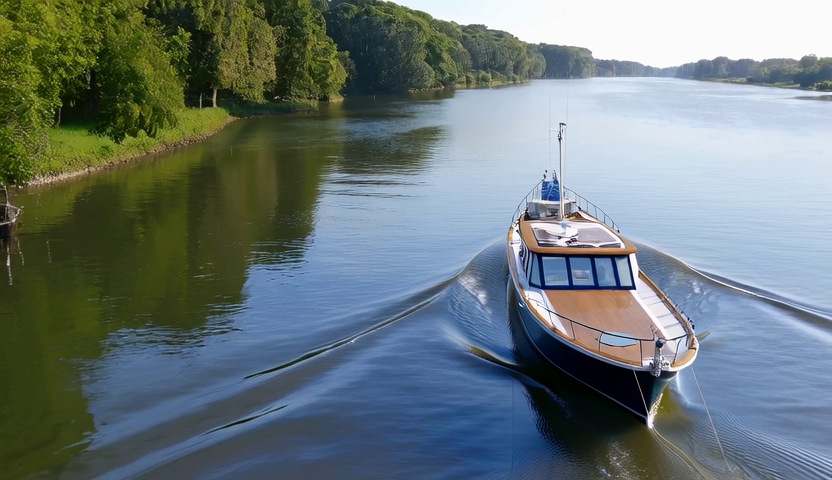}}
  \put(251.812,35.844){\includegraphics[width=59.646bp,height=34.411bp]{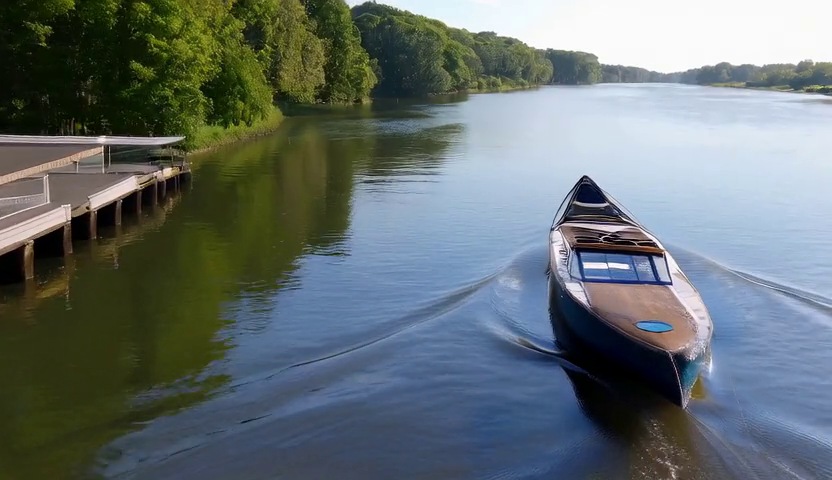}}
  \put(312.053,35.844){\includegraphics[width=59.646bp,height=34.411bp]{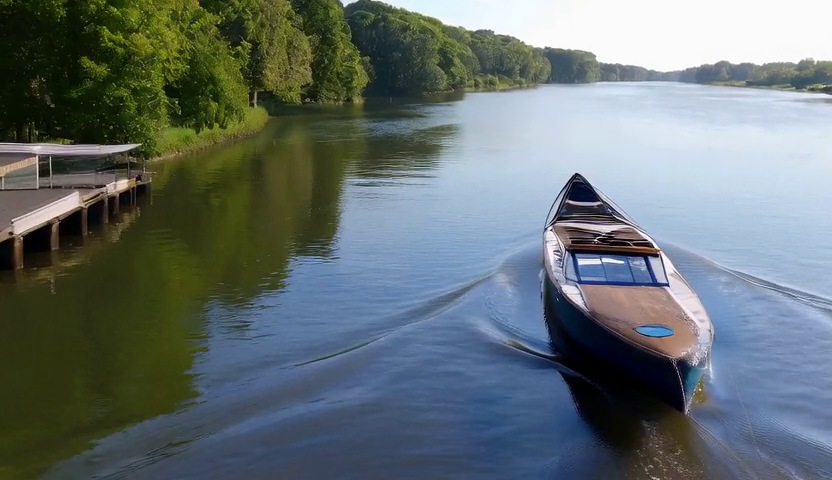}}
  \put(372.293,35.844){\includegraphics[width=59.646bp,height=34.411bp]{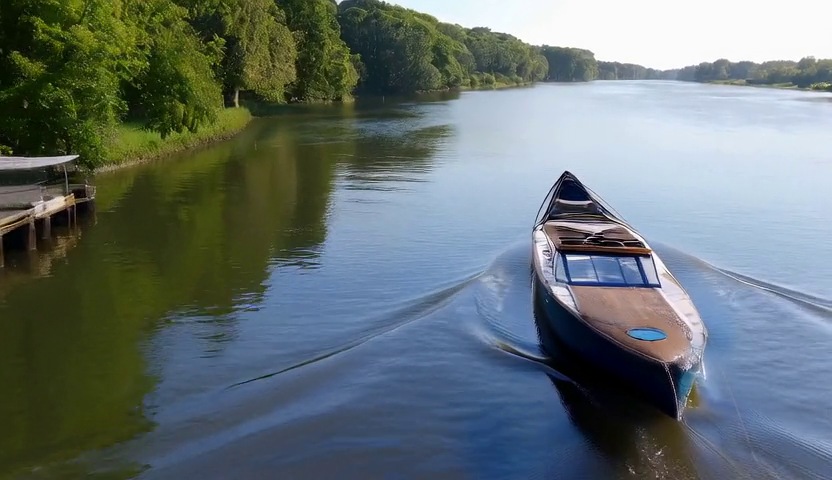}}
  \put(432.533,35.844){\includegraphics[width=59.646bp,height=34.411bp]{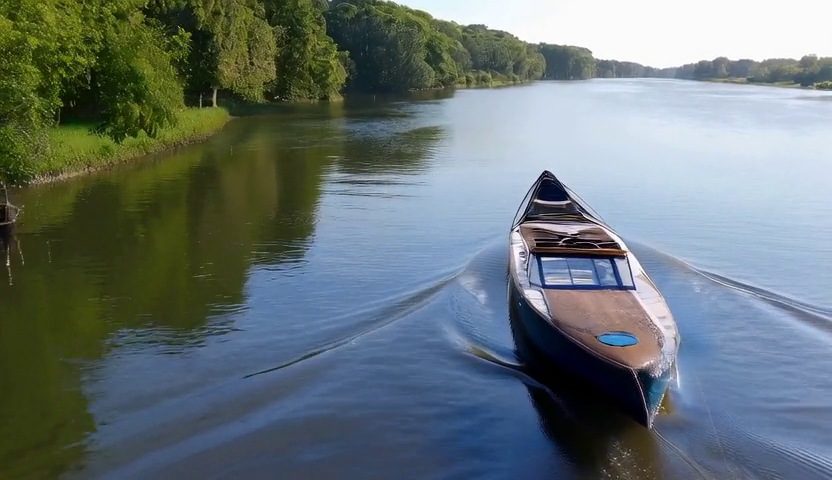}}
  \put(251.812,0){\includegraphics[width=59.646bp,height=34.411bp]{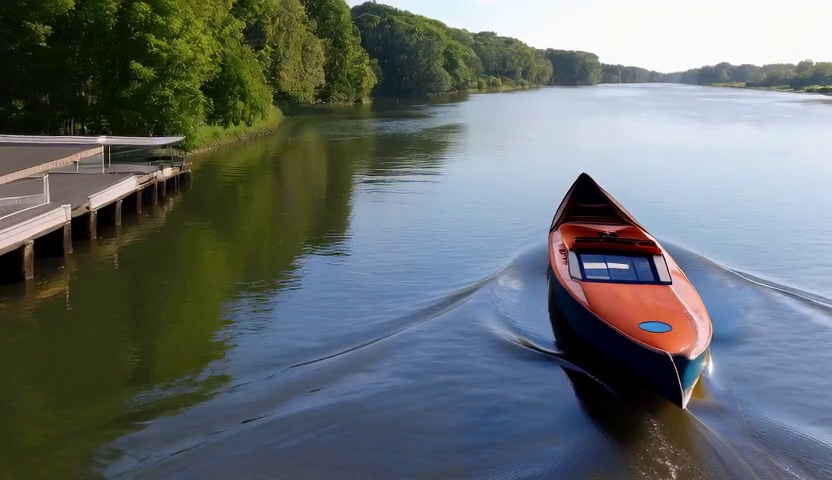}}
  \put(312.053,0){\includegraphics[width=59.646bp,height=34.411bp]{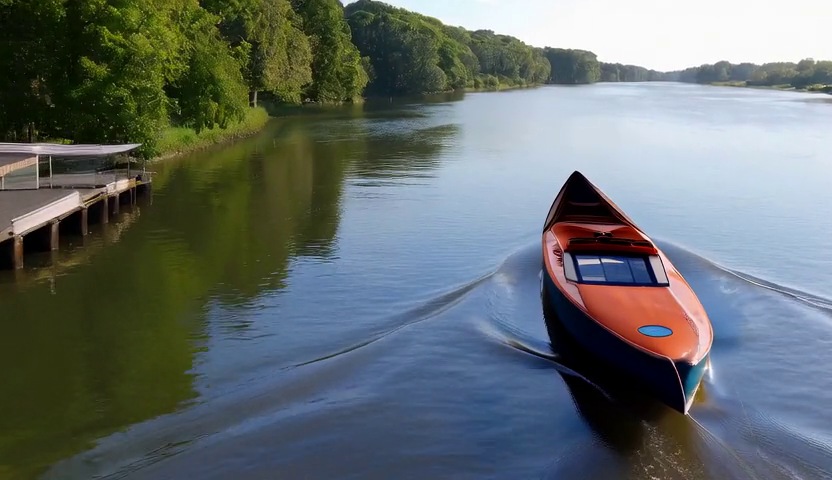}}
  \put(372.293,0){\includegraphics[width=59.646bp,height=34.411bp]{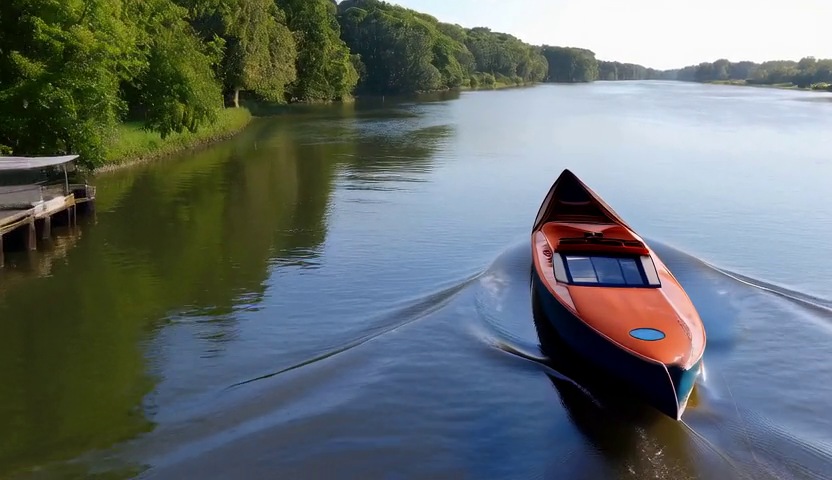}}
  \put(432.533,0){\includegraphics[width=59.646bp,height=34.411bp]{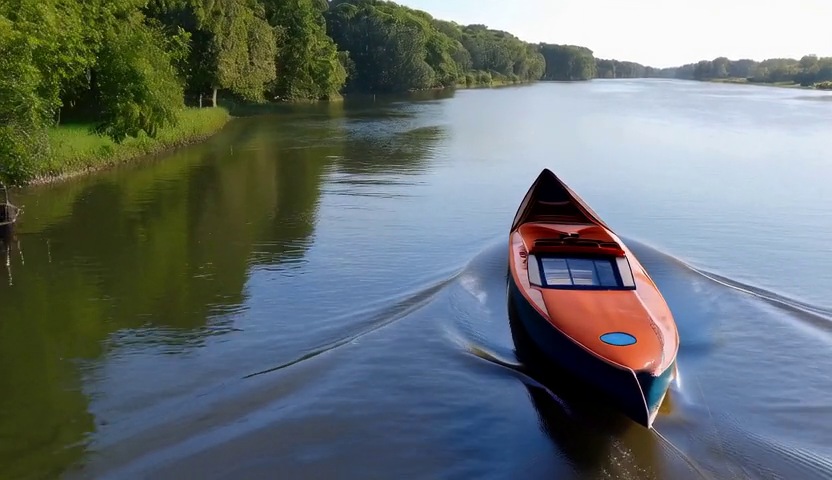}}
  \put(33.39,583.953){\scriptsize (a) Wan-Edit, non-rigid 0009, large brown bear$\rightarrow$large dinosaur}
  \put(303.56,583.953){\scriptsize (b) Wan-Edit, rigid 0051, two dogs$\rightarrow$two rabbits}
  \put(49.56,466.033){\scriptsize (c) FlowAlign, non-rigid 0019, tennis player$\rightarrow$robot}
  \put(295.97,466.033){\scriptsize (d) FlowAlign, rigid 0071, mallard duck$\rightarrow$white swan}
  \put(55.62,348.123){\scriptsize (e) FlowDirector, rigid 0099, jogger$\rightarrow$Ultraman}
  \put(293.63,348.123){\scriptsize (f) FlowDirector, non-rigid 0015, silver car$\rightarrow$hovercraft}
  \put(57.64,228.923){\scriptsize (g) VEFlow, non-rigid 0064, person$\rightarrow$Pikachu}
  \put(321.52,228.923){\scriptsize (h) VEFlow, rigid 0095, crow$\rightarrow$owl}
  \put(45.47,109.733){\scriptsize (i) FlowAnchor, rigid 0067, motorcyclist$\rightarrow$Spider-Man}
  \put(314.18,109.733){\scriptsize (j) FlowAnchor, rigid 0083, boat$\rightarrow$kayak}
  \end{picture}\par
  \vspace{3.72pt}
  \caption{\textbf{Additional results on the five editing methods.} Rows in each block: Source, Baseline, +Ours. $\lambda_{\mathrm{src}}/\lambda_{\mathrm{tar}}$ is $0.6/0.8$ for Wan-Edit and FlowAlign, $0.1/0.5$ for FlowDirector and FlowAnchor, and $0.3/0.5$ for VEFlow. FlowAnchor uses row/column strength 0.3 for both Baseline and +Ours (Tab.~1 of the main paper uses 0.30).}
  \label{S:fig:qual}
\end{figure*}

\begin{figure}[t]
  \setlength{\unitlength}{1bp}%
  \begin{picture}(236.25,173.092)
  \put(28.23,164.722){\small\textbf{Source}}
  \put(102.18,164.722){\small\textbf{Baseline}}
  \put(175.31,164.722){\small\textbf{Dual-PAG}}
  \put(4.73,152.772){\small\textbf{Helicopter $\rightarrow$ Drone}}
  \put(4.726,94.444){\includegraphics[width=73.24bp,height=53.323bp]{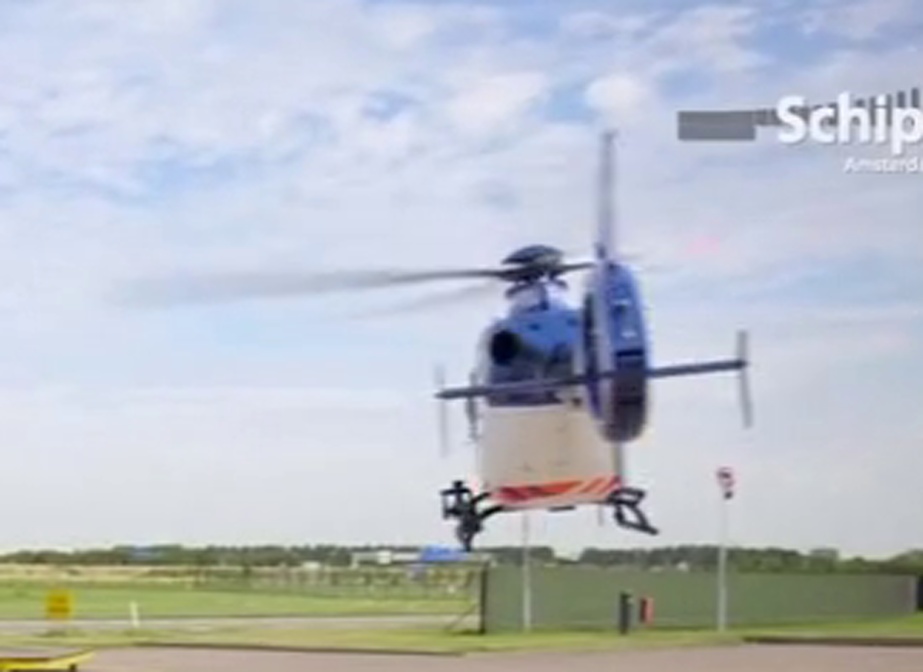}}
  \put(64.02,137.722){\setlength{\fboxsep}{2pt}\colorbox{scoregray}{\color{white}\footnotesize\textbf{1.3}}}
  \put(81.507,94.444){\includegraphics[width=73.24bp,height=53.323bp]{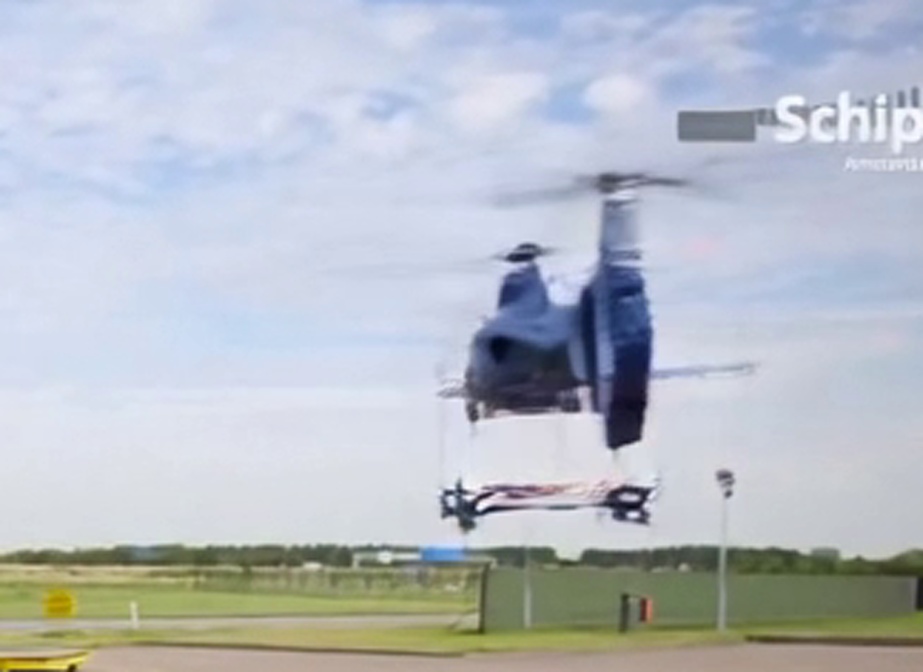}}
  \put(140.8,137.722){\setlength{\fboxsep}{2pt}\colorbox{scoregray}{\color{white}\footnotesize\textbf{6.6}}}
  \put(158.287,94.444){\includegraphics[width=73.24bp,height=53.323bp]{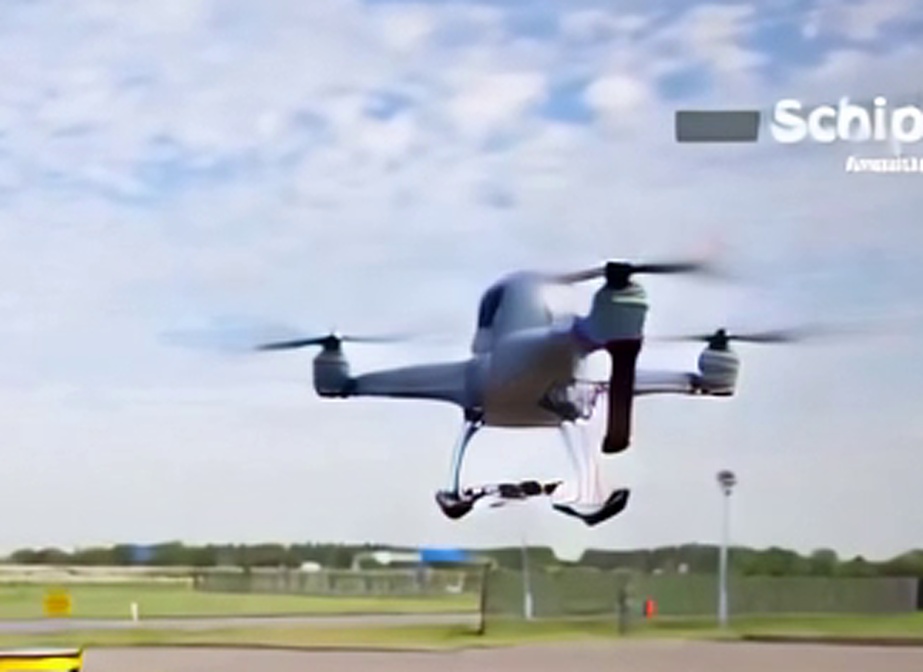}}
  \put(213.59,137.722){\setlength{\fboxsep}{2pt}\colorbox{scoregray}{\color{white}\footnotesize\textbf{53.9}}}
  \put(4.73,78.232){\small\textbf{SUV $\rightarrow$ Hovercraft}}
  \put(4.726,0){\includegraphics[width=73.235bp,height=73.235bp]{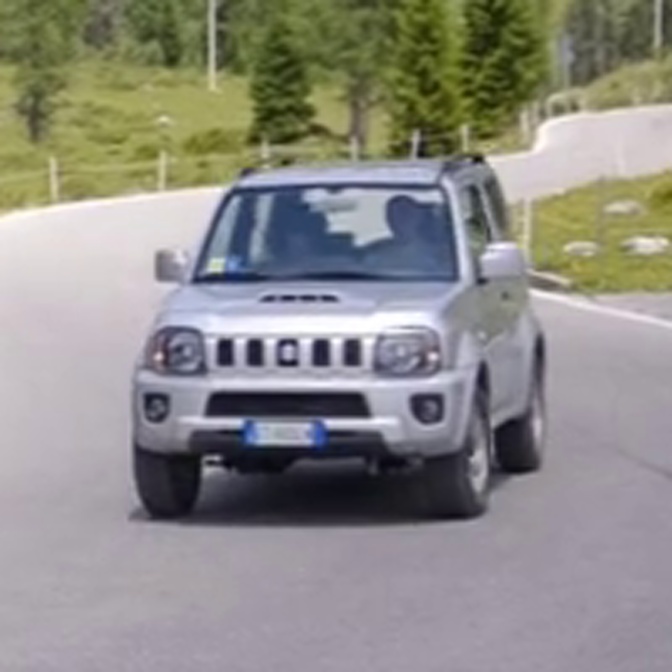}}
  \put(64.02,63.272){\setlength{\fboxsep}{2pt}\colorbox{scoregray}{\color{white}\footnotesize\textbf{0.3}}}
  \put(81.507,0){\includegraphics[width=73.235bp,height=73.235bp]{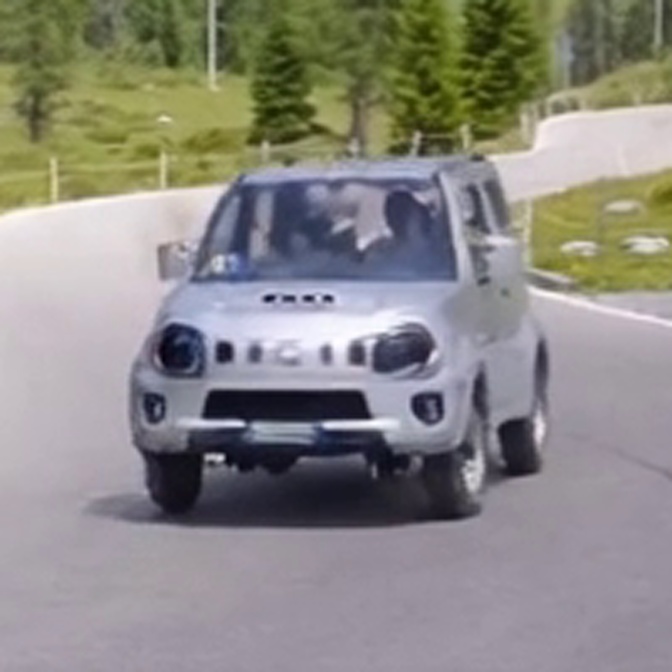}}
  \put(140.8,63.272){\setlength{\fboxsep}{2pt}\colorbox{scoregray}{\color{white}\footnotesize\textbf{1.7}}}
  \put(158.287,0){\includegraphics[width=73.235bp,height=73.235bp]{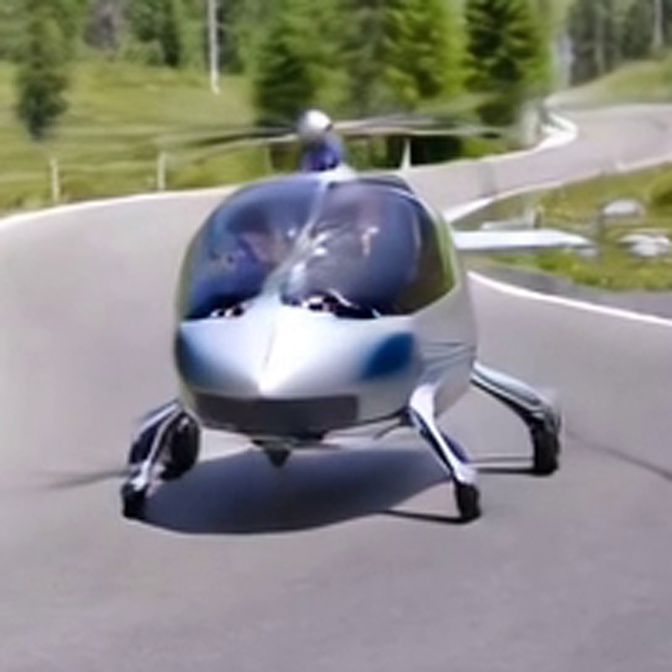}}
  \put(213.59,63.272){\setlength{\fboxsep}{2pt}\colorbox{scoregray}{\color{white}\footnotesize\textbf{48.9}}}
  \end{picture}\par
  \vspace{3.601pt}
  \caption{\textbf{Examples for the VORA Residue-free score.} Rows show two replacement scenes; columns show the source, baseline, and Dual-PAG results. The score for each image is overlaid at its upper-right corner.}
  \label{S:fig:vora-ex}
\end{figure}

\paragraph{Qualitative examples.} \Cref{S:fig:vora-ex} shows the object crops scored by VORA for two Wan-Edit replacements. For the helicopter-to-drone edit, the baseline retains the outline of the helicopter fuselage, while Dual-PAG produces a central body with rotors on outstretched arms (6.6 to 53.9). The SUV-to-hovercraft edit illustrates why the individual scores matter. The SUV's grille and wheels are no longer visible in the Dual-PAG crop, yet a rotor-like structure above the cabin makes the intended hovercraft difficult to recognize. Its score rises from 1.7 to 48.9, with VORA assigning nearly equal probabilities to clean target (48.9\%) and mixture (48.4\%).
% Figure 4: images and labels placed at the positions of the original layout

\section{Additional Qualitative Results}\label{S:sec:qual}
\Cref{S:fig:qual} presents additional qualitative results across all five editing methods at approximately 20\%, 40\%, 60\%, and 80\% of each video.

The baseline results exhibit three recurring failure patterns: insufficient object replacement (c), persistence of source-specific appearance (a, b, d, f, i, j), and incomplete target structure formation (e, f, g). Dual-PAG alleviates these failures by suppressing source-specific visual traces and reinforcing target-defining structures, as illustrated by the mechanical joints of the robot (c) and the rounded cabin of the hovercraft (f). These improvements are consistent with the complementary roles of Source-PAG and Target-PAG.

The edited objects generally follow the source motion while preserving the surrounding scene. However, some source-specific features remain, such as the dark plumage in (h) and the cabin windows in (j).

\subsection{FlowAnchor}\label{S:sec:qual-fa}
% Figure 5: images and labels placed at the positions of the original layout
\begin{figure*}[t]
  \setlength{\unitlength}{1bp}%
  \begin{picture}(495,233.683)
  \put(2.824,190.878){\includegraphics[width=59.646bp,height=34.411bp]{supp/figures/fig5/fig5_001.jpg}}
  \put(63.065,190.878){\includegraphics[width=59.646bp,height=34.411bp]{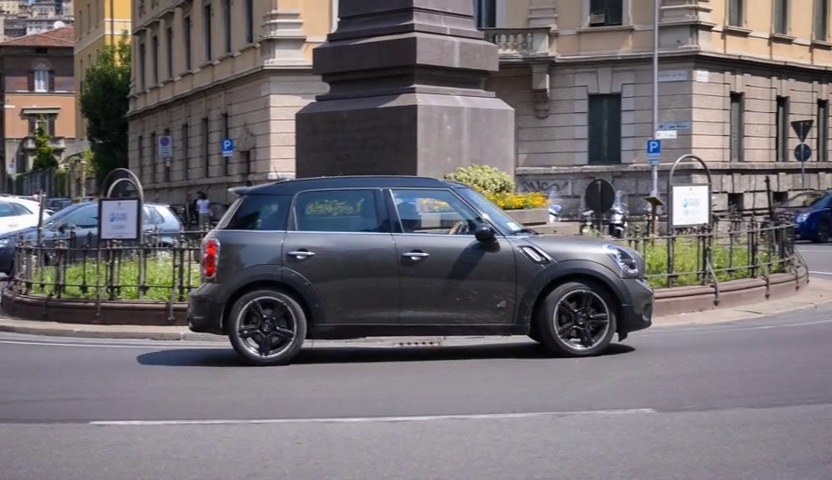}}
  \put(123.305,190.878){\includegraphics[width=59.646bp,height=34.411bp]{supp/figures/fig5/fig5_003.jpg}}
  \put(183.545,190.878){\includegraphics[width=59.646bp,height=34.411bp]{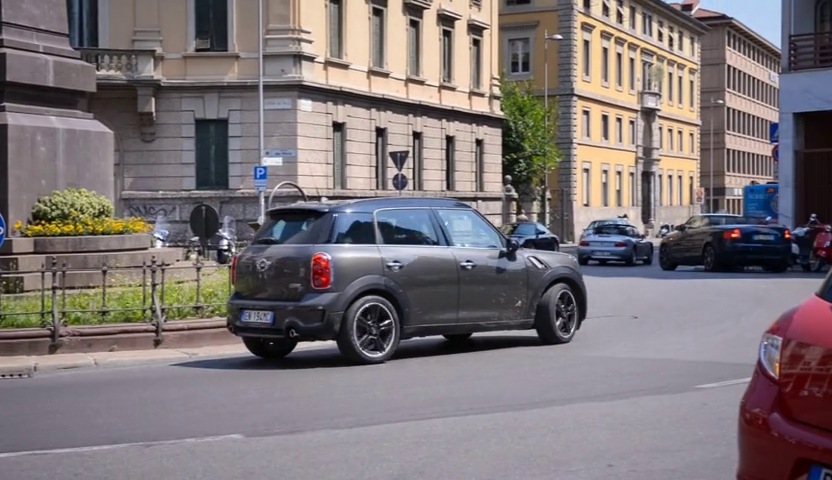}}
  \put(2.824,155.034){\includegraphics[width=59.646bp,height=34.411bp]{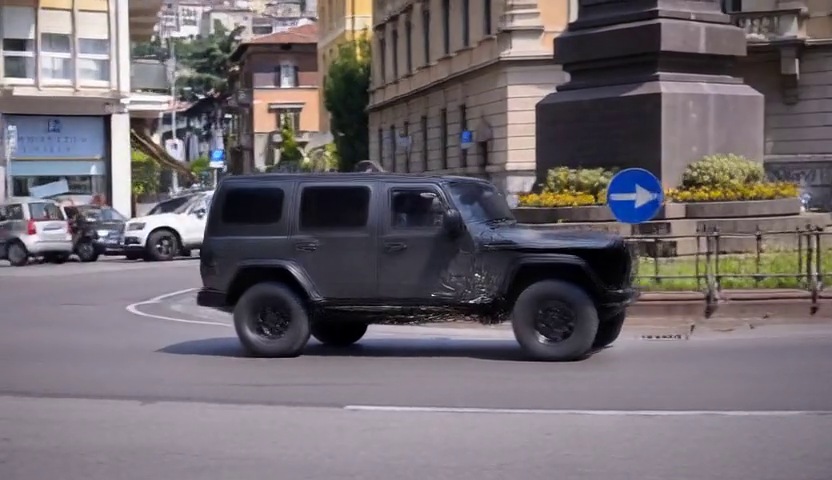}}
  \put(63.065,155.034){\includegraphics[width=59.646bp,height=34.411bp]{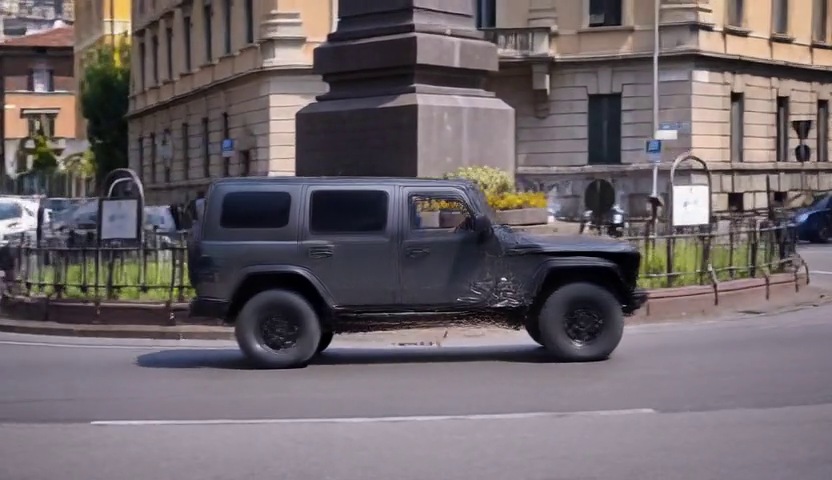}}
  \put(123.305,155.034){\includegraphics[width=59.646bp,height=34.411bp]{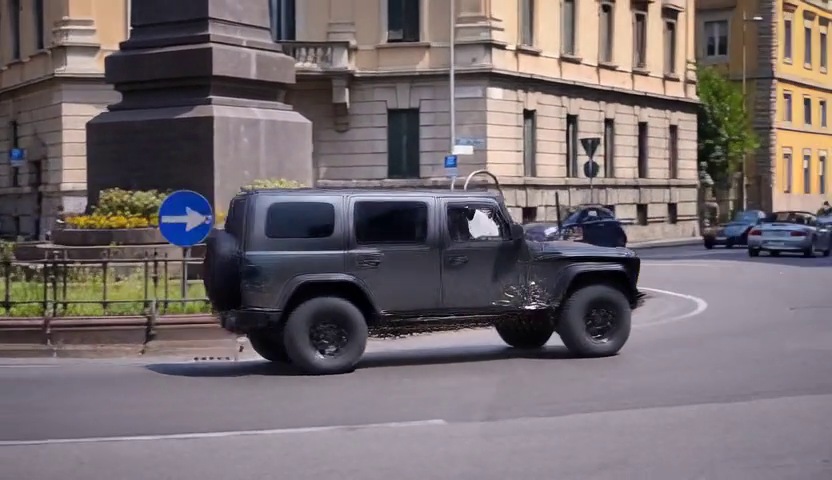}}
  \put(183.545,155.034){\includegraphics[width=59.646bp,height=34.411bp]{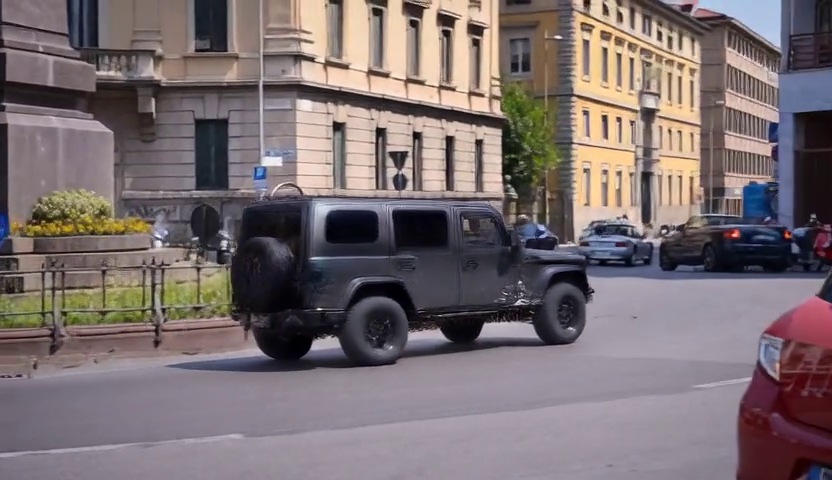}}
  \put(2.824,119.191){\includegraphics[width=59.646bp,height=34.411bp]{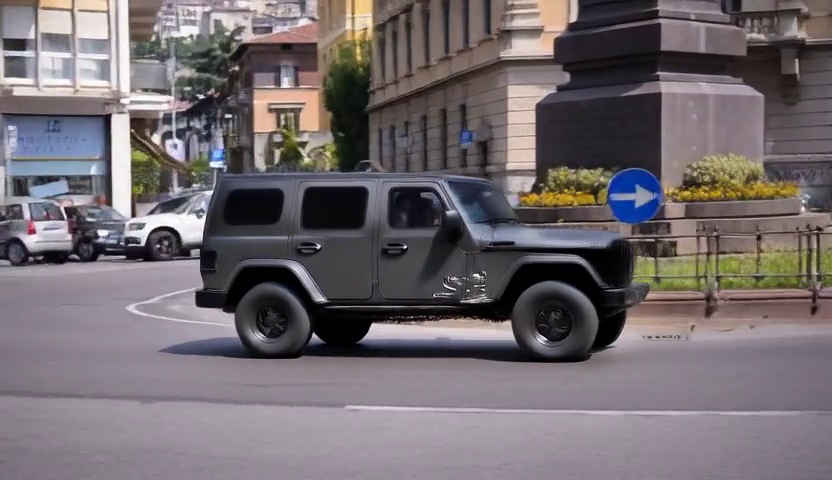}}
  \put(63.065,119.191){\includegraphics[width=59.646bp,height=34.411bp]{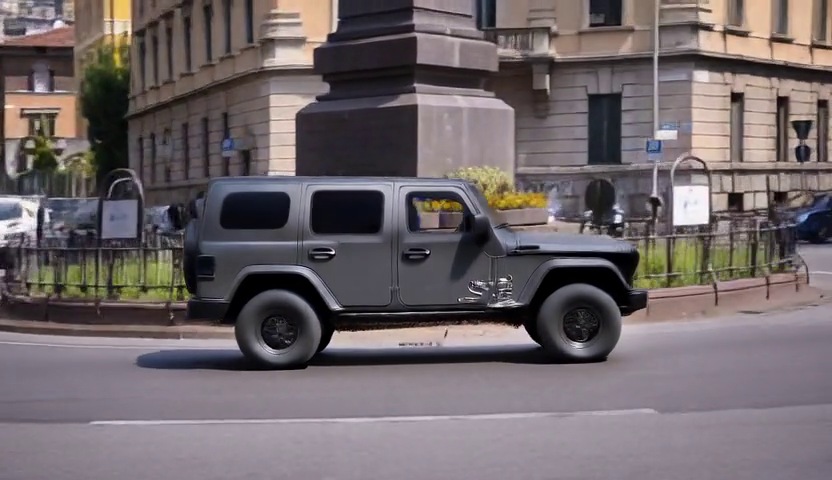}}
  \put(123.305,119.191){\includegraphics[width=59.646bp,height=34.411bp]{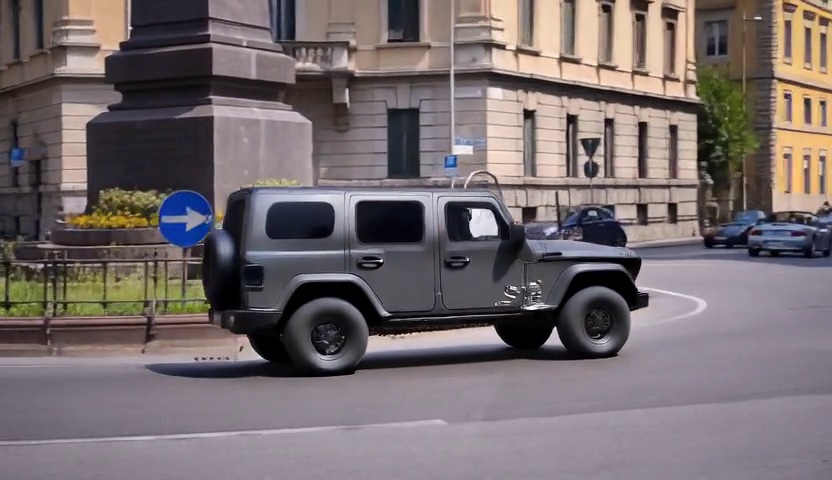}}
  \put(183.545,119.191){\includegraphics[width=59.646bp,height=34.411bp]{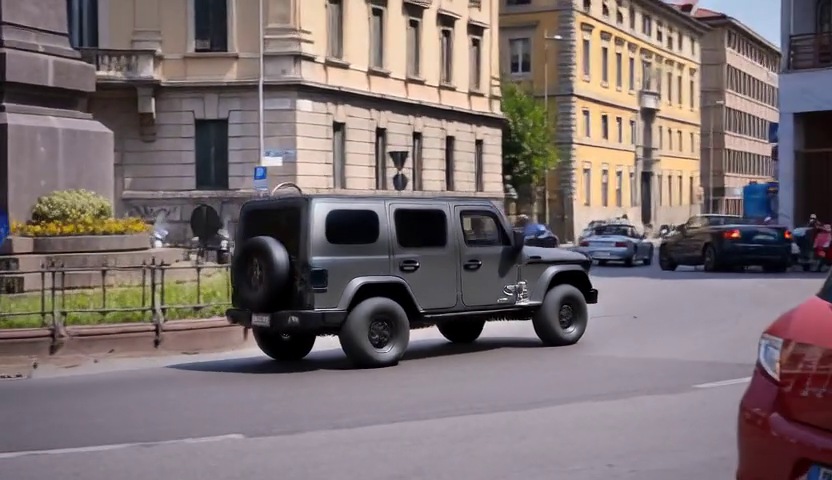}}
  \put(251.812,190.878){\includegraphics[width=59.646bp,height=34.411bp]{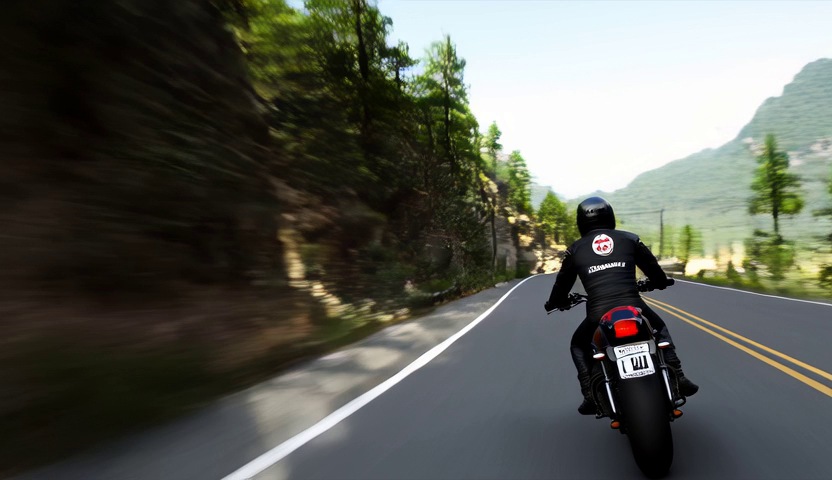}}
  \put(312.053,190.878){\includegraphics[width=59.646bp,height=34.411bp]{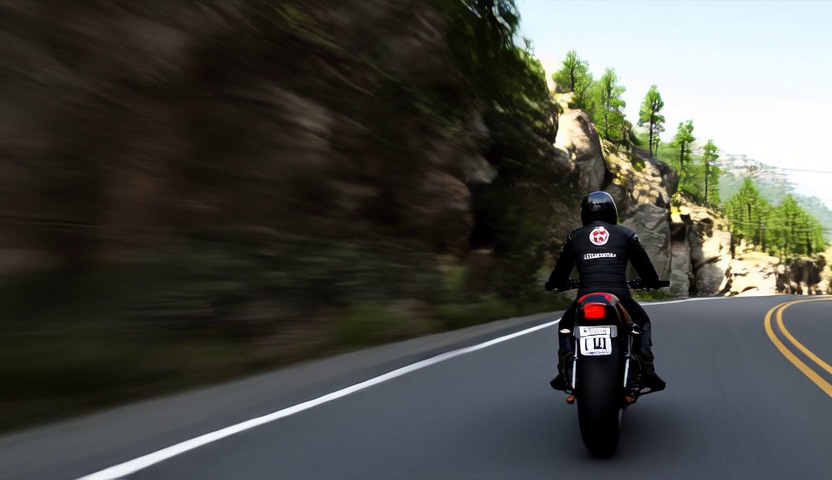}}
  \put(372.293,190.878){\includegraphics[width=59.646bp,height=34.411bp]{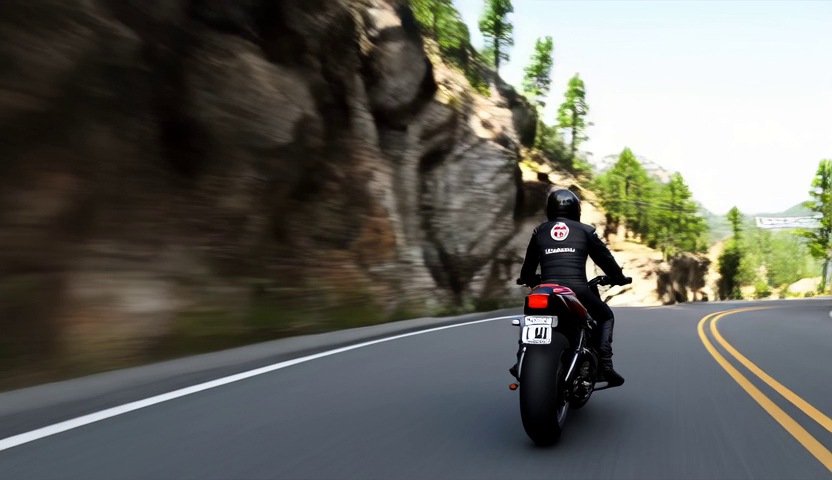}}
  \put(432.533,190.878){\includegraphics[width=59.646bp,height=34.411bp]{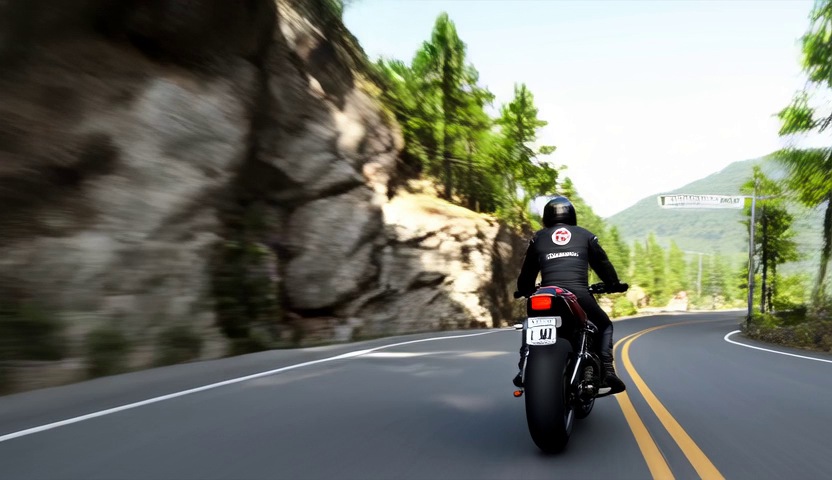}}
  \put(251.812,155.034){\includegraphics[width=59.646bp,height=34.411bp]{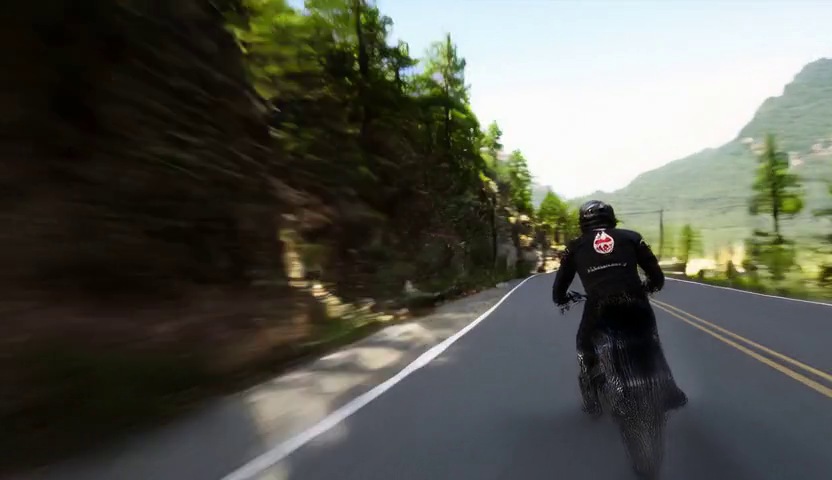}}
  \put(312.053,155.034){\includegraphics[width=59.646bp,height=34.411bp]{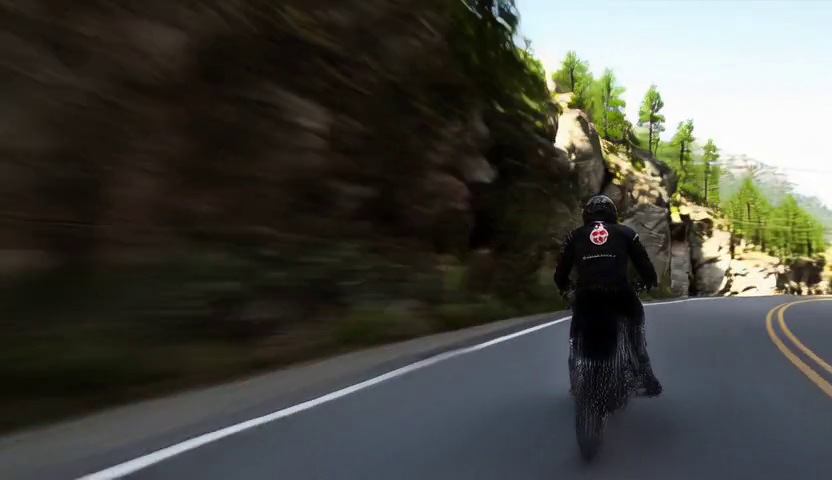}}
  \put(372.293,155.034){\includegraphics[width=59.646bp,height=34.411bp]{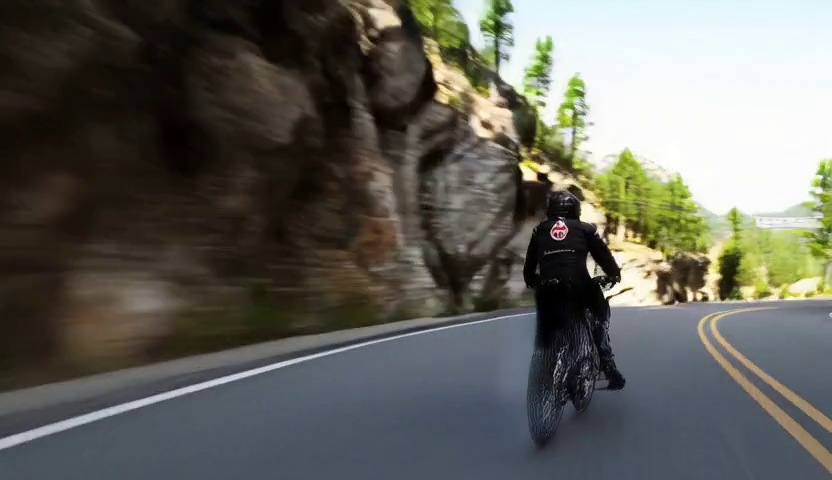}}
  \put(432.533,155.034){\includegraphics[width=59.646bp,height=34.411bp]{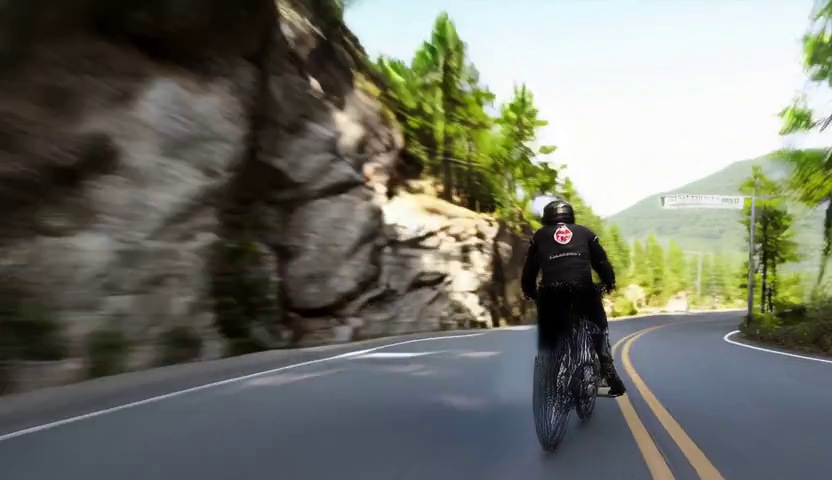}}
  \put(251.812,119.191){\includegraphics[width=59.646bp,height=34.411bp]{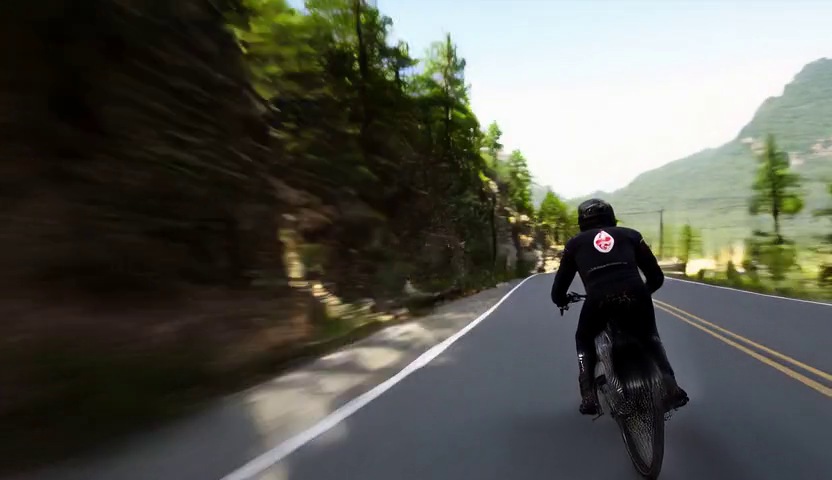}}
  \put(312.053,119.191){\includegraphics[width=59.646bp,height=34.411bp]{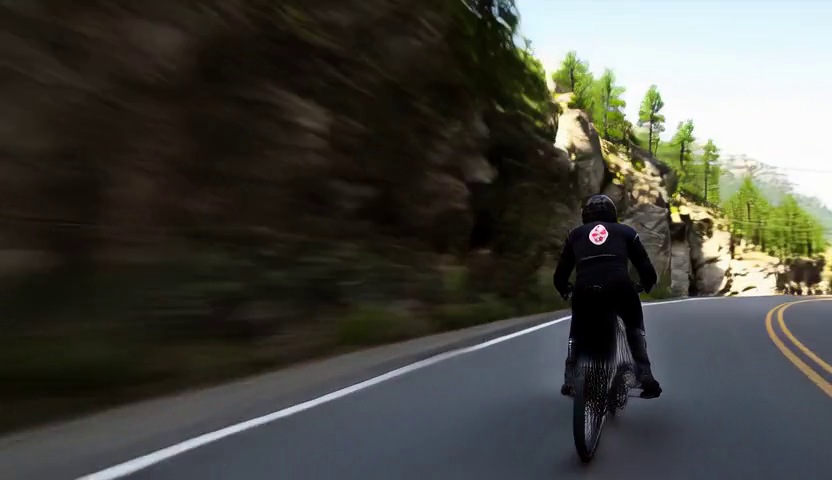}}
  \put(372.293,119.191){\includegraphics[width=59.646bp,height=34.411bp]{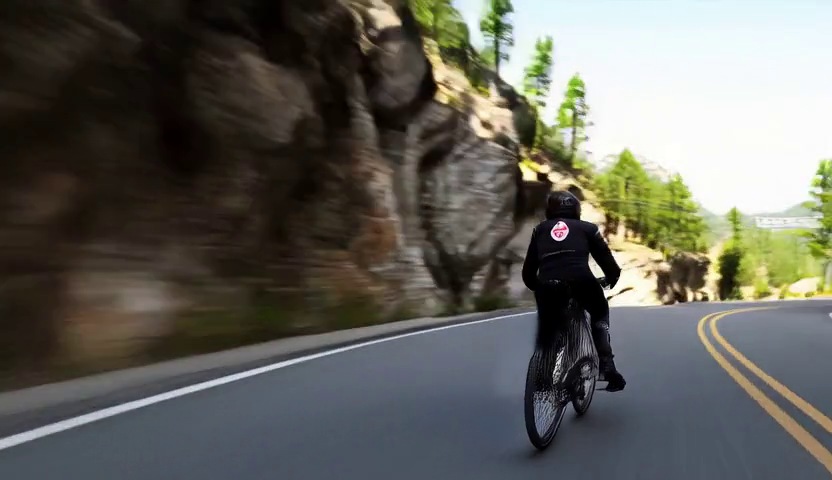}}
  \put(432.533,119.191){\includegraphics[width=59.646bp,height=34.411bp]{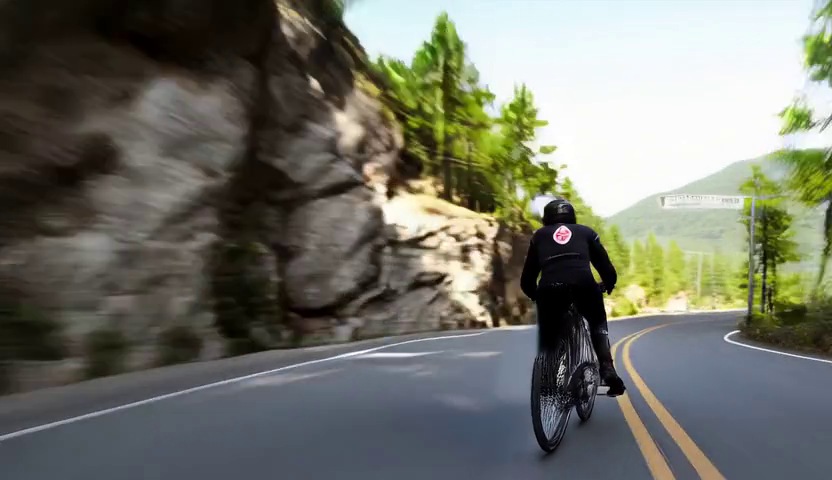}}
  \put(2.824,71.687){\includegraphics[width=59.646bp,height=34.411bp]{supp/figures/fig5/fig5_025.jpg}}
  \put(63.065,71.687){\includegraphics[width=59.646bp,height=34.411bp]{supp/figures/fig5/fig5_026.jpg}}
  \put(123.305,71.687){\includegraphics[width=59.646bp,height=34.411bp]{supp/figures/fig5/fig5_027.jpg}}
  \put(183.545,71.687){\includegraphics[width=59.646bp,height=34.411bp]{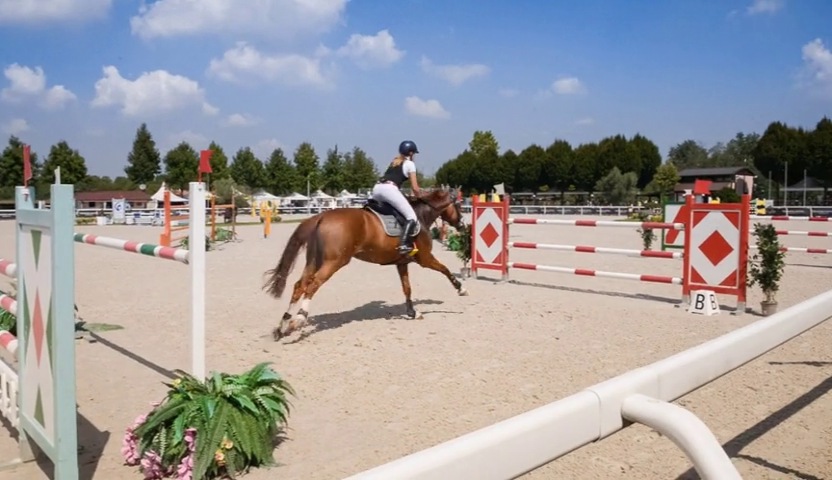}}
  \put(2.824,35.843){\includegraphics[width=59.646bp,height=34.411bp]{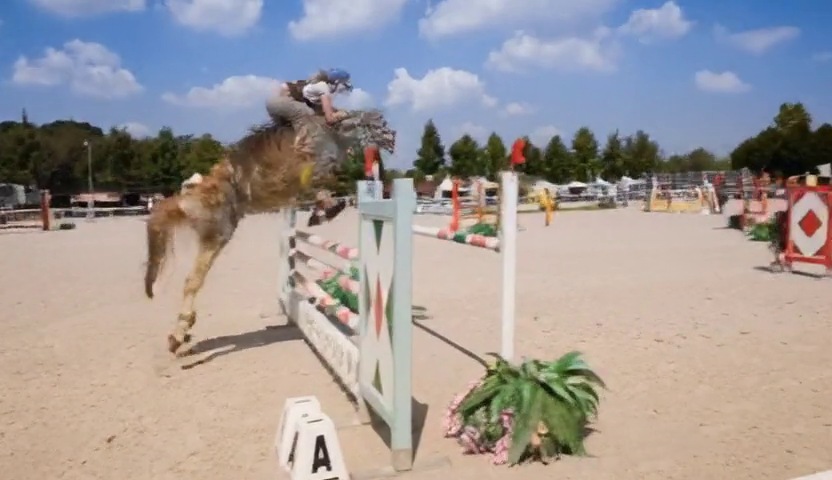}}
  \put(63.065,35.843){\includegraphics[width=59.646bp,height=34.411bp]{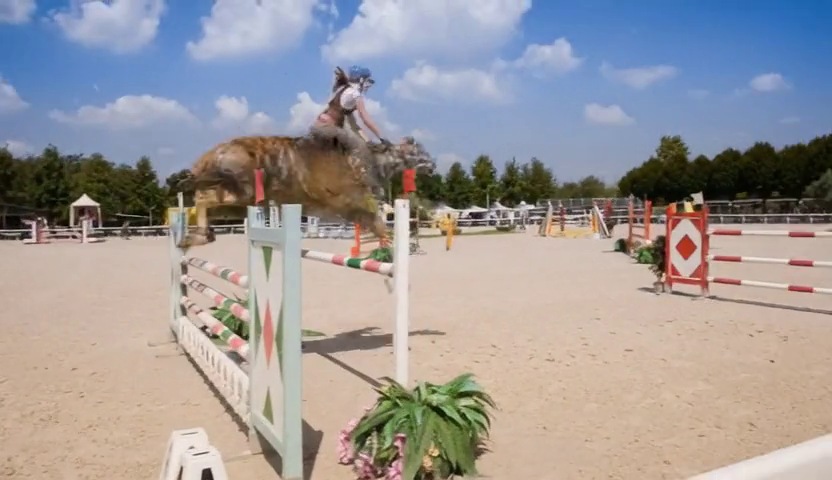}}
  \put(123.305,35.843){\includegraphics[width=59.646bp,height=34.411bp]{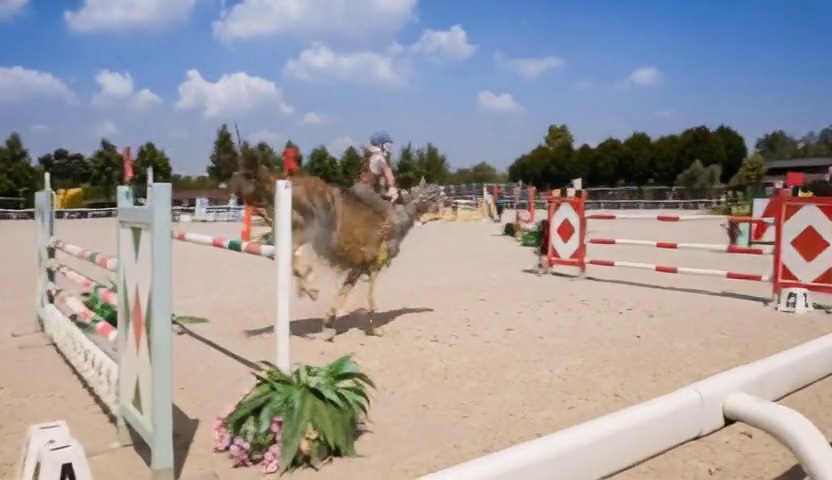}}
  \put(183.545,35.843){\includegraphics[width=59.646bp,height=34.411bp]{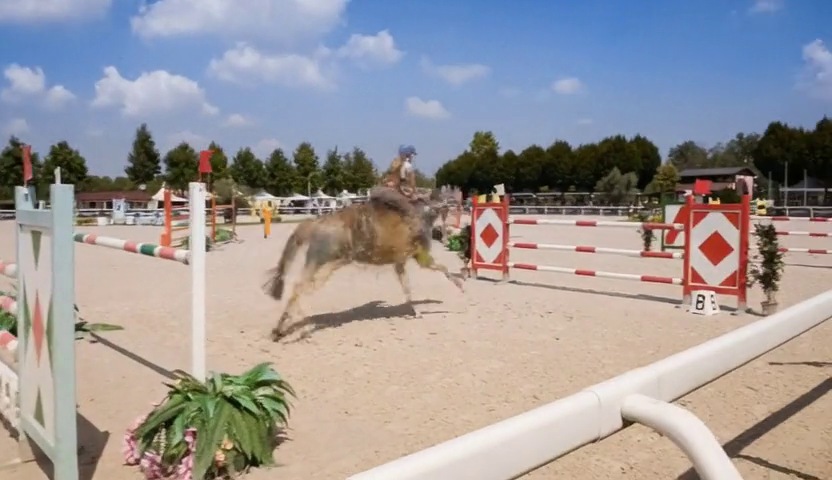}}
  \put(2.824,0){\includegraphics[width=59.646bp,height=34.411bp]{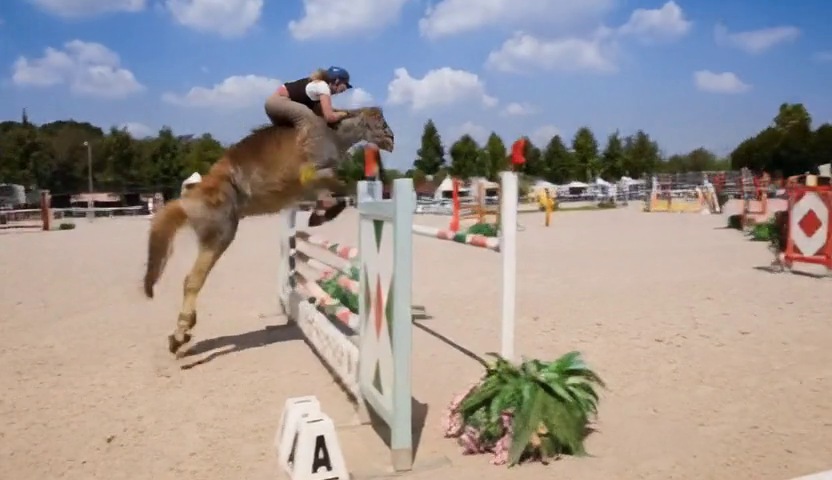}}
  \put(63.065,0){\includegraphics[width=59.646bp,height=34.411bp]{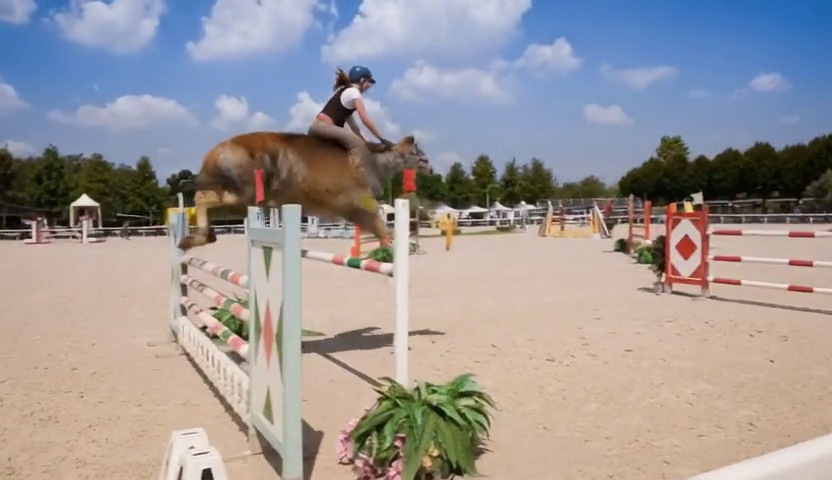}}
  \put(123.305,0){\includegraphics[width=59.646bp,height=34.411bp]{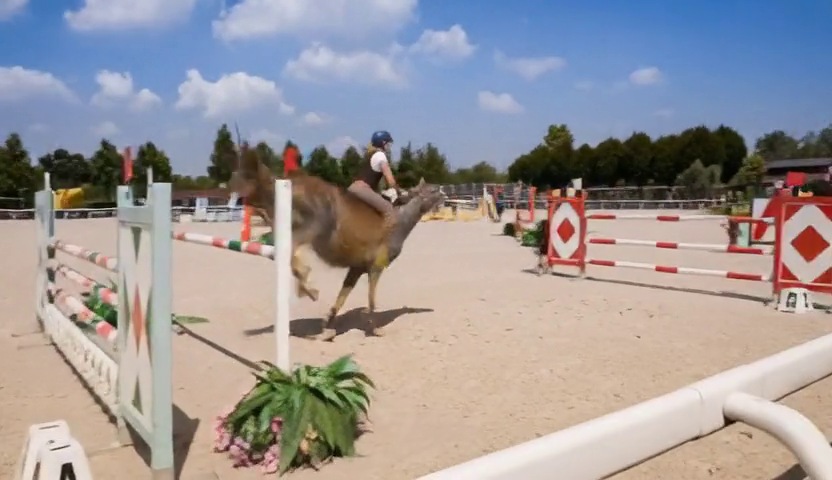}}
  \put(183.545,0){\includegraphics[width=59.646bp,height=34.411bp]{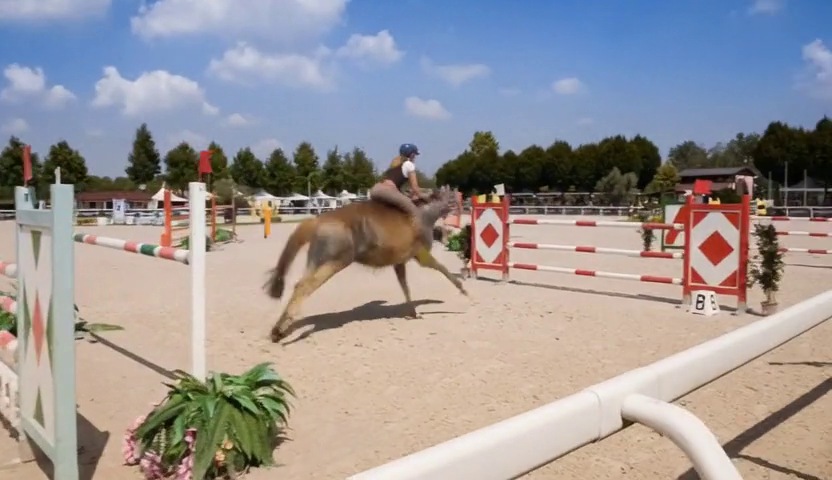}}
  \put(251.812,71.687){\includegraphics[width=59.646bp,height=34.411bp]{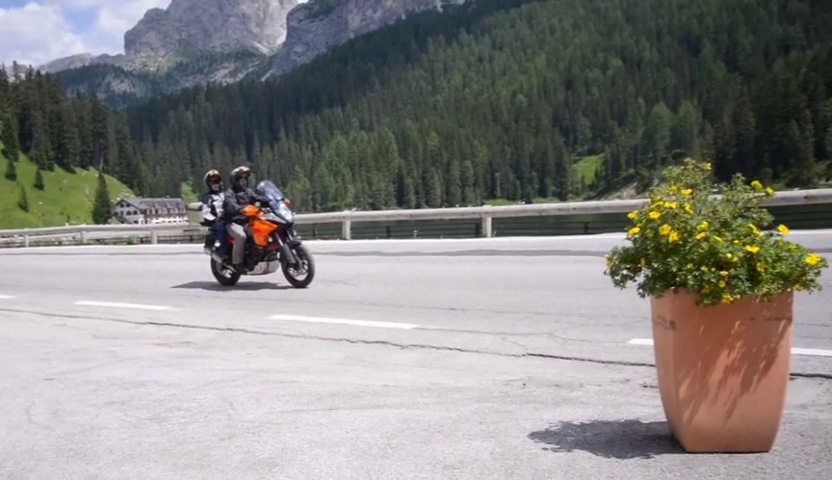}}
  \put(312.053,71.687){\includegraphics[width=59.646bp,height=34.411bp]{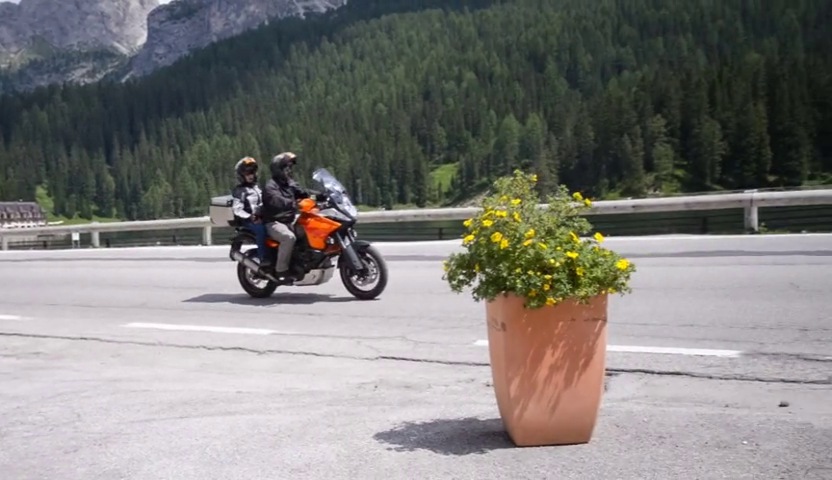}}
  \put(372.293,71.687){\includegraphics[width=59.646bp,height=34.411bp]{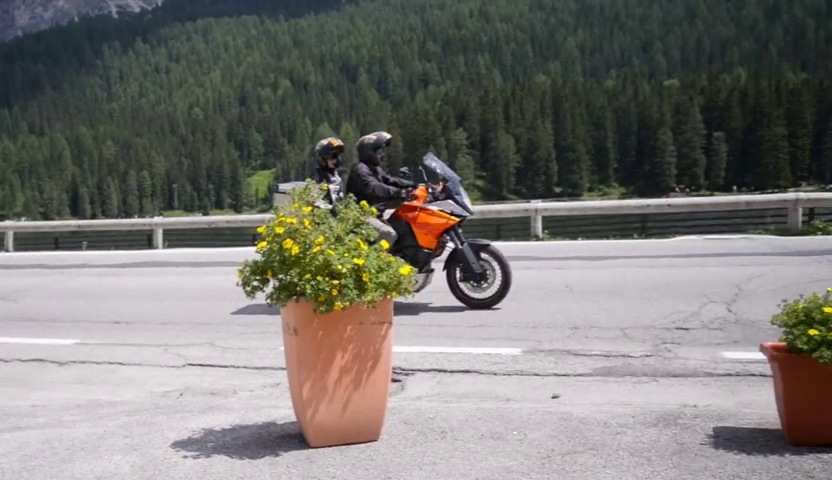}}
  \put(432.533,71.687){\includegraphics[width=59.646bp,height=34.411bp]{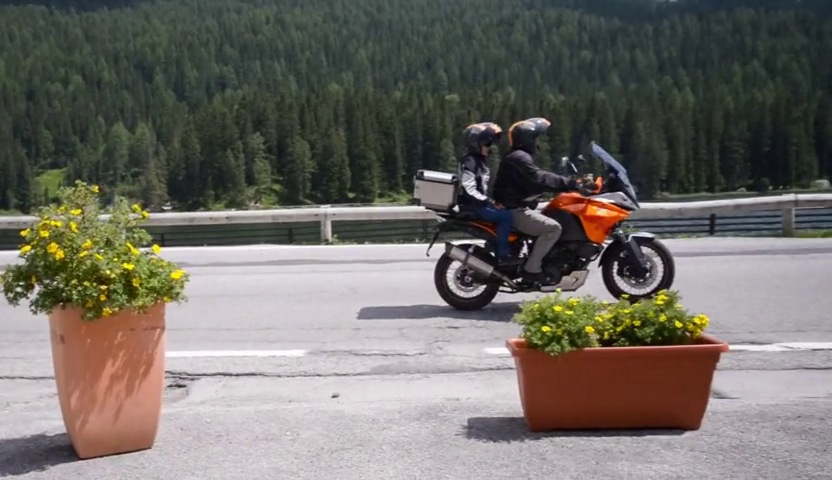}}
  \put(251.812,35.843){\includegraphics[width=59.646bp,height=34.411bp]{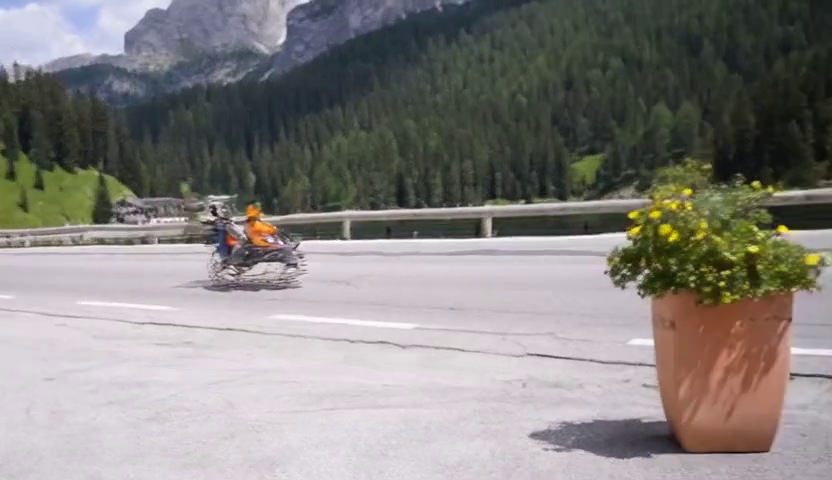}}
  \put(312.053,35.843){\includegraphics[width=59.646bp,height=34.411bp]{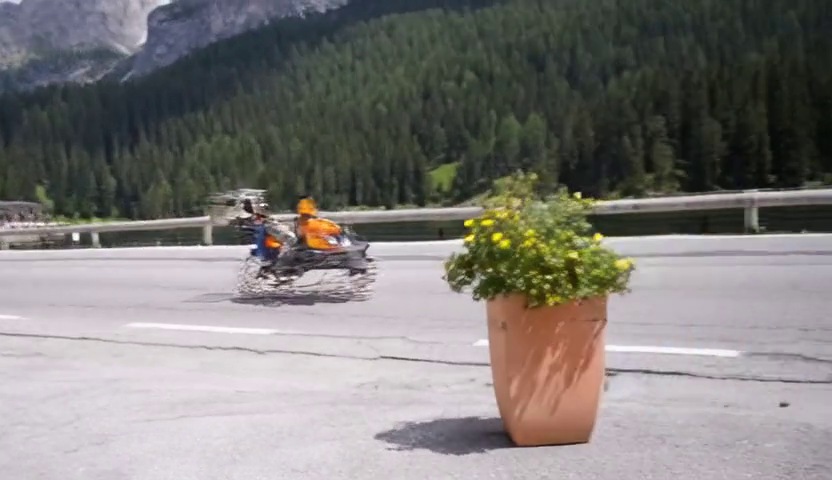}}
  \put(372.293,35.843){\includegraphics[width=59.646bp,height=34.411bp]{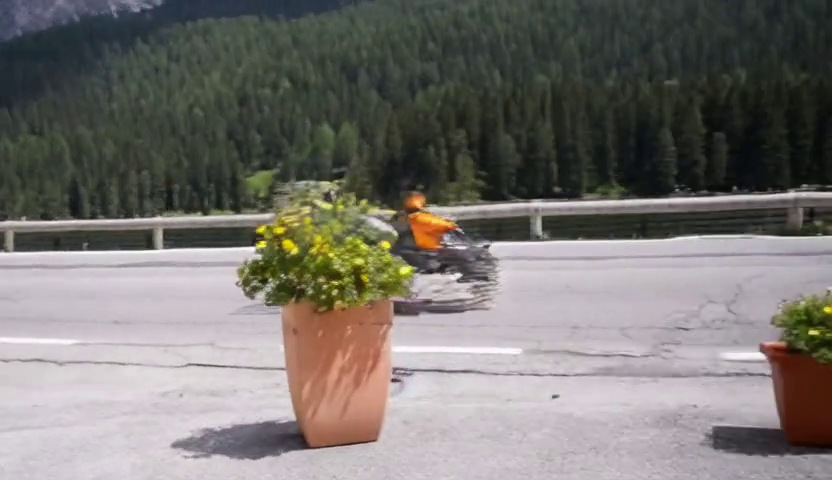}}
  \put(432.533,35.843){\includegraphics[width=59.646bp,height=34.411bp]{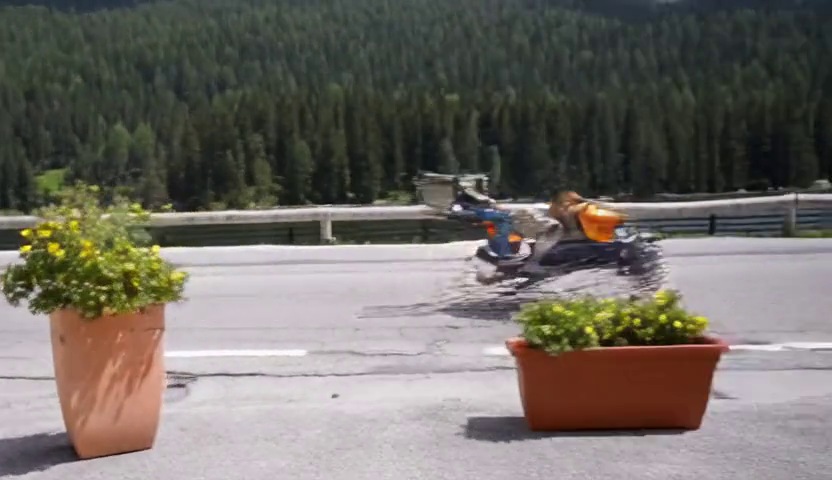}}
  \put(251.812,0){\includegraphics[width=59.646bp,height=34.411bp]{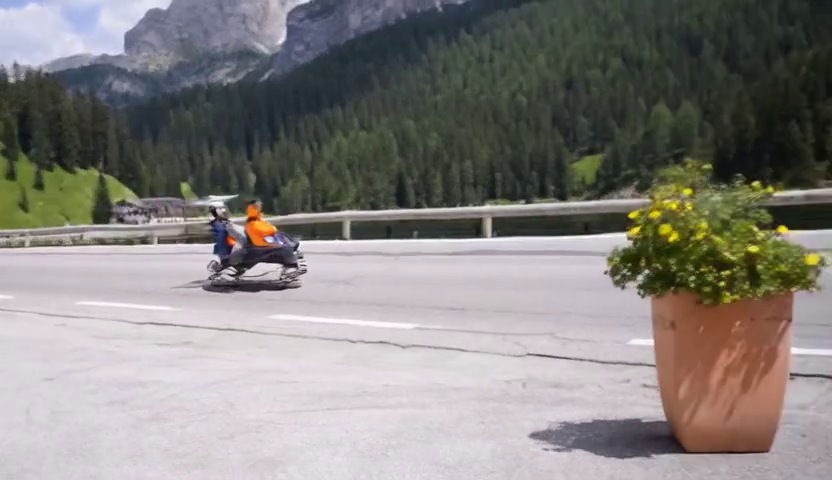}}
  \put(312.053,0){\includegraphics[width=59.646bp,height=34.411bp]{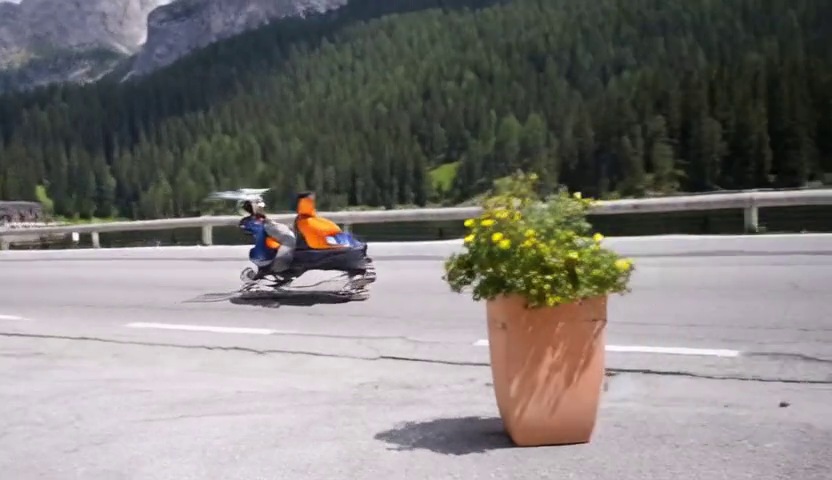}}
  \put(372.293,0){\includegraphics[width=59.646bp,height=34.411bp]{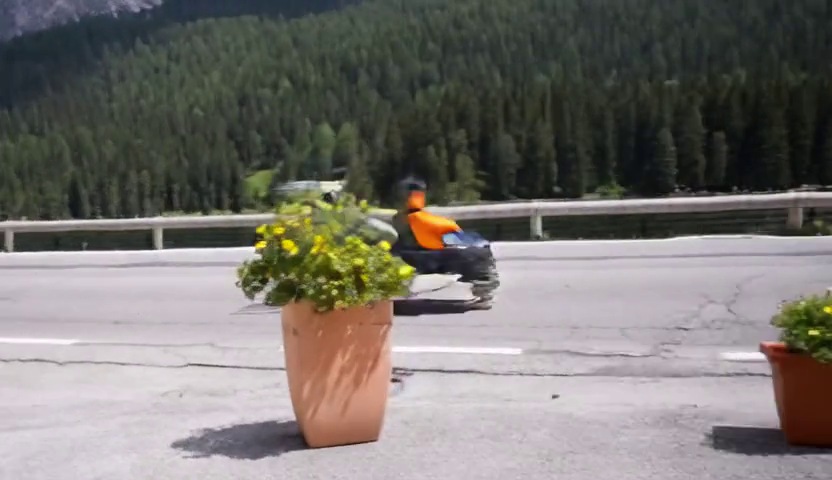}}
  \put(432.533,0){\includegraphics[width=59.646bp,height=34.411bp]{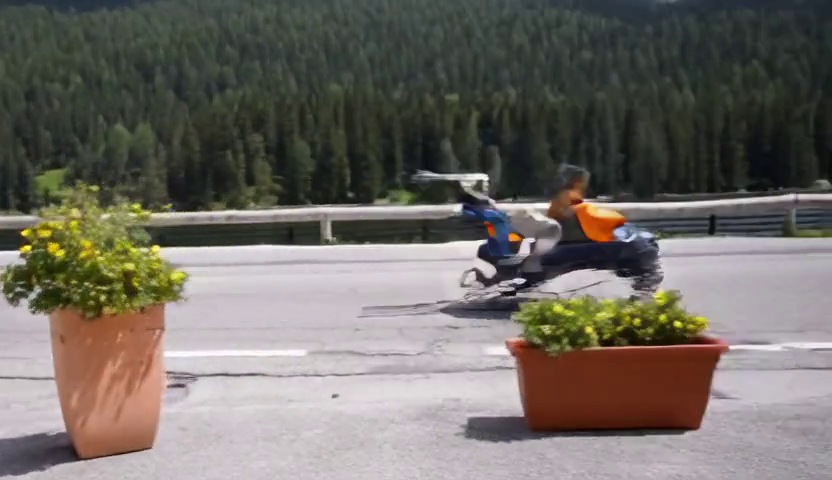}}
  \put(41.1,228.923){\scriptsize (a) FlowAnchor, rigid 0004, grey Mini Cooper$\rightarrow$grey jeep}
  \put(302,228.923){\scriptsize (b) FlowAnchor, rigid 0080, motorcycle$\rightarrow$bicycle}
  \put(35.01,109.733){\scriptsize (c) FlowAnchor, non-rigid 0016, horse with a rider$\rightarrow$kangaroo}
  \put(270.79,109.733){\scriptsize (d) FlowAnchor, non-rigid 0038, motorbike with two riders$\rightarrow$hovercraft}
  \end{picture}\par
  \vspace{3.72pt}
  \caption{\textbf{More FlowAnchor results.} Rows in each block: Source, Baseline, +Ours. As in Fig.~\ref{S:fig:qual}, Baseline and +Ours both use row/column strength 0.3, with $\lambda_{\mathrm{src}}/\lambda_{\mathrm{tar}}=0.1/0.5$ for +Ours.}
  \label{S:fig:qual-fa}
\end{figure*}

\Cref{S:fig:qual-fa} presents additional qualitative results on FlowAnchor. Dual-PAG reduces source residue and improves target geometry, as illustrated by the square front of the jeep (a) and the clearer bicycle wheels (b). However, the improvements are less pronounced than those observed with other editing methods, as further discussed in \cref{S:sec:limit}.

\paragraph{Videos.} We also provide supplementary videos for all five editing methods, including FlowAnchor, to facilitate assessment of source residue and temporal consistency.

\section{PAG Strength}\label{S:sec:strength}
We investigate the sensitivity of Dual-PAG to the guidance strengths $\lsrc$ and $\ltar$ on Wan-Edit and FlowDirector. As shown in \cref{S:tab:strength}, we vary one strength while fixing the other at its reference value. The reference strengths of Source-PAG and Target-PAG are 0.6 and 0.8 for Wan-Edit and 0.1 and 0.5 for FlowDirector, respectively. A strength of zero disables the corresponding PAG term. All comparisons use the clips listed in \cref{S:tab:clips} with the same sampler and random seed. The same masking rule is used across all PAG configurations.

On Wan-Edit, increasing $\lsrc$ from 0 to 0.6 improves FiVE-Acc from 36.54 to 51.92, indicating that source suppression contributes to successful object replacement. On FlowDirector, Source-PAG improves VORA Residue-free from 25.2 to 26.6 without changing FiVE-Acc. Removing Target-PAG reduces editing accuracy on both methods, highlighting its contribution to target formation. These results suggest that the relative contributions of the two PAG terms depend on the underlying editing method.

The reference strengths were fixed prior to this sensitivity analysis. Increasing $\ltar$ to 1.0 improves FiVE-Acc from 71.15 to 76.92 but reduces VORA Residue-free from 26.6 to 25.7. This trade-off suggests that stronger guidance does not necessarily lead to more effective source residue suppression. Note that a single binary decision in FiVE-YN or FiVE-MC corresponds to 1.92\,pp in FiVE-Acc on this subset.

\section{PAG Signs}\label{S:sec:sign}
We examine the directional roles of Source-PAG and Target-PAG by reversing their signs individually and jointly on Wan-Edit and FlowDirector. In \cref{S:tab:sign}, $T$ and $S$ denote the Target-PAG and Source-PAG terms, respectively, with $T-S$ representing the default configuration of Dual-PAG.

Reversing Target-PAG substantially degrades editing accuracy, reducing FiVE-Acc from 51.92 to 15.38 on Wan-Edit and from 71.15 to 36.54 on FlowDirector. The consistent degradation across both methods supports the positive guidance direction of Target-PAG for target structure formation.

Reversing Source-PAG reduces FiVE-Acc from 51.92 to 21.15 on Wan-Edit. Although FlowDirector retains the same FiVE-Acc of 71.15, VORA Residue-free decreases from 26.6 to 24.3. The corresponding score on Wan-Edit also decreases from 9.3 to 4.7. These results indicate that subtracting Source-PAG contributes to source residue suppression even when its effect on editing accuracy is limited.

Overall, these results support the asymmetric sign design of Dual-PAG, which reinforces target-specific structures while suppressing source-specific residues.

\section{PAG Scheduling and Cost}\label{S:sec:sched}
To reduce the additional computational cost of Dual-PAG, we investigate how the timing and number of PAG-active steps affect editing performance (Table~\ref{S:tab:sched}). Compared with applying PAG at all editing steps, Early-25\% achieves a slightly lower FiVE-Acc (69.23 vs. 71.15) while maintaining the same CLIP-T score of 0.3425. Under an equal 40\% step budget, early guidance also outperforms late and uniformly distributed scheduling.

These results suggest that the contribution of PAG varies across editing steps, with early guidance potentially playing a more important role in establishing the source-to-target structural transformation. By concentrating PAG on early editing steps, Early-25\% reduces the number of PAG-active steps by 75\% while maintaining comparable editing performance, offering a practical trade-off between editing quality and additional computational cost.

\section{Limitations}\label{S:sec:limit}
% Figure 6: images and labels placed at the positions of the original layout
\begin{figure}[t]
  \setlength{\unitlength}{1bp}%
  \begin{picture}(236.25,103.438)
  \put(1.016,69.915){\includegraphics[width=58.107bp,height=33.523bp]{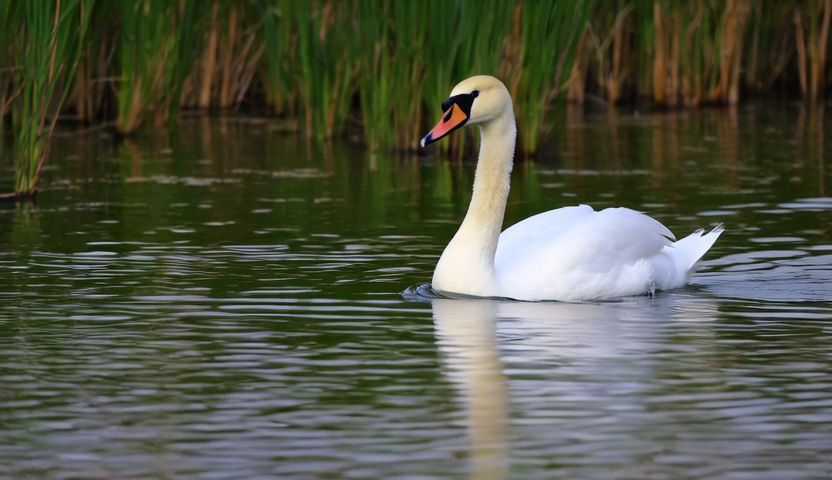}}
  \put(59.72,69.915){\includegraphics[width=58.107bp,height=33.523bp]{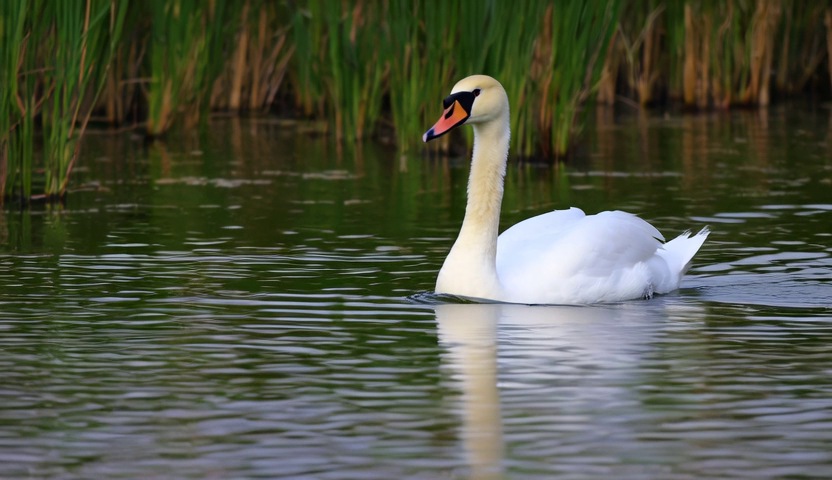}}
  \put(118.424,69.915){\includegraphics[width=58.107bp,height=33.523bp]{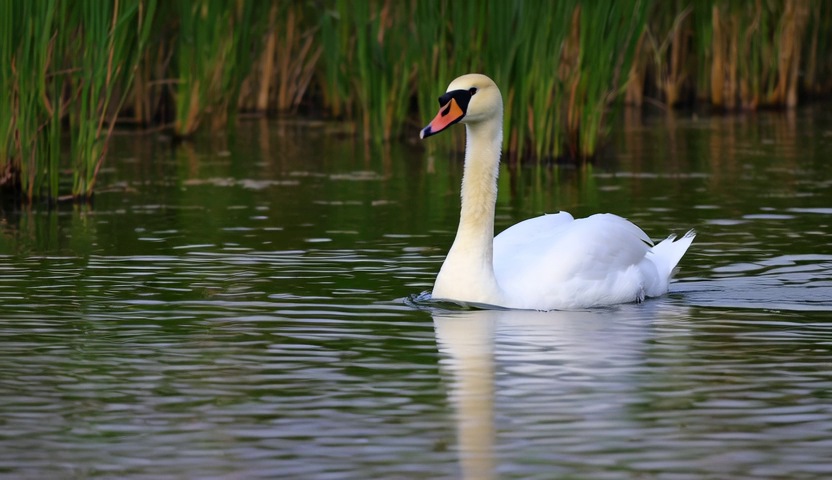}}
  \put(177.128,69.915){\includegraphics[width=58.107bp,height=33.523bp]{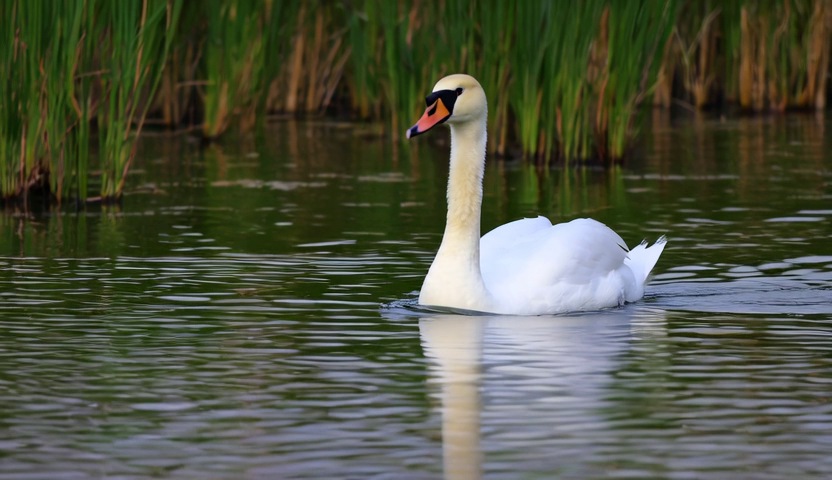}}
  \put(1.016,34.957){\includegraphics[width=58.107bp,height=33.523bp]{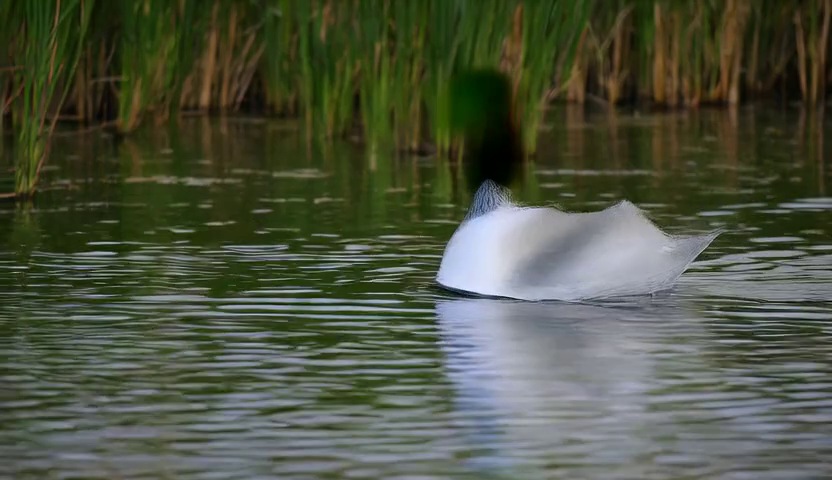}}
  \put(59.72,34.957){\includegraphics[width=58.107bp,height=33.523bp]{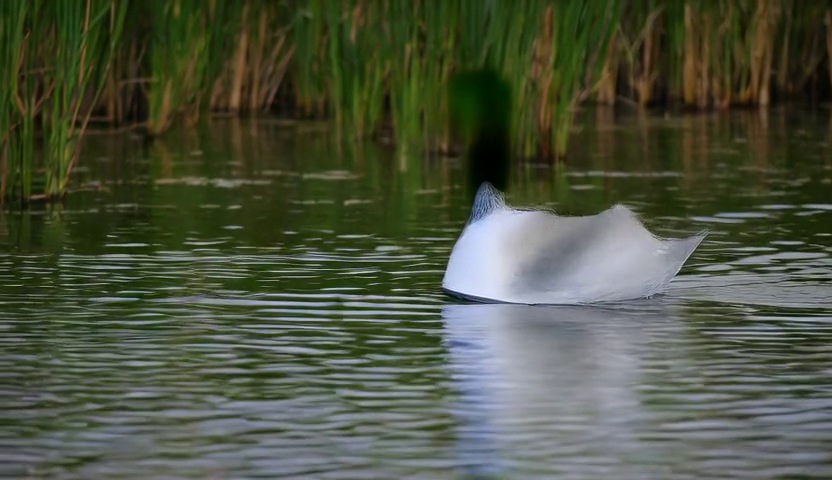}}
  \put(118.424,34.957){\includegraphics[width=58.107bp,height=33.523bp]{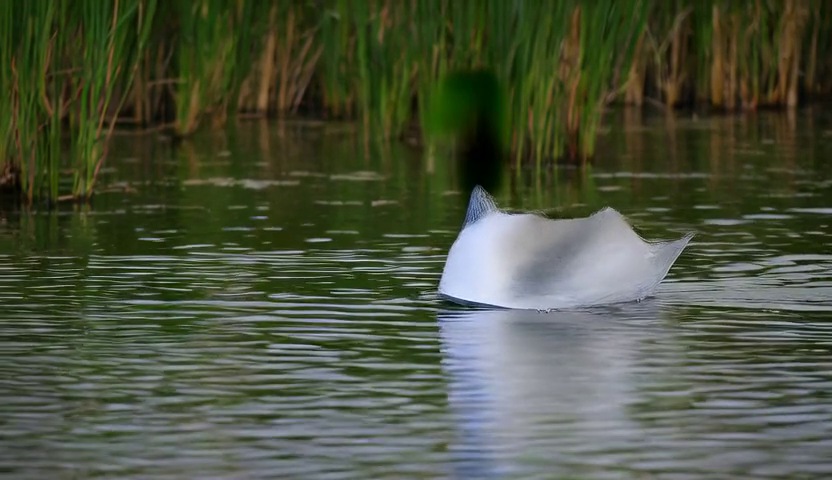}}
  \put(177.128,34.957){\includegraphics[width=58.107bp,height=33.523bp]{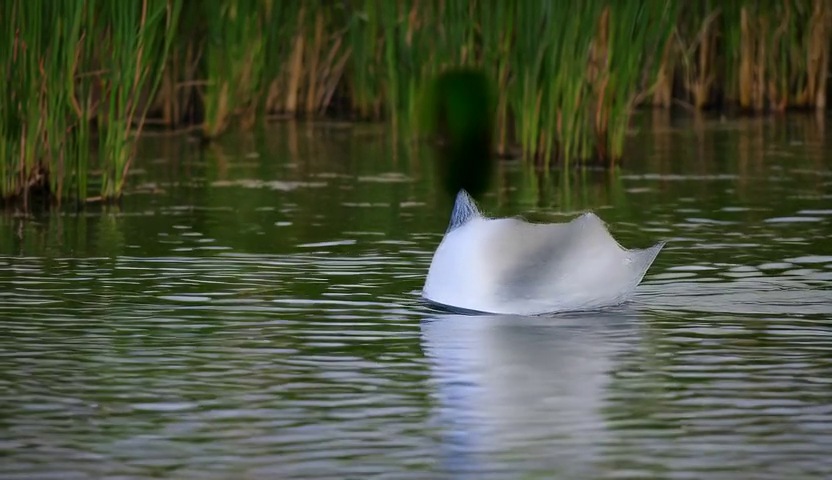}}
  \put(1.016,0){\includegraphics[width=58.107bp,height=33.523bp]{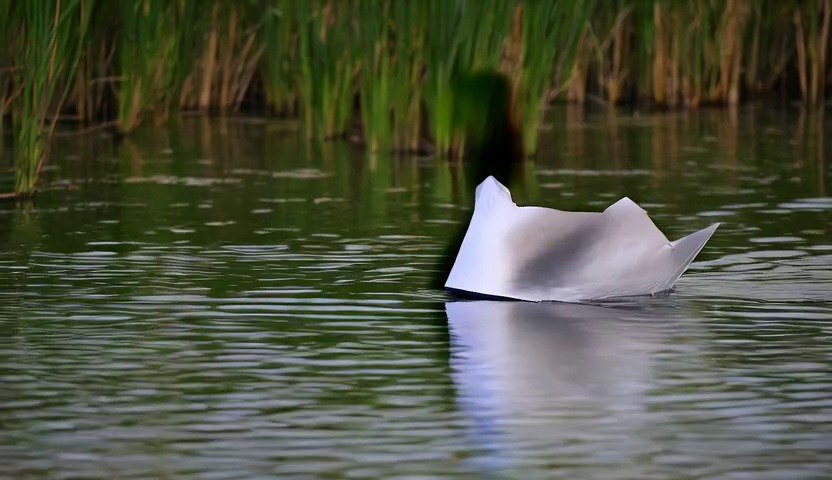}}
  \put(59.72,0){\includegraphics[width=58.107bp,height=33.523bp]{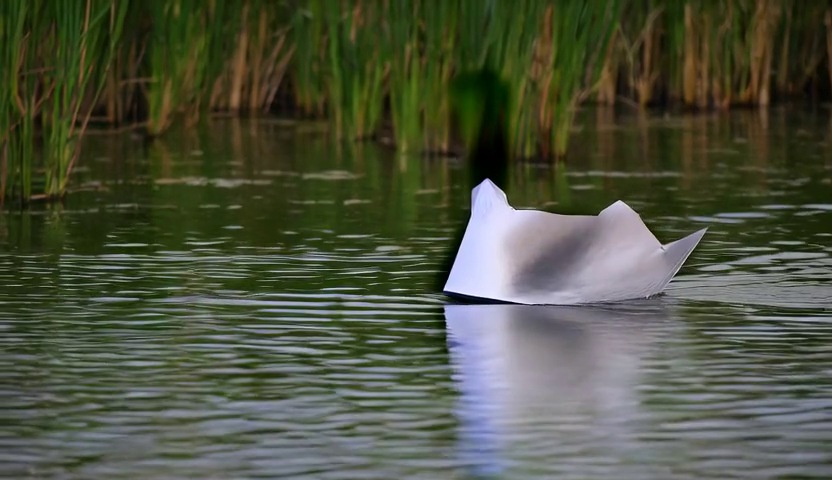}}
  \put(118.424,0){\includegraphics[width=58.107bp,height=33.523bp]{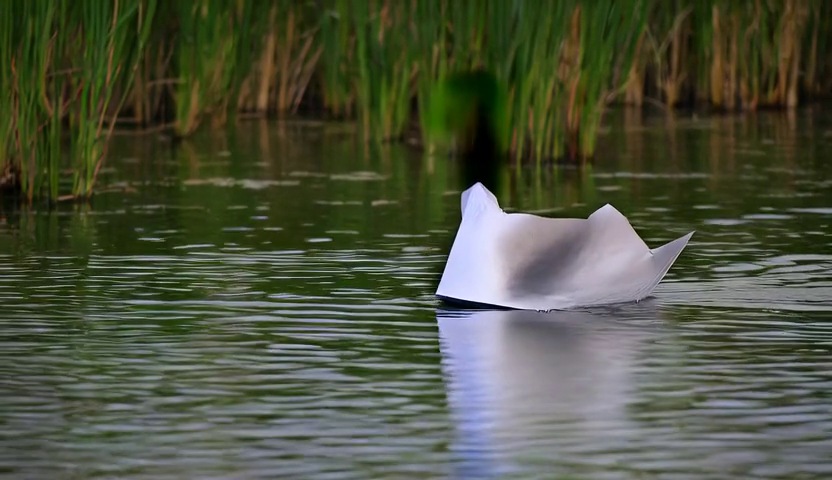}}
  \put(177.128,0){\includegraphics[width=58.107bp,height=33.523bp]{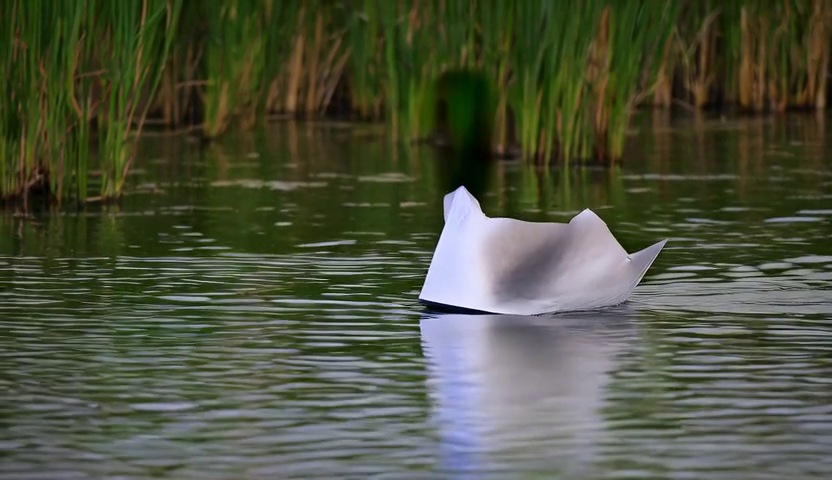}}
  \end{picture}\par
  \vspace{2.439pt}
  \caption{\textbf{FlowAnchor failure case} (non-rigid 0094, swan$\rightarrow$paper boat), at frames 4/16/28/44. The rows show source, Baseline, and Dual from top to bottom. As in Fig.~\ref{S:fig:qual-fa}, Baseline and Dual use row/column strength 0.3, with $\lambda_{\mathrm{src}}/\lambda_{\mathrm{tar}}=0.1/0.5$ for Dual.}
  \label{S:fig:fa-fail}
\end{figure}

\paragraph{Editing-method dependence.} We evaluated Dual-PAG on five inversion-free video editing methods built on the same Wan2.1-T2V-1.3B model. Although Dual-PAG improves performance across these methods, the size of the improvement depends on the characteristics of the underlying editing method. In particular, on FlowAnchor, FiVE-Acc improves by 2.25\,pp, a smaller gain than on the other methods (main Tab.~1). In the swan$\rightarrow$paper boat case of \cref{S:fig:fa-fail}, Dual-PAG forms the structure of the target object more clearly, yet a residual structure corresponding to the neck of the source swan remains. This suggests that when the underlying editing method produces severe structural distortion or strong source residue, the additional correction of Dual-PAG alone may not fully resolve such errors.

% The references start in a new column, as in the original layout.
\newpage

{
    \footnotesize
    \setlength{\bibsep}{0.5pt}

}

\end{document}